\documentclass[11pt, a4paper, copyright, gdm]{google}
\usepackage[authoryear, sort&compress, round]{natbib}
\uselogo{}
\renewcommand{\copyrightext}{\footerfont \textcopyright\, \the\year{} Google DeepMind. All rights reserved}

\usepackage{amsmath,amsfonts,bm}

\def\eqref#1{equation~\ref{#1}}

\def\1{\bm{1}}

\DeclareMathAlphabet{\mathsfit}{\encodingdefault}{\sfdefault}{m}{sl}
\SetMathAlphabet{\mathsfit}{bold}{\encodingdefault}{\sfdefault}{bx}{n}

\usepackage{hyperref}
\hypersetup{hidelinks}
\usepackage{url}
\usepackage{booktabs}
\usepackage{array}
\usepackage{multirow}
\usepackage{tabularx}
\usepackage{colortbl}
\usepackage{float}
\usepackage{wrapfig}
\usepackage{needspace}
\usepackage{subcaption}
\usepackage{graphicx}
\usepackage{amsmath,amssymb}
\usepackage{pifont}
\usepackage{soul}
\usepackage{xcolor}
\usepackage{microtype}
\usepackage{tikz}
\usepackage[most]{tcolorbox}
\definecolor{pmtInk}{HTML}{202124}
\definecolor{pmtMuted}{HTML}{5F6368}
\definecolor{pmtBar}{HTML}{F1F3F4}
\definecolor{pmtFrame}{HTML}{DADCE0}
\definecolor{pmtTint}{HTML}{E8F0FE}
\definecolor{pmtBack}{HTML}{FBFBFC}
\definecolor{pmtPh}{HTML}{1967D2}

\tcbset{pmtbase/.style={enhanced jigsaw, breakable, arc=1.5pt, outer arc=1.5pt, boxrule=0.4pt,
  colframe=pmtFrame, colback=white, colbacktitle=pmtBar, coltitle=pmtInk, coltext=pmtInk,
  fonttitle=\sffamily\bfseries\scriptsize, titlerule=0.4pt, boxsep=0pt,
  left=6pt, right=6pt, top=4pt, bottom=4pt, toptitle=2.5pt, bottomtitle=2.5pt,
  before skip=7pt plus 2pt, after skip=7pt plus 2pt,
  fontupper=\fontfamily{txtt}\selectfont\scriptsize,
  before upper={\raggedright\setlength{\parindent}{0pt}\setlength{\parskip}{0pt}}}}
\newtcolorbox{promptbox}[2][]{pmtbase, title={#2}, #1}
\newtcolorbox{familybox}[2][]{pmtbase, colbacktitle=pmtTint, title={#2}, #1}

\newcommand{\promptph}[1]{{\normalfont\sffamily\itshape\color{pmtPh}$\langle$#1$\rangle$}}
\newcommand{\promptfam}[1]{{\normalfont\sffamily\bfseries\color{pmtInk}#1}\par\nobreak\vspace{1.5pt}}
\newcommand{\promptnote}[1]{{\normalfont\sffamily\color{pmtMuted}#1}}
\newcommand{\promptgap}{\par\vspace{0.55\baselineskip}}
\newcommand{\promptsep}{\par\vspace{6pt}}
\usetikzlibrary{positioning,arrows.meta,fit,backgrounds,calc}

\definecolor{cyes}{HTML}{CDE8D2}\definecolor{cpart}{HTML}{F6E7B8}\definecolor{cno}{HTML}{ECECEC}\definecolor{ours}{HTML}{E4EFEA}
\newcommand{\cy}{\cellcolor{cyes}$\checkmark$}\newcommand{\cp}{\cellcolor{cpart}$\circ$}\newcommand{\cn}{\cellcolor{cno}--}

\definecolor{nmT}{HTML}{1967D2}\definecolor{adT}{HTML}{C5221F}\definecolor{okT}{HTML}{188038}

\newcommand{\Nturns}{125{,}871}
\newcommand{\Ntokens}{2{,}264{,}786}
\newcommand{\Nseries}{67}
\newcommand{\Nmeetings}{246}
\newcommand{\Nspeakers}{250}
\newcommand{\Nunits}{8{,}667}
\newcommand{\Nmentions}{60{,}396}
\newcommand{\Nedges}{5{,}459}
\newcommand{\Nassess}{4{,}519}
\newcommand{\Noutrows}{13{,}414}
\newcommand{\Nevents}{21{,}618}

\newcommand{\Nrecords}{73{,}974}
\newcommand{\Ntrain}{49{,}462}
\newcommand{\Ndev}{11{,}152}
\newcommand{\Ntest}{13{,}360}

\newcommand{\NtestNat}{6{,}680}

\newcommand{\NnatItems}{61{,}718}
\newcommand{\NlongItems}{12{,}256}

\newcommand{\AdvLMN}{303}

\newcommand{\AdvLMAdv}{29\%}
\newcommand{\AdvLMAdvExact}{28.7\%}
\newcommand{\AdvLMErrAdv}{60\%}

\newcommand{\AdvLMTwoAdv}{25\%}
\newcommand{\AdvLMTwoAdvExact}{24.8\%}

\newcommand{\PctSepProp}{6\%}
\newcommand{\PctNeverProp}{13\%}
\newcommand{\PctSameProp}{80\%}
\newcommand{\PctNeverPresup}{75\%}
\newcommand{\DensName}{16\%}
\newcommand{\DensAdv}{19\%}

\newcommand{\CtxMedianK}{25k}

\newcommand{\CtxMaxK}{52k}

\newcommand{\PctNeg}{15\%}
\newcommand{\PctCrossMeeting}{39\%}

\newcommand{\NAdv}{308}
\newcommand{\NAdvSeries}{41}

\newcommand{\PctAdvWin}{53.9\%}

\newcommand{\AdvP}{6\times 10^{-2}}
\newcommand{\AdvPCluster}{1\times 10^{-1}}

\newcommand{\PctAdvWinMini}{52.6\%}

\newcommand{\AdvPMini}{4\times 10^{-1}}

\newcommand{\AdvLinkNamMini}{67\%}
\newcommand{\AdvLinkAdvMini}{67\%}

\newcommand{\PctAdvWinMpnet}{51.3\%}

\newcommand{\AdvPMpnet}{7\times 10^{-1}}

\newcommand{\AdvLinkNamMpnet}{69\%}
\newcommand{\AdvLinkAdvMpnet}{65\%}

\newcommand{\AspNModels}{12}
\newcommand{\AspWithin}{0.52}
\newcommand{\AspBetween}{0.52}
\newcommand{\AspPermP}{0.44}
\newcommand{\AspResWithin}{0.15}
\newcommand{\AspResBetween}{-0.04}
\newcommand{\AspResP}{0.01}
\newcommand{\AspRtwoMin}{0.22}
\newcommand{\AspRtwoMax}{0.88}
\newcommand{\AspWithinInc}{0.56}
\newcommand{\AspWithinLin}{0.33}
\newcommand{\AspWithinFate}{0.72}
\newcommand{\AspWithinReas}{0.29}

\newcommand{\BestStrict}{60.1\%}
\newcommand{\FloorStrict}{32.6\%}

\newcommand{\NModelsWord}{twelve}

\newcommand{\SummaryCarriedClaims}{58}
\newcommand{\SummaryCarriedIdeas}{28}
\newcommand{\SummaryCarriedMeetings}{22}
\newcommand{\SummaryCarriedSeries}{13}

\newcommand{\TracerHardShare}{46.8}
\newcommand{\TracerHardPct}{8.6}
\newcommand{\TracerEasyPct}{40.9}
\newcommand{\MiniLMHardPct}{13.5}
\newcommand{\MPNetHardPct}{14.4}
\newcommand{\SepTracerN}{308}
\newcommand{\SepLMN}{303}
\newcommand{\SepMissingN}{5}
\newcommand{\ContextAllMaxK}{63}
\newcommand{\ReadingInceptionLow}{50}
\newcommand{\ReadingInceptionHigh}{55}
\newcommand{\ReadingFateLow}{23}
\newcommand{\ReadingFateHigh}{30}
\newcommand{\OutcomeReadingLow}{26.4}
\newcommand{\OutcomeReadingHigh}{28.8}
\newcommand{\OutcomeIdentifierMax}{9.5}
\newcommand{\SplitRhoPooled}{0.97}
\newcommand{\SplitRhoNatural}{0.99}
\newcommand{\GroundsChallengedN}{90}
\newcommand{\GroundsAbandonedN}{70}
\newcommand{\GroundsModifiedN}{1}
\newcommand{\CategoryStrictN}{32}
\newcommand{\CategoryCoarseN}{33}
\newcommand{\CategoryControlN}{1}
\newcommand{\HumanAdvocacyPct}{74.0}
\newcommand{\LineageLinkN}{29}
\newcommand{\LineageLinkPct}{82.8}
\newcommand{\LineagePooledN}{38}
\newcommand{\CapsBMOriginN}{36}
\newcommand{\CapsBMOriginHits}{16}
\newcommand{\CapsBMOriginPct}{44.4}
\newcommand{\NamingNoLinkLow}{0.2}
\newcommand{\NamingNoLinkHigh}{0.5}

\newcommand{\papertitle}{CreativeTrace: Benchmarking the Provenance of Ideas in Long Multi-Party Deliberation}

\title{\papertitle}
\author[1,2]{Jiazheng Li}
\author[1,3]{Xiaotian Su}
\author[1]{Dylan Banarse}
\author[1]{Amal Rannen-Triki}
\author[1]{Ulrich Paquet}
\author[4]{Rida Qadri}
\author[5]{Daphne Ippolito}
\author[1]{Sian Gooding}
\author[6]{Kory Mathewson}
\author[1]{Laura Rimell}
\author[1]{Piotr Mirowski}

\affil[1]{Google DeepMind, London, UK}
\affil[2]{King's College London, London, UK}
\affil[3]{ETH Zurich, Zurich, Switzerland}
\affil[4]{Google Research, Mountain View, California, USA}
\affil[5]{Google DeepMind, Pittsburgh, Pennsylvania, USA}
\affil[6]{Google DeepMind, Montréal, Canada}
\begin{document}
\begin{abstract}
As Large Language Models (LLMs) take part in human co-creation and group decision-making, they must be able to trace where an idea came from and what became of it.
However, current evaluations of LLM creativity focus on the creative product, leaving the deliberative process, how ideas spark, drift and resolve, unmeasured.
Tracing this process is a problem of credit assignment.
In a long deliberation, the turn that first introduces an idea is often a passing remark, and its fate is often never stated.
We present \textsc{CreativeTrace}, to our knowledge the first benchmark for turn-level idea provenance and credit assignment in real multi-party deliberation.
It traces \Nunits{} ideas turn by turn through \Nmeetings{} meetings in over 100k annotated records.
The benchmark contains \NnatItems{} natural-length items and \NlongItems{} paired 128k-context variants.
Answers comprise identifiers, closed labels, sets or structured combinations, scored by exact match rather than by a model judge.
Across twelve evaluated LLMs, locating an idea's origin is consistently easier than determining its outcome, a \emph{locate-versus-follow} gap.
In a separate analysis of \AdvLMN{} pairs of naming and advocacy turns in their contexts, Gemini 3.7 Flash and GPT-5.6 Luna return the later advocacy turn when asked for the naming turn in \AdvLMAdvExact{} and \AdvLMTwoAdvExact{} of cases, respectively, an error we call the \emph{advocacy pull}.
When the turns belong to different speakers, such errors can misassign credit.
Accuracy falls further as the context grows, and the same errors reach the meeting summaries that LLMs write.
\textsc{CreativeTrace} provides a foundation for evaluating and building assistants that give credit where credit is due.
\end{abstract}
\maketitle

\section{Introduction}
\label{sec:intro}
When groups of people brainstorm or solve problems together, creative ideas constantly evolve \citep{sawyer2008group}. Often, a great idea starts small, perhaps as a brief, unfinished remark or a casual comment made in passing. This initial spark may be the foundation of the group's final creative product. However, as deliberations grow longer and turn into complex arguments, it becomes extremely difficult to trace where these ideas originally came from. Accurately tracing the source of an idea and how it evolves is therefore not just about verbatim logging; it is a matter of \textbf{credit assignment} (\emph{giving credit where credit is due}), a classic problem for learning systems \citep{minsky1961steps,sutton1984temporal} and for the social organisation of creative work, where credit tends to flow to the already visible \citep{merton1968matthew}. In the era of human-AI collaboration, such deliberations increasingly run through coding agents, writing agents and creative assistants \citep{coauthor_writing,fabula,hu2026multiagent}, which take part in the discussion and are often asked to keep its record. Yet the tools that keep such records, from similarity-based traces of creative process \citep{goldschmidt2014linkography,smith2025fuzzy} to meeting summaries \citep{zhong2021qmsum,asthana2025recap}, have not been evaluated for their ability to accurately pinpoint where an idea  began, or how it reached its final disposition.

\begin{figure}[t]
\centering
\includegraphics[width=\linewidth]{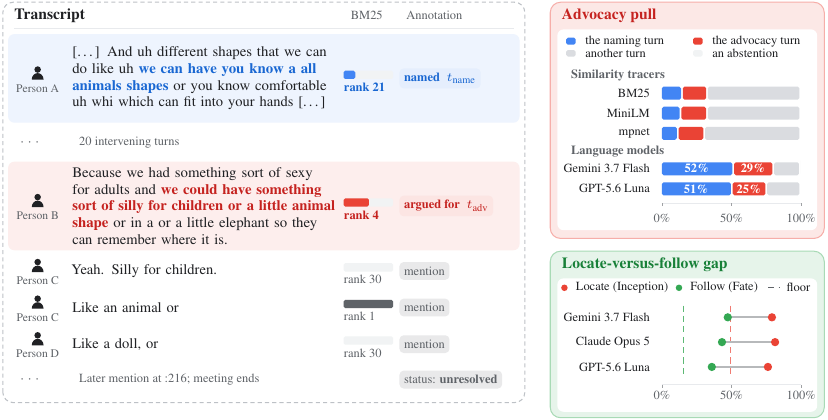}
\caption{\textbf{An idea's first mention and its later advocacy can point to different people.} Left: the animal-shaped remote in AMI meeting IS1009b. Person A first lists animal shapes among the options; Person B later argues for them as memorable designs for children. BM25 ranks B's turn above A's, with ranks computed over every turn of this meeting. Right, top: \textbf{advocacy pull}: similarity tracers retrieve the naming turn infrequently, and the two evaluated language models still return the advocacy turn on about a quarter of them. Right, bottom: \textbf{locate-versus-follow} gap: three representative models illustrate the gap found across all twelve evaluated models (Table~\ref{tab:fam-all}).}
\label{fig:example}
\end{figure}

We find that current Large Language Models (LLMs) suffer from a systemic bias when recalling creative processes, which reflects a known human bias. In busy discussions, credit for an idea drifts to whoever restates it later in fuller, more structured language, to the point that people who elaborate on a partner's idea come to remember it as their own \citep{brown1989cryptomnesia,stark2005elaboration}. Similarly, in the example of Figure~\ref{fig:example}, a similarity ranker credits the conversation turn that argues for an idea over the passing remark that first introduced it, and across all such ideas LLMs make the same error a quarter of the time or more, rewarding the ``loudest voice in the room'' at the expense of the participant who sparked it; we call this bias the \textbf{advocacy pull}. Credit should also encompass the other end of an idea's life, whether the group took it up or quietly let it go, and that end is harder still for the same models, most of all when no turn explicitly says how the idea ended.

We introduce \textsc{CreativeTrace}, to our knowledge the first benchmark and annotation schema for tracing turn-level idea provenance and credit assignment in real multi-party deliberation. Built on existing meeting transcript corpora~\citep{carletta2006ami,janin2003icsi}, \textsc{CreativeTrace} traces \Nunits{} ideas turn by turn through \Nmeetings{} meetings, resulting in over 100k annotated records. From these, it asks sixteen types of question across five aspects of an idea's life (e.g., which turn first named it, which first argued for it, what it built on, and whether the group kept it). Answers comprise identifiers, closed labels, sets or structured combinations, scored by exact match. Existing meeting benchmarks instead ask a model to write a summary and grade it by its word overlap (e.g., ROUGE) with a summary written by people~\citep{zhong2021qmsum,hu2023meetingbank}. Figure~\ref{fig:overview} in the appendix lays out the pipeline.

We evaluate twelve frontier LLMs on the benchmark, alongside similarity-based tracers. We identify two main biases. The first bias is the ``\textbf{advocacy pull}'': when an idea is named in one turn and argued for in another, language models asked where it began find the \emph{naming} turn only about half the time, wrongly identifying the \emph{advocacy} turn on \AdvLMTwoAdv{} to \AdvLMAdv{} of these ideas, most often where similarity favours it. Similarity-based tracers cannot settle the question either: BM25 and the sentence encoders used by fuzzy linkography rank the two turns about evenly, so similarity alone cannot tell the turn that first named an idea from the turn that later argued for it (\S\ref{sec:labels}). The second bias concerns the other end of an idea's life, when every model exhibits a \textbf{locate-versus-follow} gap: the best model reaches a core score of \BestStrict{} against a \FloorStrict{} floor, and each finds where an idea first appears more reliably than it can say what became of it, under both strict and partial-credit scoring and even when handed the exact turns that contain the answer (\S\ref{sec:frontier}).

\textsc{CreativeTrace} can be used to evaluate conversational assistants that summarise multi-party deliberation, checking their summaries of idea provenance against the conversation turns and diagnosing deficiencies. By pairing real multi-party meetings with a turn-level record of who contributed what to each idea and what became of it, it gives the similarity assumption behind trace analysis its first test against annotated provenance. It also offers a resource for diagnosing where current models lose an idea's history, and for guiding the development of assistants that follow ideas through a conversation and give credit where credit is due.

\section{\textsc{CreativeTrace}: Who Contributed What, and What Became of It}
\label{sec:method}

Credit for an idea should rest on both ends of its life: where it began, and what became of it. Until now, the tools used to keep the record of a deliberation have been checked against the decisions reached during a meeting \citep{hsueh2007decisions,fernandez2008decisions,zhong2021qmsum}. They have never been checked against where an idea began or how it got there, because neither had been annotated. In this section, we describe \textsc{CreativeTrace}: our data source, the annotation schema, what the annotations reveal, and the benchmark built on them.

\paragraph{Deliberation on the record.}
\label{sec:corpus}

Records of creative deliberation that can be traced turn by turn are rare. A trace needs a full transcript, participants who stay the same from one session to the next, and a record of what the group decided. The AMI and ICSI meeting corpora \citep{carletta2006ami,janin2003icsi} are public multi-modal conversation datasets that satisfy all three requirements. Both corpora record groups that meet repeatedly and provide summaries and decision lists. Our cumulative cross-meeting annotation is limited to the AMI design series; the other AMI and ICSI meetings are annotated independently (Appendix~\ref{app:corpus}). We annotate \Nmeetings{} meetings in \Nseries{} series, comprising \Nturns{} turns and around 2.26 million tokens from \Nspeakers{} speakers (Table~\ref{tab:corpus}). The meetings come from three settings. In 35 AMI series, a team of four meets over four meetings to design a new remote control. 24 AMI series cover meetings from other working groups. The remaining 75 meetings come from 8 ICSI research groups, working on speech recognition, a meeting-recorder project, language understanding and computer networking.

\begin{figure}[t]
\centering\footnotesize
\includegraphics[width=\linewidth]{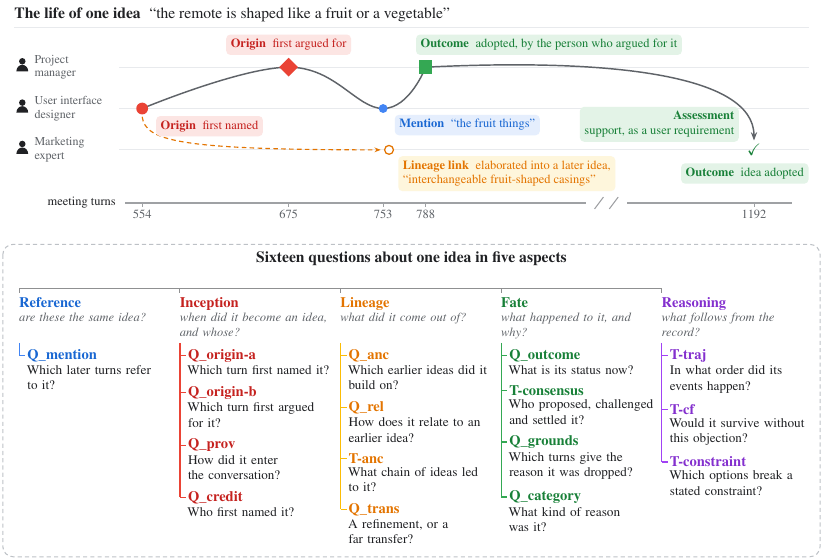}
\caption{\textbf{Annotation schema for the life of one idea.} Top: one idea from the AMI series, plotted by turn and speaker role. \emph{Origin} denotes both the turn where the idea is first named and the turn where it is first argued for; a \emph{Mention} is any turn that refers to the idea, including its naming turn; a \emph{Lineage} link joins it to an earlier or later idea; an \emph{Assessment} is either a statement of support or an objection with its reason; the \emph{Outcome} is the event that settles the idea. Bottom: sixteen questions that the benchmark asks about each idea, grouped into five aspects. We use the colour code from Figure~\ref{fig:frontier}; each family (Table~\ref{tab:families}) is shown with the question it asks.}
\label{fig:families}
\end{figure}

\subsection{An Ontology of Idea Provenance}
\label{sec:schema}
\label{sec:task}

To say where a creative idea began and what became of it, we first have to specify what counts as a creative idea. Studies of the creative process take the idea itself as a unit of measure. Design research parses a creative session into \emph{moves}, each a coherent proposition about what is being designed \citep{goldschmidt2014linkography,gero2004fbs}. Group creativity research counts the number of ideas a group produces, and traces how group members build on one another \citep{diehl1987productivity,kohn2011building}. We therefore consider ideas as units. We also use the standard definition of creativity, as what is both \emph{novel} and \emph{appropriate} \citep{runco2012standard}, to qualify which remarks in a conversation can be considered as new ideas. Within a conversation, an \textbf{Idea} $u$ is the smallest proposition that is new to the discussion and bears on the problem the group is working on. Most ideas are proposals, such as the ``fruit-shaped remote'' in Figure~\ref{fig:families}. But a group of participants can also raise a problem (e.g., ``batteries that go weak'') or work under a constraint (e.g., ``a remote that may not cost more than €12.50 to make''). We count all these three examples (proposals, problems, constraints) as atomic ideas. We consider problems and constraints as new ideas, because in design, a problem is reframed as the solution develops, and framing the problem is part of the creative work \citep{dorst2001creativity}. In our ontology, every \emph{record} hangs onto a single idea, whose history is traced within its annotation scope: an AMI design series or one meeting elsewhere.

To trace how credit is earned, we follow each idea from the turn that introduces it to the turn that settles it. An idea appears when someone first names it, often in passing. It may be argued for only later and by someone else. Innovation research describes a split between generating and championing an idea \citep{perrysmith2017journey}, and meeting research finds that the outcome of group deliberation depends not on ideas that are merely voiced, but on ideas others take up \citep{kauffeld2012meetings,stasser1985pooling}. We define as \textbf{Origin} of an idea two possible turns: the \emph{naming turn} $t_{\text{name}}(u)$ and the \emph{advocacy turn} $t_{\text{adv}}(u)$, and we call an idea \emph{separated} when these turns differ. Once idea $u$ is in the conversation, participants refer to it in other words: each such turn is a \textbf{Mention}. Participants build new ideas on it, as one design move builds on another \citep{goldschmidt2014linkography,kohn2011building}, and a \textbf{Lineage link} records which later idea elaborates on, narrows, widens or combines with $u$. Participants argue about idea $u$, and an \textbf{Assessment} records each stated support or objection, as well as the underlying reason, or the rationale for choosing between options \citep{maclean1991qoc,kunz1970ibis}. In the end the group reaches a joint decision \citep{stevanovic2012joint}: the group adopts the idea, drops it or leaves it open, and the \textbf{Outcome} records the events that settle it and its status at the beginning and end of each meeting. Figure~\ref{fig:families} shows an example: the user interface designer names a ``fruit-shaped remote'' in passing, the project manager argues for it 121 turns later, a colleague adds to it (``interchangeable fruit-shaped casings''), and the group adopts the idea.

Some questions about a given idea can be answered from a single record, such as: ``\emph{what is the turn that first introduced it?}'' But an idea's life also lies in how its records relate to one another. Combining the records, we derive five further labels for the more complex relations of credit assignment. \textbf{Ancestry} traces the chain of earlier ideas an idea descends from, and \textbf{Consensus} names who proposed, challenged and settled it. \textbf{Trajectory} puts these events in order. \textbf{Counterfactual} asks whether the idea would have survived without a given objection, and \textbf{Feasibility} marks which options a stated constraint rules out. The full annotation schema is defined in Appendix~\ref{app:codebook} and the prompt templates are given in Appendix~\ref{app:prompts}.

\subsubsection{Building the Records of Ideas}
\label{sec:loop}
\label{sec:human}

Filling this ontology means finding, for every idea in the \Nmeetings{} meetings, each turn where someone mentions the idea, builds on it, argues about it or settles it. The annotator needs to recall every relevant turn in a long transcript. The annotator also needs to judge what happens to the idea at each turn. We developed a model-assisted pipeline to propose the records, and to run a series of checks to filter the annotations. The ideas come from two sources. One third are named in a summary, decision list or topic label of their meeting. For a quarter of all ideas these were written by the corpora's own annotators, and for the rest by a model, for the 29 AMI meetings that have no summary. The other two thirds are found by the pipeline, which reads each transcript and admits an idea under an inclusion criterion (the \emph{scope rule}): the idea led, directly or through ideas that built on it, to a decision the group adopted or modified; or it was put forward as an alternative to such an idea; or someone explicitly objected to it. Remarks made in passing that nobody took up are left out (Appendix~\ref{app:corpus}).

The pipeline processes each series meeting by meeting, sequentially, and writes every record with the verbatim quote and turn identifiers, so that any record can be checked against the transcript. An automated verifier checks each annotation and rejects records that contradict the transcript or one another. A mention cannot come before the idea was first named, an advocacy turn cannot precede the naming turn, and a lineage link cannot run backwards in time (Appendix~\ref{app:pipeline}).

Some judgements cannot be checked automatically, such as whether anyone gave a reason for abandoning an idea. For six such questions, each review case presents an idea statement, the relevant transcript turns and a specific annotation question. An LLM answers each question twice under two different prompts, without seeing the existing annotation. Cases on which the two answers agree are settled; otherwise a third LLM pass rereads the whole transcript (for two of the six questions, people decide directly), and people settle any case still open, 112 of 1,747 in all (Table~\ref{tab:packs}). We audit the annotation and use annotation errors in regression tests and exclusion rules (Table~\ref{tab:funnel}). The resulting records hold \Nunits{} ideas, three out of four being proposals, and the remaining quarter either problems or constraints. There are \Nmentions{} mentions, \Nedges{} links between ideas, \Nassess{} assessments and \Nevents{} outcome events, 100,659 records in all (Table~\ref{tab:corpus}).

In a verification study on the test split, co-authors trained on the ontology answered questions about sampled annotation records without seeing the existing labels (735 judgements on randomly sampled records; Appendix~\ref{app:verify}). Pooled strict agreement between co-author judgements and the final audited labels was 82.0\% [78.5, 85.3], compared with 80.8\% before the audit. Grouping coupled objection categories and adjacent outcome acts raises agreement with the final labels to 85.7\% (Table~\ref{tab:human-study}, Figure~\ref{fig:human-study}). An independent model scan of twenty transcript windows flags about one candidate omission per sixty turns. Agreement does not fall on the slices our claims rest on: it is 75.0\% on the advocacy rows of separated ideas against 72.7\% on those of unseparated ideas, and 75.0\% on open against 69.6\% on settled outcomes. Because the pipeline ran on Gemini 3.6 Flash and wrote the idea statements in its words, we also test whether the annotation favours that lineage. Answering the same verification questions, Claude Opus 5 agrees with the annotation as often as the Gemini models do, while GPT-5.6 Luna agrees less often (Table~\ref{tab:llm-readers}). The model ranking holds on the items whose idea is named in a human-written corpus summary (Section~\ref{sec:overall}), and the best model's scores barely move when a model from another developer rewrites every statement (Appendix~\ref{app:simtest}). Neither finding of Section~\ref{sec:eval} is specific to Gemini models. The locate-versus-follow gap holds for the models of every developer (Table~\ref{tab:gap-scoring}), and the advocacy pull appears in GPT-5.6 Luna as well as in Gemini 3.7 Flash (Table~\ref{tab:adv-cond}). As the readers are co-authors rather than external annotators, these figures bound codebook consistency rather than independent crowd agreement (Appendix~\ref{app:discussion}).

\subsection{What the Records Say About Credit Assignment}
\label{sec:dual}

\begin{figure}[t]
\centering\footnotesize
\includegraphics[width=\linewidth]{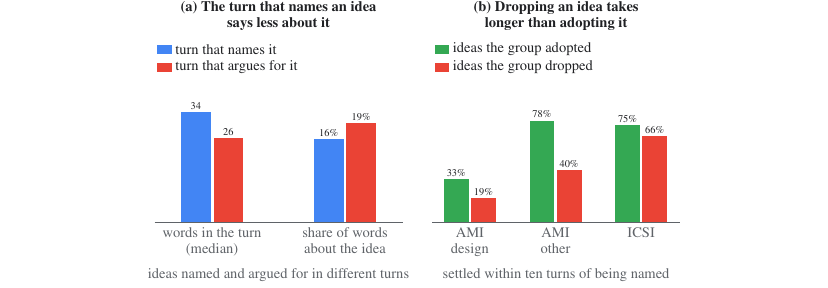}
\vspace{-2mm}
\caption{\textbf{Discoveries from the records.} (a) When an idea is named in one turn and argued for in another, the naming turn is longer and less of it is about the idea. (b) In every corpus, an idea the group adopts is settled sooner after it is named than an idea it drops.}
\label{fig:process}
\label{fig:adoption}
\end{figure}

Read idea by idea, the records show how credit is attributed in these meetings and where it is improperly attributed. We report two discoveries (Figure~\ref{fig:process}, Appendix~\ref{app:labels-show}). The appendix adds a third: speakers who talk more name more ideas, and their ideas are adopted at about the same rate as everyone else's.

\paragraph{The spark is quiet.} Most proposals are named and argued for in the same turn. But for \PctSepProp{}, the argument comes in a later turn, and about half of the time from someone else. The naming turn is where it is the easiest to miss the idea. The naming turn is longer than the advocacy turn, and uses a smaller share of its words to express the idea (\DensName{} vs. \DensAdv{}). A reader who looks for the turn most similar to the idea gets no help: similarity ranks the naming and the advocacy turn about evenly, and language models still credit the advocacy turn, and so whoever argued for the idea, a quarter of the time or more (Section~\ref{sec:labels}).

\paragraph{Ideas are dropped late.} Ideas adopted by the group are usually adopted soon after being named. Ideas that are dropped tend to linger. In the AMI meetings outside the design scenario, roughly four out of five adopted ideas are settled within ten turns of being named, and only two out of five dropped ones; the gap is smaller in the design meetings and not significant in ICSI. Most abandonments happen at or after the idea's last mention. A dropped idea usually gets a reason for being dropped, but often far from where it is dropped: about one in five abandoned ideas is given no reason within six turns. To tell that an idea was adopted, a reader can stay near the turn that named it. To tell that it was dropped, the reader must trace it much further down in the conversation, and notice that nobody ever mentioned it again. Section~\ref{sec:frontier} finds that models fall short at this tracing task.

\subsection{From Idea Records to Idea Attribution Benchmark}
\label{sec:items}
\label{sec:splits}

\paragraph{Annotation questions.} To answer each annotation question, the model processes the transcript until the end of the meeting, and is given the statement of one idea and one question. Models are ranked by one \emph{core score}: item-weighted strict exact-match accuracy over the twelve core families on the natural test split, against a \FloorStrict{} floor set by the best trivial strategy per family (Appendix~\ref{app:baselines}). Each question falls into five aspects (Figure~\ref{fig:families}). \emph{Inception} questions ask when and by whom the idea began, and \emph{Reference} whether a later turn is still the same idea. \emph{Lineage} questions ask what it grew from, and \emph{Fate} how it ended and who decided. \emph{Reasoning} questions ask what follows from the record as a whole, through three small probes (\texttt{T-traj}, \texttt{T-cf} and \texttt{T-constraint}) that are reported with confidence intervals and excluded from the core score, alongside the diagnostic family \texttt{Q\_trans} (Table~\ref{tab:families}). To determine who first raised an idea, a model must find the (quiet) naming turn (see Section~\ref{sec:dual}) and rule out every turn before it. To determine what became of the idea, the model must follow the idea well past its naming and notice when nobody comes back to it. The statement is written in the annotator's words rather than quoted from the turn where the idea was said, so finding the idea means recognising it in someone else's words. Credit is assessed at the end of the meeting, since an idea's status changes as the deliberation goes on, and the model cannot read conversations beyond the end of the meeting.

\paragraph{Problems with superficial word matching.} We observe three kinds of wrong answers due to superficial matching. (1) The first one happens when the idea has separate origins: the naming turn is often not the turn most like the annotation statement, so the advocacy turn can be mistaken for the naming turn (Section~\ref{sec:dual}). A model that matches words can therefore credit the wrong turn. (2) Some annotations have no turn to point to, because the idea never came up or nobody argued for it: the model must then abstain, as in reading comprehension where a model should refuse to respond if the passage cannot answer the question \citep{lu2025rolemrc}, while a matcher would still respond by returning the nearest turn. (3) Annotations where the idea never came up borrow an idea from another series of meetings, or cut the context before the idea appears. The questions on the derived labels of Section~\ref{sec:schema} cannot be answered from any single turn, which is all that a matcher retrieves.

\paragraph{Why pointers.} The answer to each annotation question can be a turn, a participant, a list of identifiers or a closed label, pointing at the conversation rather than paraphrasing it. We could have used free-text answers instead, but those would need a model to judge them, and model judges are costly and sensitive to the prompt, and they could share the very bias that we are testing for, the advocacy pull. Whereas a pointer can be trivially checked against the transcript and scored using exact matching. The score is strict accuracy, i.e., an exact match with the whole answer. For diagnosis, the evaluator also reports partial credit suited to each answer type, such as hit@1 for a single turn and set F1 for a list (Table~\ref{tab:families}).

\paragraph{The benchmark.} The sixteen families of annotations, illustrated on Figure~\ref{fig:families}, and defined in full in Appendix~\ref{app:families-def}, yield \Nrecords{} items, \NnatItems{} of them at natural length (Table~\ref{tab:funnel}). We split the benchmark so that no idea appears in more than one split. In the AMI design series an idea can run through all the meetings of a series, so each AMI series goes to one split as a whole; ICSI was annotated one meeting at a time, so each ICSI meeting is assigned on its own (Appendix~\ref{app:splits}). The training split keeps every item generated from its meetings. The development and test splits are sampled per family to keep them balanced: at most three items per idea, rare answer labels kept in full and common ones capped, and items with little word overlap over-sampled. Every development set and test set item comes in a \emph{natural bucket} (a cumulative meeting prefix for AMI design and a single meeting elsewhere) and is padded to 128k tokens with unrelated meetings, so that we can test longer contexts. Turn identifiers come from our rendering, so memorising the public transcripts cannot supply the turn an answer points to (Appendix~\ref{app:splits}). On the \texttt{Q\_outcome} family, giving the meeting and speaker identifiers without the transcript adds at most \OutcomeIdentifierMax{} points over the question alone; across the full core score the identifiers add only two to three points. Reading the transcript adds \OutcomeReadingLow{} to \OutcomeReadingHigh{} more points on \texttt{Q\_outcome} (Appendix~\ref{app:protocols}).

\section{Benchmarking LLMs on Creative Credit Assignment with \textsc{CreativeTrace}}
\label{sec:eval}
\label{sec:baselines}

In this section, we benchmark LLMs for the creative tracing capability on the test set (Section~\ref{sec:overall}). Comparing the five aspects of annotations, we find that LLMs struggle to follow an idea, although they are already good at locating it (Section~\ref{sec:frontier}), and we examine how robust each aspect is in long-context scenarios (Section~\ref{sec:longctx}). We also compare LLM-based tracing with the latest creative tracing method, fuzzy linkography \citep{smith2025fuzzy}, and discover the phenomenon we call \emph{advocacy pull} (Section~\ref{sec:labels}). Finally, we demonstrate on a common downstream scenario, meeting summarization, that this credit assignment capability is essential for typical applications of LLMs (Section~\ref{sec:summaries}). We provide the detailed experimental setup in Appendices~\ref{app:models} and~\ref{app:baselines}.

\subsection{Overall Performance}
\label{sec:overall}

\begin{figure}[t]
\centering
\includegraphics[width=\linewidth]{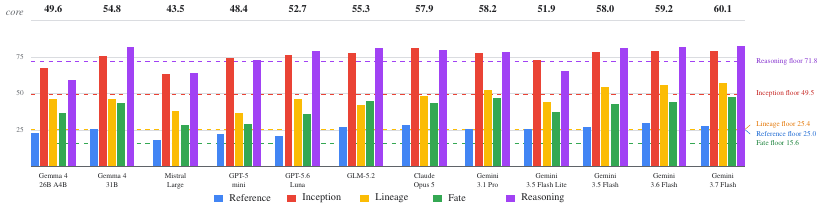}
\vspace{-3mm}
\caption{\textbf{Test set performance for each of the five aspects of annotations.} Dashed lines are benchmark floors (baseline scores); numbers above each cluster are core scores (item-weighted strict exact-match accuracy over the twelve core families).}
\label{fig:frontier}
\end{figure}

\paragraph{The best-scoring models cluster well above the benchmark floor, and the ranking is stable.} As shown in Figure~\ref{fig:frontier}, the best model reaches a core score of \BestStrict{} against a floor of \FloorStrict{}, and four Gemini models and Claude Opus 5 lie within about two points of each other. The ranking holds beyond the core score. Weighting every family equally or scoring headroom above the floor moves no model by more than two places, and each model scores within five points across the three corpus subsets (Table~\ref{tab:aggregates}). Dropping \texttt{Q\_mention} leaves the twelve-model ranking identical ($\rho = 1.00$), and scoring \texttt{Q\_mention} by set F1 preserves the overall ranking ($\rho = 0.94$) while lifting Claude Opus 5 from fifth to second (62.9\%, behind Gemini 3.6 Flash at 63.0\% and ahead of Gemini 3.7 Flash at 62.5\%). Restricted to the fifth of core items whose idea is named in a human-written corpus summary ($n = 1{,}419$), every model scores two to five points lower, only two neighbouring models swap places, and Gemini 3.7 Flash and Gemini 3.6 Flash both score 57.0\% against 55.2\% for Claude Opus 5. These results show that the benchmark separates models consistently rather than by how it is scored or which ideas it draws on.

\paragraph{Finding a single turn is easy, assembling many is not.} Among the four aspects that enter the core score, every model is strongest on Inception and weakest on Reference. The strongest models name who first raised an idea nine times in ten. Reference asks for every turn that mentions an idea: models find at least one of them on four fifths of the items or more, but the whole set of turns on almost none, so most score within three points of always abstaining under strict set equality (though they reach 0.43 to 0.69 set F1 on positives). The same pattern holds within Lineage and Fate. Picking the idea another speaker directly built on succeeds about half of the time, but tracing a whole chain of ideas succeeds on under a third, and no model names who proposed, challenged and settled an idea on more than 21\% of items (Table~\ref{tab:fam-all}).

\subsection{Locate versus Follow}
\label{sec:frontier}

\paragraph{Every model can locate where an idea began better than it can follow the idea through the conversation to its outcome.} Measured above each aspect's floor, Fate trails Inception for every model, by 11 to 33 points of headroom (Figure~\ref{fig:headroom}), and the gap does not narrow at the top: the model with the best core score, Gemini 3.7 Flash, scores 79 on Inception and 47 on Fate in raw accuracy. Under partial-credit scoring on the set and structured Fate families, the gap narrows to 8 to 22 points but remains positive for all twelve models (Table~\ref{tab:gap-scoring}). The gap also holds within the same idea. On test ideas that carry both a naming and an outcome question, the three models tested answer the naming question 22 to 31 points more often (Table~\ref{tab:paired-gap}). These results show that the gap lies in the two tasks, not in which ideas each aspect happens to sample. We also split the outcome errors by whether a turn settled the idea, and find that \textbf{the errors fall on ideas that nobody explicitly settled} (Appendix~\ref{app:families}): models read settled ideas correctly on over four in five items, but open ideas on about half at best, whereas human verification agreement is no lower on open ideas than on settled ones (75.0\% against 69.6\%; \S\ref{sec:human}). For Gemini 3.7 Flash, replacing the transcript with retrieved excerpts or the answer-bearing turns does not close the gap. Allowing written reasoning also leaves the gap open for this model and GPT-5.6 Luna (Appendix~\ref{app:protocols}).

\subsection{Effect of Context Length}
\label{sec:longctx}

\begin{figure}[t]
\begin{minipage}[c]{0.68\linewidth}\centering
\includegraphics[width=\linewidth]{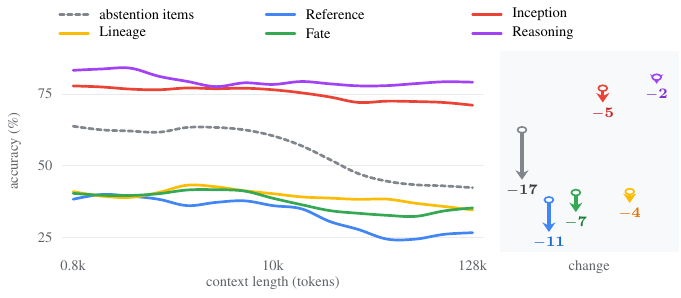}
\caption{\textbf{Accuracy by aspect as the context grows.} Each arrow compares mean accuracy over the short answer-bearing windows with mean accuracy over the padded rungs. Curves show a three-point moving average; arrows do not compare the curve endpoints.}
\label{fig:ladder}
\end{minipage}\hfill
\begin{minipage}[c]{0.3\linewidth}\centering\footnotesize\setlength{\tabcolsep}{2pt}
\captionof{table}{\textbf{Which turn each reader picks on separated pairs (\%).}}
\label{tab:pull}
\begin{tabular}{@{}lrr@{}}
\toprule
reader & naming & advocacy \\
\midrule
BM25 & 15 & \textbf{18} \\
MiniLM & 14 & \textbf{19} \\
mpnet & 12 & \textbf{19} \\
\midrule
Gemini 3.7 Flash & \textbf{52} & 29 \\
GPT-5.6 Luna & \textbf{51} & 25 \\
\bottomrule
\end{tabular}
\end{minipage}
\end{figure}

\paragraph{Average accuracy falls on every aspect in the fixed five-model length panel.} Meeting records are long, so we test how much length alone costs. We evaluated five Gemini models, which answered one fixed panel of test items at fifteen context lengths. The context length grows from including only the answer-bearing turns to the full transcript, and is then padded with unrelated meetings up to 128k tokens. As shown in Figure~\ref{fig:ladder}, mean accuracy falls on every aspect when the short-window rungs are compared with the padded rungs. It falls most on the items whose answer is to abstain, by 17 points, followed by Reference. Reasoning barely drops. Inception and Fate fall by about the same amount, so length does not explain the gap between them. We also pad every test item to 128k tokens, and find that \textbf{the four non-Lite Gemini models, GPT-5.6 Luna and GLM-5.2 lose one to three points of core score, while Gemini 3.5 Flash Lite and the two Gemma models lose eight to fifteen} (Appendix~\ref{app:blk1}).

\subsection{The Advocacy Pull}
\label{sec:labels}
\paragraph{Similarity-based tracers rarely retrieve the naming turn.} Trace analysis links the turns of a session by how similar they are, as fuzzy linkography does with sentence encoders \citep{smith2025fuzzy}. We use fuzzy linkography to find where an idea began. On the ideas whose naming turn and advocacy turn are separated, taken from every split, we rank every turn by its similarity to the idea statement, using BM25 and the two encoders used by fuzzy linkography. None shows a significant overall preference between the two turns: the advocacy turn is the closer one on 51\% to 54\% of the ideas, not significantly more than half, and each puts the naming turn first on only 12\% to 15\% of them (Table~\ref{tab:pull}). On the \SepTracerN{} separated pairs from all splits, the fixed fuzzy-linkography threshold leaves roughly a third of naming and advocacy turns unconnected. This is a different measure from the no-link rate of Table~\ref{tab:tracers}, which asks whether any turn clears the threshold.

\paragraph{Language models are pulled towards the advocate.} Asked for the turn that first named an idea, the two models find it about half the time, far more often than the tracers. Yet about a quarter of their answers still go to the advocacy turn, and these errors follow similarity. Where BM25 ranks the advocacy turn closer, the models answer it on about a third of the ideas, against a fifth where it does not, and the difference fades when the two turns are far apart (Table~\ref{tab:adv-cond}). Under paraphrase the pull persists for Gemini 3.7 Flash. Statements written from later mentions reduce advocacy answers but also reduce correct naming answers (Appendix~\ref{app:simtest}). The error distribution is therefore sensitive to how the idea is described; this control alone does not identify the mechanism behind the pull. Distinguishing an option list from advocacy can also require pragmatic judgement. When the naming and advocacy turns belong to different speakers, \textbf{answering with the advocacy turn can give credit to the advocate instead of the originator}. The benchmark evaluates the crediting of the originator, i.e., the turn and the person that first named an idea.

\subsection{Case Study: Credit Assignment in Meeting Summaries}
\label{sec:summaries}

Meeting summaries are what people read instead of the transcript, so they decide who is remembered for an idea. We ask four models, Gemini 3.7 Flash, GPT-5.6 Luna, Claude Opus 5 and GLM-5.2, to summarise each of the 90 test and development meetings. Each model receives a generic prompt and a credit-aware prompt, both requesting about 250 words; the latter also asks who proposed each idea and what was decided. Gemini 3.7 Flash additionally receives a 600-word credit-aware prompt as a length control. We split every summary into claims and link each claim to an idea in the record, which then tells whom the claim credits and what outcome it states. Details are presented in Appendix~\ref{app:summaries}.
\begin{figure}[t]
\centering
\begin{subfigure}[b]{0.48\linewidth}
\centering
\includegraphics[width=\linewidth]{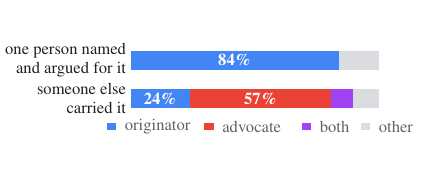}
\caption{Whom credit-aware summaries credit.}
\label{fig:summaries-a}
\end{subfigure}\hfill
\begin{subfigure}[b]{0.48\linewidth}
\centering
\includegraphics[width=\linewidth]{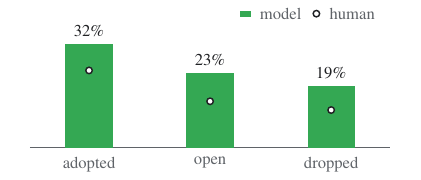}
\caption{Which proposals generic summaries mention.}
\label{fig:summaries-b}
\end{subfigure}
\caption{\textbf{Credit in meeting summaries.} Bars pool the four models; dots in (b) mark the human-written summaries provided with the corpora.}
\label{fig:summaries}
\end{figure}

\paragraph{Summaries erase credit, and when asked for it, they give it to the person who argued for the idea more often than to the originator.} Without being explicitly asked, only 22\% of LLM-written summary claims name someone, and the human-written summaries provided with the corpora name someone only 7\% of the time. When asked who proposed each idea, the models name someone on three claims in four. On ideas named and argued for by the same person, they credit that person 84\% of the time. Across the four models, \SummaryCarriedClaims{} credit-aware claims concern ideas named by one speaker and advocated by another (13 to 18 claims per model). On these claims, they credit only the advocate more than twice as often as only the originator, 57\% against 24\% (only-originator credit, excluding joint credit; Figure~\ref{fig:summaries}a). These results suggest that the phenomenon of advocacy pull of Section~\ref{sec:labels} affects the summaries that people read.

\paragraph{Summaries keep the ideas the group adopted and lose the rest.} A generic summary mentions 32\% of the adopted proposals but only 19\% of those it dropped (Figure~\ref{fig:summaries}b). With the number of mentions controlled, a dropped idea is still about half as likely to be mentioned. When a credit-aware summary does mention an idea the group left open, it reports the idea as decided on 24\% of these claims. Human summaries show both patterns too. Both errors concern how an idea ended, the aspect on which models fall short in Section~\ref{sec:frontier}.

\section{Related Work}
\label{sec:related}

Table~\ref{tab:compare} compares published NLP and HCI methods against requirements for idea provenance tracing.

\begin{table}[t]
\centering\scriptsize\setlength{\tabcolsep}{3pt}\renewcommand{\arraystretch}{1.0}
\caption{\textbf{Published methods and requirements for tracing provenance of ideas in conversations.} \colorbox{cyes}{$\checkmark$} recorded, \colorbox{cpart}{$\circ$} partial, \colorbox{cno}{--} absent; \emph{scored} means a mechanically checkable task exists. \textsc{CreativeTrace} is marked partial on cross-meeting because only the 35 AMI design series carry cumulative cross-meeting annotation (Appendix~\ref{app:corpus}).}
\label{tab:compare}
\resizebox{\linewidth}{!}{%
\begin{tabular}{@{}l@{\hspace{10pt}}cccccc@{}}
\toprule
Method & \shortstack{multi-party\\talk} & \shortstack{cross-\\meeting} & \shortstack{naming $\neq$\\advocacy} & \shortstack{typed\\lineage} & \shortstack{outcome,\\reason} & \shortstack{scored\\task} \\
\midrule
\multicolumn{7}{@{}l}{\emph{Meeting corpora and their tasks}} \\
meeting summarisation and QA \citep{zhong2021qmsum,hu2023meetingbank} & \cy & \cn & \cn & \cn & \cp & \cy \\
decision and action-item detection \citep{purver2007actionitems,fernandez2008decisions} & \cy & \cn & \cn & \cn & \cp & \cy \\
AMI argumentation, decision layers \citep{carletta2006ami} & \cy & \cn & \cn & \cp & \cp & \cn \\
team creative discussions, rated \citep{jiang2026trace} & \cy & \cn & \cn & \cn & \cn & \cn \\
\multicolumn{7}{@{}l}{\emph{Multi-party dialogue structure}} \\
discourse parsing, QA over chat \citep{asher2016stac,li2020molweni} & \cy & \cn & \cn & \cp & \cp & \cy \\
\multicolumn{7}{@{}l}{\emph{Creative process traces}} \\
individual creative logs \citep{coauthor_writing,xue2026crebench} & \cn & \cn & \cn & \cn & \cp & \cp \\
fuzzy-linkography traces \citep{smith2025fuzzy} & \cn & \cn & \cn & \cp & \cn & \cn \\
Idea Thread Mapper \citep{yuan2022ideathread} & \cp & \cy & \cn & \cp & \cn & \cn \\
\multicolumn{7}{@{}l}{\emph{Labels on text, not on talk}} \\
attribution; step-level process labels \citep{pareti2016parc,lightman2024verify} & \cn & \cn & \cn & \cn & \cn & \cy \\
long-context suites \citep{hsieh2024ruler,bai2024longbench} & \cp & \cn & \cn & \cn & \cn & \cy \\
\midrule
\rowcolor{ours}\textbf{\textsc{CreativeTrace}} & \cy & \cp & \cy & \cy & \cy & \cy \\
\bottomrule
\end{tabular}}

\end{table}

\paragraph{Evaluating creativity in language models.} Work on creativity in language models typically evaluates the outputs generated by a model. Novelty is measured as rarity against a reference corpus or a pre-training index \citep{liu2024infinigram,noveltydeath2026,genie2026}, as the originality of generated research ideas \citep{ruan2024liveideabench}, or as diversity across generations \citep{zhang2025noveltybench}, and \citet{nath2024characterising} find that the creative process itself is unmeasured. Yet creativity research defines a contribution by \emph{where it came from}, not only by \emph{what it looks like} \citep{runco2012standard,boden2004creative}, and people misattribute others' ideas to themselves reliably enough to make it an effect observable in laboratory conditions \citep{brown1989cryptomnesia}. A score over an output does not provide information on who contributed the idea. \textsc{CreativeTrace} evaluates this other aspect of creativity: whether a model can assign credit for the ideas in a recorded deliberation.

\paragraph{Creativity as a process.} HCI studies creativity as a process, and has the records of interactions but does not define a benchmark. Creative traces log human--AI writing at the keystroke \citep{coauthor_writing} and the branching histories of design tools \citep{hammad2026tracing}. Linkography supplies the vocabulary of design moves and the links between them \citep{goldschmidt2014linkography}, and knowledge-building research follows an idea as a thread across sessions \citep{yuan2022ideathread}. The nearest data corpus to ours, TRACE, records over a hundred teams solving creative problems, but describes each discussion by the trajectory of its sentence embeddings rather than by where its ideas came from \citep{jiang2026trace,hu2026multiagent}. When traces grew too many to code by hand, fuzzy linkography replaced the coder with a similarity threshold \citep{smith2025fuzzy}, an assumption no corpus could check because none carried annotated links. Innovation research separates generating an idea from championing it \citep{perrysmith2017journey}. \textsc{CreativeTrace} supplies the missing set of annotations and denotes naming and advocacy as separate turns. Building on these annotations, we establish the first test of the semantic similarity metrics against idea lineage annotations (Appendix~\ref{app:link-prediction}).

\paragraph{Understanding meetings and long contexts.} On the meeting corpora we use \citep{carletta2006ami,janin2003icsi}, existing tasks score an output of the meeting: summaries and question answering \citep{zhong2021qmsum,hu2023meetingbank,prasad2023meetingqa}, decisions and action items \citep{purver2007actionitems,fernandez2008decisions}, and effectiveness over time \citep{li2026meetingeffect}. Argument mining recovers claims and their relations \citep{lawrence2019argmining}, discourse parsing links nearby utterances \citep{asher2016stac,li2020molweni}, and idea tracking groups brainstormed ideas by content \citep{siangliulue2015ideation}. None of them asks who first raised an idea or what became of it. Long-context evaluation suites are closest in form to our task: they place a span in a long context and ask a model to find or use it \citep{kamradt2023niah,kuratov2024babilong,modarressi2025nolima,openai2024graphwalks,vodrahalli2024michelangelo,gemini2024mrcr,hsieh2024ruler,bai2024longbench,bai2025longbenchv2,wang2024loong,zhang2024inftybench,yen2025helmet}; however, whether the target is one inserted passage, several scattered facts or evidence spread across real documents, the task is to find the information or use what it says. In a meeting, different speakers often restate an idea already originated, in their own words, and the question concerns its history rather than its location. \textsc{CreativeTrace} asks such questions of real deliberation, each answered by a pointer to a turn and scored without a judge.

\section{Conclusion}
\label{sec:conclusion}

We introduced \textsc{CreativeTrace}, a benchmark for assigning credit in creative deliberation. The central idea is to record the whole life of each idea, from the turn that names it to the turn that settles it, so that every answer about credit can be checked against the conversation transcript. The records show where credit is easy to misread. The spark of the idea is often quiet, ideas are dropped late, and in ICSI and the other AMI meetings, speakers who talk more introduce more proposals without a higher adoption rate. All twelve evaluated LLMs locate where an idea began more reliably than they can trace it through the end of the conversation. A separate analysis of two models finds frequent confusion of naming with later advocacy. On the fixed context-length panel, average accuracy falls as context grows; the largest drop is on abstention items, followed by Reference among the five aspects. The same errors reach the meeting summaries that models write. These findings highlight credit assignment as a capability that current models have not mastered, and that turn-level records of deliberation can measure.

We produced annotation records covering two corpora of meetings in English. An eight-session pilot applies the same ontology to conversations with an AI assistant (Appendix~\ref{app:caps}); future work could extend this check to a larger and more diverse human--AI benchmark. Because every answer in our annotation schema can be verified automatically, free of a judge's biases, the same items could also serve as a verifiable reward for training models to follow a deliberation, complementing rewards drawn from the dynamics of the interaction itself \citep{gooding2025interaction}. Beyond training, the records could audit any tool that reports who contributed what, as the summary case study begins to do. We discuss limitations, future directions and broader implications in Appendix~\ref{app:discussion}.

\section*{Ethics Statement}

\textbf{Data provenance.} The AMI \citep{carletta2006ami} and ICSI \citep{janin2003icsi} corpora, both available on the University of Edinburgh's AMI  website, are CC-BY. We release a derived annotation layer and item set, keeping the original source and licence. Transcripts are already published and de-identified by their creators; we add no speaker information beyond anonymous identifiers and speaker roles.

\textbf{Human annotation.} The verification study (\S\ref{sec:human}, Appendix~\ref{app:verify}) was carried out by the authors of this paper on a web interface built for this project, in which each reader completed tutorial and calibration exercises before answering verification questions about test-split records without seeing the existing labels. The interface recorded only their answers, response times and an anonymous reader identifier, and the material they read consists of published, de-identified meeting transcripts.

\textbf{Responsible use.} The benchmark measures whether a model can reconstruct who proposed what and how it was decided. The same capability could be misused in other contexts, for example to profile individual participants. We release annotation over corpora collected with consent for research and do not release tooling aimed at unconsented meeting audio.

\section*{Reproducibility Statement}

The source corpora are public (\url{https://groups.inf.ed.ac.uk/ami/}). We release the annotation as a stand-off layer that points at turns by identifier and does not contain the transcripts: one JSON file per meeting with that meeting's annotation, the item set of each split, and an index with a checksum for every turn. A released script rebuilds the transcripts and every evaluation context from the source corpora and checks each against its checksum. Item generation is deterministic. The evaluator supports API, vLLM and plain-transformers backends and includes the trivial strategies of Table~\ref{tab:shortcut}; the twelve-model comparison reported here used API access. Every model was run at temperature zero under the prompt contract of Appendix~\ref{app:prompts}, which asks for the answer line alone, and Appendix~\ref{app:models} lists every model's identifier, access route, reasoning mode and run window. Unparsable output counts as wrong. Every reported number comes from a single run per model at temperature zero; the API runs consumed about eleven billion prompt tokens in all, three quarters of them in the 128k bucket, which at the providers' list prices of September 2026 comes to roughly 9,000 US dollars.

\bibliography{references}
\bibliographystyle{abbrvnat}

\appendix
\clearpage
\section*{Contents of the Appendix}
\begingroup\small
\newcommand{\apptocgroup}[1]{\par\medskip\noindent{\bfseries #1}\par\smallskip}
\newcommand{\apptocline}[2]{\noindent\hspace{1em}\hyperref[#1]{\makebox[1.6em][l]{\ref*{#1}}#2}\,\dotfill\,\pageref*{#1}\par}
\apptocgroup{Discussion}
\apptocline{app:discussion}{Limitations, Future Directions and Broader Implications}
\apptocline{app:caps}{Out-of-Domain Check: AI-Assisted Writing and Coding}
\apptocgroup{An ontology of idea provenance (Section~\ref{sec:schema})}
\apptocline{app:corpus}{Corpus Composition}
\apptocline{app:codebook}{Codebook}
\apptocline{app:pipeline}{Annotation Pipeline}
\apptocline{app:verify}{Verification Study}
\apptocgroup{What the Records Say About Credit Assignment (Section~\ref{sec:dual})}
\apptocline{app:labels-show}{Details of the Record Analysis}
\apptocgroup{From Idea Records to Idea Attribution Benchmark (Section~\ref{sec:items})}
\apptocline{app:families-def}{Question Families in Full}
\apptocline{app:splits}{Splits, Negatives and Strata}
\apptocline{app:baselines}{Baselines and Floors}
\apptocline{app:prompts}{Prompt Templates}
\apptocgroup{Benchmarking LLMs on creative credit assignment (Section~\ref{sec:eval})}
\apptocline{app:models}{Models Evaluated}
\apptocline{app:families}{Detailed Evaluation Results by Family}
\apptocline{app:protocols}{Details of the Locate-versus-Follow Experiments}
\apptocline{app:blk1}{Details of the Context-Length Experiments}
\apptocline{app:simtest}{Details of the Advocacy-Pull Experiments}
\apptocline{app:summaries}{Details of the Meeting-Summary Case Study}
\endgroup

\begin{figure}[H]
\centering
\includegraphics[width=\linewidth]{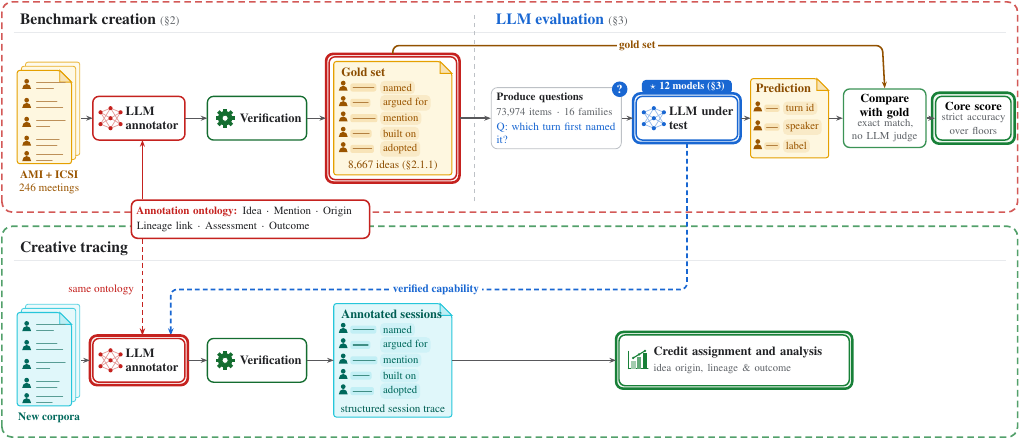}
\caption{\textbf{Overview of \textsc{CreativeTrace}.} \textbf{Top, benchmark creation and LLM evaluation.} An LLM annotator reads the \Nmeetings{} AMI and ICSI meetings under the annotation ontology of \S\ref{sec:schema} and proposes records. Verification keeps only records that pass a programmatic verifier, two blind LLM passes and human checks (\S\ref{sec:loop}), which gives the gold set of \Nunits{} ideas. From the gold set we produce 73,974 items in sixteen families (\S\ref{sec:items}). Each item puts a context, an idea and one question to the LLM under test; its prediction, a turn identifier, a speaker or a closed label, is compared with the gold by exact match, without an LLM judge, to give the core score (\S\ref{sec:eval}). \textbf{Bottom, creative tracing on new corpora.} The same ontology drives the LLM annotator on new transcripts, where an LLM whose capability was verified on the benchmark takes the annotator's role, verification is programmatic and LLM-only, and the annotated sessions serve credit assignment and analysis: where each idea began, what it built on and what became of it. Appendix~\ref{app:caps} tries this on eight human--AI sessions, where an author also checked every record. Solid arrows carry data; dashed arrows reuse the ontology or a model.}
\label{fig:overview}
\end{figure}

\medskip\noindent Figure~\ref{fig:overview} summarises the whole workflow: the top row builds the gold record and the benchmark from it and evaluates LLMs against the gold; the bottom row applies the same ontology to trace credit in new corpora.

\clearpage

\section{Limitations, Future Directions and Broader Implications}
\label{app:discussion}

\subsection{Limitations}

\paragraph{Two corpora of English meetings.} The annotation records cover the AMI and ICSI corpora, so every meeting is in English and held by working groups in Europe and the United States. Other languages and kinds of deliberation may trade ideas differently. The ontology itself does not depend on the setting. Applied to eight sessions in which a person works with an AI assistant, the ontology can be applied and the locate-versus-follow pattern reappears in this small pilot (Appendix~\ref{app:caps}).

\paragraph{Long contexts are built by padding.} A single meeting rarely exceeds a few tens of thousands of tokens, so the 128k contexts pad the transcript with unrelated meetings of the same corpus. Padding could be easier or harder to ignore than a group's own history. In a matched design that holds the annotation fixed, padding with unrelated meetings and adding the group's own earlier meetings cost BM25 a similar amount, with overlapping intervals (Appendix~\ref{app:blk1}).

\paragraph{The model set is bounded by budget.} We evaluate twelve models from five developers, spanning closed and open weights, sizes and reasoning modes. Three of them were not run at 128k, for cost. Because every answer is scored by exact match, adding a model needs no judge and no new annotation, and the evaluation is meant to be extended to new models.

\paragraph{Annotation by one model family.} The annotation pipeline ran on a Gemini model, and four of the five best-scoring models are Gemini models. These five lie within about two points of each other and their order changes with how \texttt{Q\_mention} is scored, so we draw no conclusion from that order. Neither finding depends on it. In strict accuracy, the locate-versus-follow gap is 31 to 36 points for the seven Gemini and Gemma models and 33 to 45 for the five models of other developers (Table~\ref{tab:gap-scoring}). Claude Opus 5 has the highest Inception accuracy of the twelve (81.2\%) and only the sixth-highest Fate accuracy (43.1\%). The advocacy pull appears in GPT-5.6 Luna as well as in Gemini 3.7 Flash (Appendix~\ref{app:simtest}).

\paragraph{Fine-grained objection categories overlap in design talk.} While turn pointers, coreference and coarse lifecycle stances reach high human agreement in the verification study (\S\ref{sec:human}, Appendix~\ref{app:verify}), strict nine-way agreement on objection categories is lower because speakers in product design meetings routinely blend technical feasibility, user ergonomics and physical form within a single objection, and because the reference annotation records a single primary category where human readers often select multiple coupled facets. Grouping intrinsic product, UX and technical objections separates them cleanly from extrinsic resource and organisational constraints (75.8\% agreement), blind adjudication and transcript checks upheld the annotated category on every disputed card, and the benchmark reports both strict and partial-credit diagnostics.

\paragraph{Scope rule and idea discovery.} By design, the ontology's scope rule admits ideas on a path to a decision, alternatives raised against them, and options that drew an explicit objection (Appendix~\ref{app:corpus}). Passing remarks that nobody took up are therefore excluded, so our findings on quiet sparks concern ideas that eventually entered the group's deliberation rather than all unrecorded remarks. Moreover, every benchmark item provides the idea statement and asks about its provenance, lineage or outcome; discovering ideas from an unsegmented transcript is out of scope here.

\paragraph{Co-author verification.} The verification study (\S\ref{sec:human}, Appendix~\ref{app:verify}) was conducted by co-authors trained under the codebook rather than external crowdworkers. Its agreement and confirmed-error figures therefore measure consistency under trained codebook reading rather than independent crowd agreement.

\subsection{Future Directions}

\paragraph{Training to follow a deliberation.} Every answer in the benchmark can be checked automatically against the records, free of a judge's biases. The training split could therefore serve as a verifiable reward for models that must follow an idea to its end, complementing rewards drawn from the dynamics of the interaction itself \citep{gooding2025interaction}. The locate-versus-follow gap gives such training a clear target.

\paragraph{Extending to human--AI co-creation.} People increasingly develop ideas together with AI assistants, in writing, coding and design. Our eight-session pilot applies the origin, lineage and fate records in this setting (Appendix~\ref{app:caps}); a larger benchmark would test how reliably these records generalise across tasks and users. Extending the record to other languages would test whether the advocacy pull is a property of conversation in general.

\paragraph{Credit-aware meeting assistants and summary audits.} The summary case study shows that the records can audit any tool that reports who contributed what. Meeting assistants could be evaluated, and trained, to credit the turn that first introduced an idea, to say when an idea was dropped, and to flag when an idea was left open.

\subsection{Broader Implications}

\paragraph{Who is remembered for an idea.} Records of meetings are increasingly written by models. Our results suggest that such records will credit the person who argued for an idea over the person who first introduced it, and will leave out ideas that were dropped without a word. Talking more already puts more ideas to a speaker's name (Appendix~\ref{app:labels-show}). A record that also credits the loudest turn would turn talk share into credit, at the expense of quieter contributors. Making credit checkable against the conversation is a step towards records that are fair to everyone in the room.

\paragraph{Intended use of the benchmark.} The records are built to evaluate systems that describe deliberation, not to score the people in it. A turn-level account of who contributed what could be misused to rank individuals at work. We release the benchmark for research on models, and the corpora it builds on were collected with participants' consent for research use.

\section{Out-of-Domain Check: AI-Assisted Writing and Coding}
\label{app:caps}
\newcommand{\CapsGain}{22.8}
\newcommand{\CapsGainLo}{14.4}
\newcommand{\CapsGainHi}{31.7}
\newcommand{\CapsOriginPos}{36}
\newcommand{\CapsOriginFull}{27}
\newcommand{\CapsOriginNone}{0}
\newcommand{\CapsItems}{167}
\newcommand{\CapsScored}{167}
\newcommand{\CapsRerun}{0}

The benchmark is built on spoken meetings among several people, but much creative work now happens between one person and an AI assistant. We therefore check whether the ontology, the floors and the main findings carry over to that setting.

\paragraph{Sessions and annotation.} We use eight anonymised real-world sessions in which a person works through a task with an AI assistant: two coding tasks and two writing tasks, each with the assistant in two configurations, one of them instructed to coach rather than to solve. These records differ from a meeting in every respect the ontology has to handle. There are two parties instead of four or more, and one of them is a model. The turns are written, about ten times as long as a meeting turn, and carry code and draft text. The conversation runs as questions and answers, so the person and the assistant first name about as many ideas each, and most ideas are problems rather than proposals, the reverse of the meetings. The annotation pipeline proposed the records, and an author verified each one against the sessions and corrected those that were wrong. The advocacy layer was not annotated, so the origin questions ask for the naming turn only. Five families of items were built from this annotation, and the sessions are excluded from every other statistic in the paper and from the released splits.

\paragraph{Results.} \textbf{The eight-session pilot shows reading gains and a locate-versus-follow gap in written work with an assistant} (Table~\ref{tab:caps}). BM25 recovers \CapsBMOriginHits{} of \CapsBMOriginN{} positive naming turns (\CapsBMOriginPct{}\%). Its overall naming accuracy happens to match always abstaining, but the two strategies answer different items correctly. The best trivial strategy reaches just under half overall, helped by the label families. With the session in front of it, Gemini 3.7 Flash gains \CapsGain{} points of strict accuracy over the same questions asked without it (95\% interval \CapsGainLo{} to \CapsGainHi). It finds the naming turn on \CapsOriginFull{} of the \CapsOriginPos{} naming questions with the session, and on none without it. The gap between locating and following also reappears. With the session, the model names the first speaker on nine items in ten and the naming turn on three in four, but the status of the idea at the end of the session on only half, no better than without the session. Most of these outcome errors are problems that were raised and left open, which the model reports as adopted or resolved.

\begin{table}[H]
\centering\footnotesize\setlength{\tabcolsep}{4pt}
\caption{\textbf{An eight-session pilot with an AI assistant.} Strict accuracy (\%) of the trivial strategies and of Gemini 3.7 Flash on eight AI-assisted writing and coding sessions, with the whole session, with the identifiers only and with the question only. Naming accuracy includes positives and negatives; BM25 and always-abstain have equal aggregate scores but correct answers on different items.}
\label{tab:caps}
\begin{tabular*}{\textwidth}{@{\extracolsep{\fill}}lrrrrrr@{}}
\toprule
system & all & \texttt{Q\_origin-a} & \texttt{Q\_credit} & \texttt{Q\_prov} & \texttt{Q\_outcome} & \texttt{Q\_anc} \\
\midrule
BM25 & 9.6 & 31 & 0 & 0 & 0 & 0 \\
best trivial strategy & 46.1 & 31 & 58 & 72 & 39 & 0 \\
always abstain & 9.6 & 31 & 0 & 0 & 0 & 0 \\
most recent turn & 0.6 & 2 & 0 & 0 & 0 & 0 \\
\midrule
Gemini 3.7 Flash, question only & 49.7 & 31 & 67 & 67 & 53 & 0 \\
Gemini 3.7 Flash, identifiers only & 44.9 & 10 & 72 & 75 & 47 & 0 \\
Gemini 3.7 Flash, whole session & 72.5 & 81 & 89 & 75 & 50 & 29 \\
\bottomrule
\end{tabular*}
\end{table}

\section{Corpus Composition}
\label{app:corpus}

Table~\ref{tab:corpus} gives the composition of the annotated corpus by part and by concept. The 35 AMI design series follow one team over four meetings; the 24 other AMI series and the 8 ICSI groups are annotated meeting by meeting. Only the design series carry cumulative cross-meeting annotation. Across train, development and test, the longest natural context is about \ContextAllMaxK{}k tokens; on test alone it is \CtxMaxK{} (Appendix~\ref{app:splits}).

The ideas themselves are given, not found: every item hands the model an idea and asks about its history, and the inventory of ideas has two sources. A third of the units are anchored in a summary, decision list or topic label of their meeting: whatever a summary names becomes a unit, whatever other rule might exclude it. For a quarter of all units the anchor is the corpora's own, written by people: a summary sentence for 23\% and a topic label alone for 2\%. The 29 AMI meetings outside the design scenario that have no summary were given one written by a model in the corpora's format, and 7\% of the units are anchored there. The rest were proposed by the annotation pipeline reading the transcript under the ontology's scope rule, which requires every idea on a descent path to an adopted or modified decision, the alternatives put forward against them, and any option explicitly objected to, and were then gated and audited like every other record (Appendix~\ref{app:pipeline}). Exhaustive corpus-wide recall of unstated ideas cannot be measured without re-annotating every meeting from scratch; instead, the verification study (Appendix~\ref{app:verify}) bounds missed origin turns within candidate sets and adds a linear read of twenty transcript windows, which flags about one candidate omission per sixty turns against about eight annotated units. Because every benchmark item supplies the target idea and asks about its history, item-level ground truth depends on the precision of the recorded unit rather than exhaustive discovery. A discovery task, in which a model lists the ideas of a meeting and is scored against the annotated units through their mention sets, is a natural extension for future work.

\begin{table}[H]
\centering\footnotesize\setlength{\tabcolsep}{4pt}
\caption{\textbf{Composition of the annotated corpus.} Tokens are cl100k; series-scoped series carry units and outcomes across meetings.}
\label{tab:corpus}
\begin{tabular}{lr}
\toprule
series / meetings & \Nseries{} / \Nmeetings{} \\
\quad AMI design (series-scoped) & 35 series \\
\quad AMI other (meeting-scoped) & 24 series \\
\quad ICSI (meeting-scoped) & 8 groups, 75 meetings \\
turns / tokens / speakers & \Nturns{} / \Ntokens{} / \Nspeakers{} distinct \\
idea units & \Nunits{} (proposal 76.0\%, problem 18.8\%, constraint 5.2\%) \\
mentions / lineage edges / assessments & \Nmentions{} / \Nedges{} / \Nassess{} \\
outcome rows / events & \Noutrows{} / \Nevents{} \\
origin provenance & no source stated 74.7\%, prior own 13.4\%, external 11.9\% \\
\bottomrule
\end{tabular}
\end{table}

\section{Codebook}
\label{app:codebook}

This is the operational form of the six records, condensed from the codebook that the annotation pipeline and the verification readers both use. Each record turns a construct from earlier work into a field of the transcript. The constructs were established in design studios, classrooms, laboratories and firms rather than in spontaneous multi-party speech, so the variables carry over but the operational definitions are ours, and the verification study (\S\ref{sec:human}) tests them. The paragraphs below give the fields of each record and the construct it comes from. Table~\ref{tab:rules} gives the rules that decide the hard cases; each exists because an audit found annotators, human or model, failing that distinction.

Each field is \emph{direct}, read off the transcript; \emph{judged}, assigned under a rule of Table~\ref{tab:rules}; or \emph{derived}, computed from other records.

\paragraph{Idea.} One proposition, the design move of protocol studies \citep{goldschmidt2014linkography,gero2004fbs}. Its \texttt{kind} is proposal, problem or constraint (judged), and its \texttt{statement}, denoted $s(u)$, is a short decontextualised proposition written by the annotator. Every family asks about an idea through its statement.

\paragraph{Mention.} Every turn that refers to the idea (direct), the idea thread of knowledge-building research \citep{yuan2022ideathread}, with the flags \texttt{non\_literal}, \texttt{restatement} and \texttt{deictic} (judged). Read by \texttt{Q\_mention}.

\paragraph{Origin.} The naming turn $t_{\text{name}}$ (\texttt{origin\_global}, direct), where origin marks creativity \citep{runco2012standard}; the advocacy turn $t_{\text{adv}}$ (\texttt{first\_proposal}, derived from the first \texttt{proposed} event), which separates generating an idea from championing it \citep{perrysmith2017journey}; and \texttt{provenance}, one of \texttt{conceived\_in\_trace}, \texttt{prior\_own} and \texttt{reported\_external} (judged). Read by \texttt{Q\_origin-a}, \texttt{Q\_origin-b}, \texttt{Q\_credit} and \texttt{Q\_prov}.

\paragraph{Lineage link.} A link from one idea to an earlier one (direct), the link of linkography \citep{goldschmidt2014linkography} and the building-on of group ideation \citep{kohn2011building}. Its relation is a descent (elaborate, specialise, generalise, combine) or a link (alternative, contrast, support, coordinate), and a descent carries a \texttt{transformation}, refinement or far transfer (judged). Read by \texttt{Q\_anc}, \texttt{Q\_rel}, \texttt{Q\_trans} and \texttt{T-anc}.

\paragraph{Assessment.} Turns that object to, support or enable an idea (direct), the criterion of design rationale \citep{maclean1991qoc,kunz1970ibis}, with a polarity relative to the idea and reason categories: technical, user requirement, cost, aesthetic, time, management directive, corporate identity, safety, other (judged). Read by \texttt{Q\_grounds}, \texttt{Q\_category}, \texttt{T-cf} and \texttt{T-constraint}.

\paragraph{Outcome.} The status at each cut, adopted, modified then adopted, abandoned or unresolved, with imposed for constraints and raised or resolved for problems (judged), the joint decision of conversation analysis \citep{stevanovic2012joint}. Each event that changes it carries a turn, an actor, a channel and the assessments that state its reason, or \texttt{NONE\_STATED} (direct). Read by \texttt{Q\_outcome}, \texttt{T-consensus} and \texttt{T-traj}.

\begin{table}[!t]
\centering\scriptsize\setlength{\tabcolsep}{3pt}
\caption{\textbf{Rules for the hard cases, with an example from the corpus.}}
\label{tab:rules}
\begin{tabularx}{\textwidth}{@{}l>{\raggedright\arraybackslash}X>{\raggedright\arraybackslash}p{4.6cm}@{}}
\toprule
record & rule & example \\
\midrule
\textbf{Idea} & One proposition per unit; a bundled decision sentence is split. & \emph{use conventional batteries}, \emph{batteries go weak} and \emph{rechargeable batteries with a base station} are three units. \\
 & A constraint is imposed from outside; a problem stands independently of any one proposal; a reason aimed at one proposal is an assessment, not a problem. & An instruction from management that the remote control only the television is a constraint. \\
 & Ritual talk yields no units unless the group decides something about its own work; a decision in the human summary always gets a unit. & Digit readings and microphone checks yield none. \\
\addlinespace
\textbf{Mention} & Any turn with content about the idea counts; bare backchannels do not. A joke about a dropped idea is a non-literal mention, not a revival. & \emph{Right.} and \emph{Yeah.} are not mentions. \\
\addlinespace
\textbf{Origin} & The naming turn is the earliest turn that names the specific option; generic topic talk does not count. & An option list counts only if the option appears in it. \\
 & Advocacy is the first turn that argues for the idea. A suggestion-form question counts; an open question about feasibility does not. Naming can never follow advocacy. & \emph{what about using X?} counts; \emph{do all remotes require batteries?} does not. \\
 & \texttt{reported\_external} needs explicit attribution in the turn; \texttt{conceived\_in\_trace} means no source was stated, not that the idea was new. & \emph{the company wants us to use the corporate colour} is reported; \emph{I think yellow works} is not. \\
\addlinespace
\textbf{Lineage link} & Descent runs forward in time: the source was named earlier. \texttt{combine} needs at least two parents and is not a narrowing of either. & \emph{colour} $\rightarrow$ \emph{yellow} is specialise. \\
 & A problem stated before the proposal that answers it is descent; stated afterwards to justify it, an unordered link. Resources an idea uses are not ancestors. & A dataset the idea relies on is not its parent. \\
\addlinespace
\textbf{Assessment} & Polarity is relative to the idea, not to the sentence's sentiment. An argument that one idea makes another possible is an enabling assessment, not a support link. & \emph{a big learning curve, yeah} supports the idea that avoids the learning curve. \\
\addlinespace
\textbf{Outcome} & Taking an idea on to report back is adoption via an action item; an explicit postponement is deferred or postponed; silence is unresolved. & An idea no one returns to ends unresolved, not abandoned. \\
 & Modified then adopted needs an adoption of the modified form; reshaped but undecided stays unresolved. Before an idea is left adopted, the final meeting's costing or cut round is checked for it. & Adoption by inertia is where audited errors concentrated. \\
\bottomrule
\end{tabularx}
\end{table}

\paragraph{Silence and naming.} No record describes intention. Advocacy is a speech act, provenance is an attribution the speaker made or did not make, and an abandonment reason is a reason someone stated. Where the transcript is silent, the record says so (\texttt{NONE\_STATED}, \texttt{unresolved}, no attribution) rather than infer. The released files keep the field names shown in typewriter type; the paper's names describe what each field measures, so the naming turn $t_{\text{name}}$ is \texttt{origin\_global} and the advocacy turn $t_{\text{adv}}$ is \texttt{first\_proposal}.

\paragraph{Annotated excerpts.}\label{app:examples} Figures~\ref{fig:example-refine} and~\ref{fig:example-separated} show what the annotation looks like on a real transcript. Both excerpts come from AMI design meeting IS1009b, the meeting summarised in Figure~\ref{fig:summary-example}. Long turns are abridged with [\ldots], and each annotated phrase is marked with the idea it belongs to. Below each excerpt, the record lists the annotation of every idea it touches. Ideas are numbered within their series, so U7 and U8 come from the first meeting of the series.

\definecolor{exName}{HTML}{D2E3FC}\definecolor{exAdv}{HTML}{FEEFC3}\definecolor{exObj}{HTML}{FAD2CF}\definecolor{exOut}{HTML}{CEEAD6}
\newcommand{\exname}[2]{\sethlcolor{exName}\hl{#1}\,{\scriptsize\textsf{[#2]}}}
\newcommand{\exadv}[2]{\sethlcolor{exAdv}\hl{#1}\,{\scriptsize\textsf{[#2]}}}
\newcommand{\exobj}[2]{\sethlcolor{exObj}\hl{#1}\,{\scriptsize\textsf{[#2]}}}
\newcommand{\exout}[2]{\sethlcolor{exOut}\hl{#1}\,{\scriptsize\textsf{[#2]}}}
\newcommand{\exturn}[2]{\par\noindent\makebox[6em][l]{\texttt{\scriptsize #1}}\textbf{#2:}~}
\tcbset{exbox/.style={colback=white, colframe=black!25, boxrule=0.5pt, arc=2pt, left=6pt, right=6pt, top=5pt, bottom=5pt, fontupper=\small, fontlower=\small, before upper={\setlength{\parskip}{3pt}}, before lower={\setlength{\parskip}{2pt}}}}

\paragraph{A proposal refined, objected to and dropped.} The marketing expert narrows an idea from the first meeting, controlling every household machine, to an entertainment set. The project manager then relays a directive from management that rules out both. The excerpt shows a lineage link, objections with their categories, a constraint imposed from outside the room, and two abandonments.

\begin{figure}[H]
\begin{tcolorbox}[exbox]
\exturn{IS1009b:30}{FIO089} Alright I I already did a little bit of research after our first meeting [\ldots] and it looks to me that \exobj{within the budget that we're looking at the uh the whole house idea really isn't gonna be possible.}{objection to U7: cost} [\ldots] And then I found on the internet from from my research that \exname{some extended electronic entertainment control should be possible.}{U20 named and argued for; specialises U7} At the budget that we're looking at [\ldots] we should be able to make it work the T\_V\_, the V\_C\_R\_, the stereo set um maybe something else cute like a coffee pot [\ldots]

\exturn{IS1009b:31}{FIE088} Uh okay, can can I at this point interject um something? Um we have received instruction from higher up that certain things should not be uh considered. [\ldots] \exname{according to to higher management the it should only control the T\_V\_,}{U16 named and imposed} \exobj{mostly because they feel that it's too comp complex a task to um to to include other things,}{objection to U7 and U20: directive, technical} and they are concerned with the time to market.

\exturn{IS1009b:33}{FIO084} Mm-hmm. Complicated, yeah, of course. Yeah.

\exturn{IS1009b:36}{FIE088} [\ldots] These were instructions from higher up so we have to eliminate uh these things, \exout{so it's only gonna be T\_V\_,}{U7 and U20 abandoned} [\ldots]
\tcblower
\textbf{U7} \emph{the remote should be multi-functional and control all the household machines} (proposal, first meeting). Objections at :30 (cost) and :31 (management directive, technical); abandoned at :36.\par
\textbf{U20} \emph{the remote controls the extended entertainment set: television, video recorder, stereo and one appliance} (proposal). Named and argued for at :30 by FIO089; conceived in the meeting; specialises U7 as a refinement; objection at :31; abandoned at :36.\par
\textbf{U16} \emph{the remote controls the television only, because controlling other devices is too complex} (constraint). Named at :31 by FIE088; reported from outside the room; imposed at :31.
\end{tcolorbox}
\caption{\textbf{A proposal refined, objected to and dropped.} IS1009b, turns 30 to 36. Blue marks where an idea is named, red an objection and green an outcome.}
\label{fig:example-refine}
\end{figure}

\paragraph{An idea named in passing and argued for by someone else.} The industrial engineer mentions animal shapes at the end of a long turn about a beep and a child lock. After twenty intervening turns, the marketing expert argues for the same idea, and the others take it up. The first speaker lists animal and ergonomic shapes as alternatives without selecting either; the later speaker supplies a reason for animal shapes, helping children remember where the remote is. The naming and advocacy turns belong to different speakers, illustrating the distinction tested in Section~\ref{sec:labels} and Figure~\ref{fig:example}.

\begin{figure}[H]
\begin{tcolorbox}[exbox]
\exturn{IS1009b:75}{FIO084} And ther there should be a beep if many buttons are pressed [\ldots] And there should be a child lock [\ldots] And uh different shapes that we can do like uh \exname{we can have you know a all animals shapes}{U50 named; specialises U8} or you know comfortable uh whi which can fit into your hands [\ldots]

\par\noindent\hspace*{6em}[\ldots] \textit{twenty turns on other features} [\ldots]

\exturn{IS1009b:96}{FIO089} Because we had something sort of sexy for adults and \exadv{we could have something sort of silly for children or a little animal shape or in a or a little elephant so they can remember where it is.}{U50 argued for}

\exturn{IS1009b:97}{FIO084} Mm-hmm.

\exturn{IS1009b:98}{FIE088} Yeah. Silly for children. {\scriptsize\textsf{[U50 mentioned]}}

\exturn{IS1009b:99}{FIO084} Yeah, for children, yeah exactly. Yeah, that's what, yeah.

\exturn{IS1009b:100}{FIE088} Like an animal or {\scriptsize\textsf{[U50 mentioned]}}

\exturn{IS1009b:101}{FIO087} Like a doll, or {\scriptsize\textsf{[U50 mentioned]}}
\tcblower
\textbf{U50} \emph{the remote is shaped like an animal} (proposal). Named at :75 by FIO084; argued for at :96 by FIO089; conceived in the meeting; specialises U8, \emph{the remote should have an unusual shape} (first meeting); mentioned at :75, :96, :98, :100, :101 and :216; still unresolved at the end of the meeting.
\end{tcolorbox}
\caption{\textbf{An idea named in passing and argued for by someone else.} IS1009b, turns 75 to 101. Blue marks the naming turn and yellow the advocacy turn.}
\label{fig:example-separated}
\end{figure}

\section{Annotation Pipeline}
\label{app:pipeline}

The annotation was written by an agent loop on Gemini 3.6 Flash with three tools over the corpus: full-text and BM25 search over the transcript of the series being analysed, read access to the existing annotation and to the codebook of Appendix~\ref{app:codebook}, and a code interpreter in which the verifier and the item generator run. For each series it reads the meetings in order, proposes the mechanical layer (units with statements and naming spans, mentions, assessments, edges) and the decision layer (provenance, per-meeting status, events, confidence) into two files, runs the verifier, and revises until the verifier passes. Every record carries the verbatim quote and turn ids that justify it, so that any record can be checked against the transcript.

Analysis runs series by series in chronological order and, during this first stage, append-only: a meeting that has passed is extended by later meetings, not rewritten, and a versioned audit of the whole annotation follows later. The verifier is a gate rather than advice, and nothing enters the annotation until it passes. Every one of its checks was a real error before it became a check, a mention before the origin, an advocacy event before the naming turn, a descent edge that runs backwards in time, a status that contradicts the last event, an origin whose quote is not in the turn, a unit with no mention, and the like; it checks consistency between records and between records and transcript, and it cannot check that a judgement is right. Correctness is what the adjudication packs, the audit and the verification study of \S\ref{sec:human} address.

Six judgements the codebook underdetermines were settled by repeated sampling rather than by one pass: whether an objection invokes a stated constraint; whether a reason is stated at all for an abandonment; whether an idea's own statement gives away the reason; which of two siblings sharing a turn was adopted and which dropped; whether a unit already appeared in an earlier meeting of a block; and whether a counterfactual unit has an unannotated reason. Each became a pack (Table~\ref{tab:packs}). A pack compiles one card per case from the annotation and the transcript; a card carries the unit statement, the turns the question is about with a fixed window around them, and any candidate list the question needs, and never the existing answer. Two passes receive the same cards in independent sessions with no shared state; a card is kept when both give the same answer, otherwise it goes to a third pass with the full transcript, and if that pass sides with neither, or the question is one of the two packs routed straight to people, to the human queue. The two passes are the same model reached through its API under two different prompts, so their agreement is evidence of stability, not of correctness, and their errors are not independent; the verification study is what turns agreement into validation. Where the two passes disagreed, the third pass's resolutions split evenly between the two original verdicts, which is what one expects if the disagreements were genuine difficulty rather than one pass being systematically wrong.

\begin{table}[H]
\centering\footnotesize\setlength{\tabcolsep}{3pt}
\caption{\textbf{The six adjudication packs, cards per stage.} \emph{passes} are the cards the blind passes settled, \emph{human} the cards routed to people.}
\label{tab:packs}
\begin{tabular}{llrrr}
\toprule
pack & question & cards & passes & human \\
\midrule
recurrence & appears in an earlier meeting? & 250 & 250 & 0 \\
constraint link & objection invokes a stated constraint? & 270 & 260 & 10 \\
sibling swap & of two siblings at one turn, which was adopted? & 393 & 355 & 38 \\
reason stated & a reason stated for the abandonment? & 352 & 310 & 42 \\
statement leak & statement gives away its own answer? & 361 & 355 & 6 \\
reason completeness & a dropping reason left unannotated? & 121 & 105 & 16 \\
\bottomrule
\end{tabular}
\end{table}

\phantomsection\label{app:integrity}
A final integrity pass over every annotation file found ten defect classes that would have placed an item's answer outside its own context or contradicted it, rows citing a later meeting and advocacy events preceding their origin among them. Mechanical classes were repaired automatically; judgement classes were adjudicated case by case against the transcript, every decision carrying a verbatim quote.

\section{Verification Study}
\label{app:verify}

The annotation was built with a model-assisted pipeline, so its records must be checked against the transcript by readers independent of the pipeline. We run two checks on the test split. Co-authors trained on the ontology judge a stratified sample of records on blinded cards, and four language models from three developers read the full generated card bank under the same codebook, testing whether the annotation favours the model family that helped build it.

A \emph{verification card} is one display in the annotation interface, presenting an idea statement, relevant transcript excerpts and one or more questions about the annotation. A card may therefore yield multiple judgements, and is distinct from a benchmark item used to evaluate an LLM. During the main verification phase, the existing annotation labels are hidden.

\paragraph{Validation setup.} The co-author study runs in six steps.
\begin{enumerate}[leftmargin=*, itemsep=2pt, topsep=3pt]
\item \textbf{Organise record types into queues.} Nine card types cover every annotated layer of Section~\ref{sec:schema}: \emph{mention} and a lexical-trap \emph{non-mention probe} for Mentions; \emph{naming turn}, \emph{advocacy} and \emph{provenance} for Origins; \emph{lineage link} (pooling link, transformation and unlinked-pair cards) for Lineage; and \emph{outcome events} (Outcomes) alongside abandonment \emph{grounds} and \emph{reason category} (Assessments) for Fate. Because each type has its own codebook rule, we partition them into eight queues completed by co-authors trained on the ontology, with no reader assigned to a type they helped adjudicate.
\item \textbf{Train and calibrate.} Before entering the main queue, each reader completes practice cards that reveal the answers and scored calibration cards. Any type with a low calibration score adds extra calibration cards before main annotation begins.
\item \textbf{Judge blinded cards.} Unit-level cards ask one closed question about the idea; turn-level cards show one idea alongside up to five candidate turns in short transcript windows and ask one question per turn (Table~\ref{tab:human-study}). Readers may choose \emph{can't tell} and can expand the full turn or surrounding dialogue on click; naming and advocacy cards include plausible earlier turns so readers can flag missed origins. Across the eight queues, readers completed 263 cards: 233 randomly sampled test cards, 22 cards oversampling turns where frontier models disagreed with the annotation (on naming, outcome events and abandonment grounds), and 8 interleaved control cards (41 control row or card judgements).
\item \textbf{Measure cross-queue overlap.} Each reader also judges five cards drawn from a neighbouring queue, giving double-reader coverage on six judgement-heavy types (\emph{mention}, \emph{advocacy}, \emph{lineage link}, \emph{outcome events}, \emph{grounds} and \emph{reason category}). Because overlap samples are small and label marginals are skewed, we report inter-reader reliability with Gwet's $\text{AC1}$.
\item \textbf{Mix known-answer controls.} Control cards with a verified answer are interleaved into the queues and scored under strict exact match.
\item \textbf{Adjudicate disagreements against the transcript.} Every judgement that differs from the annotation goes through a blind comparison, which presents the competing answers in random order without marking the annotation, and each disagreement is checked directly against the transcript records by an author.
\end{enumerate}
Separately, to estimate how many in-scope ideas the pipeline omitted, an independent model scan read twenty windows of sixty turns in full, drawn from the test split in proportion to each corpus, and listed candidate omissions against the annotated units in each window.

\begin{table}[H]
\centering\footnotesize\setlength{\tabcolsep}{4pt}
\caption{\textbf{Card design, calibration, control rows and initial confirmed errors in the verification study.} Eight queues (263 cards in total: 233 random-stratum test cards, 22 model-disagreement cards and 8 interleaved control cards) cover the record types on the test split (\emph{lineage link} pools 26 link, 5 transformation and 4 unlinked-pair cards). Readers complete tutorial and scored calibration cards before the main queue, with known-answer control rows interleaved and scored by strict exact match.$^{a}$ \emph{Confirmed error}: initial pre-audit share of judged records found wrong by blind comparison and author transcript checks, which prompted the corpus-wide audit of separated ideas. $^{a}$Under coarse matching, both \emph{reason category} control judgements included the annotated primary category alongside coupled facets, and both \emph{lineage link} judgements matched the parent idea.}
\label{tab:human-study}
\begin{tabularx}{\textwidth}{@{}ll>{\raggedright\arraybackslash}Xrrrr@{}}
\toprule
aspect & record type & question on the card & \shortstack{cards\\presented} & calibration & control & confirmed error \\
\midrule
Reference & mention & Does the turn refer to the idea? & 30 & 40/40 & 7/8 & 12.9\% \\
 & non-mention probe & Does this similar-looking turn refer to the idea? & 30 & 30/30 & 5/5 & 0.0\% \\
Inception & naming turn & Does the highlighted turn bring up the idea? & 30 & 21/24 & 4/4 & 2.6\% \\
 & advocacy & Does the speaker argue for the idea? & 22 & 13/13 & 4/4 & 31.4\% \\
 & provenance & Where does the speaker say the idea comes from? & 14 & 3/3 & -- & 35.7\% \\
Lineage & lineage link & Does B build on, compete with or sit alongside A? & 35 & 4/6 & 1/2$^{a}$ & 8.8\% \\
Fate & outcome events & What does the turn do to the idea? & 36 & 40/40 & 5/8 & 14.3\% \\
 & grounds & Do these turns state why the idea was dropped? & 33 & 24/24 & 8/8 & 14.8\% \\
 & reason category & Is the turn an objection, support or enabling statement, and for what reason? & 33 & 10/10 & 0/2$^{a}$ & 0.0\% \\
\midrule
\multicolumn{2}{@{}l}{total across eight queues} & unit- and row-level verification cards on the test split & 263 & 185/190 & 34/41 & 10.4\% \\
\bottomrule
\end{tabularx}
\end{table}

\paragraph{Error diagnosis and targeted audit.} \textbf{Blind adjudication and transcript checks found a 10.4\% initial error rate concentrated in separated origins, which a corpus-wide audit then resolved.} Across the 255 non-control cards (776 unique scored records before the audit), 166 records drew a differing human judgement; adjudication sided with the annotation on 82, with the reader on 81 and with neither on 3, giving an initial confirmed error rate of 10.4\% (Table~\ref{tab:human-study}). Turn pointers were rarely wrong: 2.6\% on naming rows, 0.0\% on the non-mention probe, 8.8\% on lineage links and 12.9\% on mentions. Confirmed errors concentrated in two origin fields that turn on pragmatic intent: the advocacy turn (31.4\%) and stated provenance (35.7\%, on 14 cards), mostly where a naming turn already argued for the idea through a suggestion-form question or stated reason while the pipeline placed the first argument later. Following this diagnosis, we audited the naming, advocacy, provenance and category records of every separated idea across the entire corpus under explicit rules and verified corrections via a human spot-check. Rescoring the readers' unchanged judgements against the final audited annotation yielded strict agreement of \HumanAdvocacyPct{}\% on advocacy, 64.3\% on provenance and 82.0\% overall (and raised the four model readers of Table~\ref{tab:llm-readers} by 10 to 15 points on advocacy as well).

\begin{figure}[H]
\centering
\includegraphics[width=\textwidth]{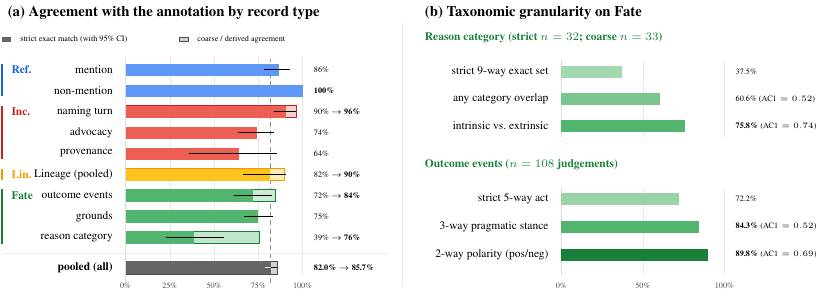}
\caption{\textbf{Human verification agreement across record types and taxonomic granularities.} \textbf{(a)} Per-judgement strict exact-match agreement (solid bars, with 95\% unit-bootstrap intervals) and coarse or derived agreement where defined (shaded extensions) on the randomly sampled test records (233 random-stratum cards across the 263-card queues, 735 judgements), scored against the released annotation. The dashed vertical line marks pooled strict agreement (82.0\%, rising to 85.7\% under coarse matching). \textbf{(b)} Granularity ladder on Fate: strict objection-category agreement is 37.5\% over \CategoryStrictN{} random cards; the reported overlap and grouped-category estimates (60.6\% and 75.8\%) use all \CategoryCoarseN{} cards, including \CategoryControlN{} control, and therefore are not a matched comparison with the strict random-stratum estimate ($\text{AC1} = 0.74$ for grouped categories); on outcome events ($n = 108$ judgements), grouping adjacent intensities into three-way stances raises agreement from 72.2\% to 84.3\%.}
\label{fig:human-study}
\end{figure}

\paragraph{Agreement with the released annotation.} \textbf{Scored against the released annotation without altering any human answer, reader judgements agree on 82.0\% of records strictly and 85.7\% under coarse matching.} Across the 735 randomly sampled judgements (233 random-stratum cards across the eight queues; Figure~\ref{fig:human-study}a), pooled strict exact-match agreement is 82.0\% [78.5, 85.3] per judgement (81.6\% [77.8, 85.0] by card or row majority). Agreement is highest on Reference at 93.5\% [90.0, 95.9]: 86.4\% on mentions (overlap $\text{AC1} = 0.90$) and 100.0\% on the non-mention probe. Inception reaches 83.3\% [77.0, 88.2]: 90.4\% on naming rows, rising to 96.2\% on the derived first-naming turn and speaker credit (with only 4.3\% of earlier candidate turns judged to mention the idea), \HumanAdvocacyPct{}\% on advocacy rows ($\text{AC1} = 0.53$), and 64.3\% on three-way provenance. The pooled Lineage aspect reaches 81.6\% [66.6, 90.8] over \LineagePooledN{} judgements across link, unlinked-pair and transformation cards, rising to 89.5\% when scoring the parent-idea pointer alone. On the oversampled stratum where frontier models disagreed with the annotation (88 records across 22 cards), human agreement remains close to the random stratum on naming turns (83.3\%, with 100\% agreement on speaker credit) and abandonment grounds (72.2\%), and on outcome events (68.8\%) reader majorities side with the annotation 9 to 1 over the frontier model and reach 90.0\% agreement on derived idea status. Broken down by the slices central to our claims, agreement stays high on separated ideas (100.0\% on 4 naming rows and 75.0\% on 28 advocacy rows, against 90.0\% and 72.7\% on unseparated ideas) and is no lower on open outcomes than on settled ones (75.0\% against 69.6\% on outcome-event rows; 69.2\% against 64.3\% on derived status). On the 21 \texttt{Q\_origin-b} test items covered by the random advocacy cards, all twelve models score between 33.3\% and 66.7\% (Claude Opus 5 highest at 66.7\%, Gemini 3.6 and 3.5 Flash at 61.9\%, Gemini 3.7 Flash at 57.1\%), below human row agreement on the same cards (\HumanAdvocacyPct{}\%).

\paragraph{Granularity on Fate.} \textbf{Most differences on Fate reflect coupled design reasons or adjacent pragmatic intensities rather than opposing readings.} Fate reaches 68.7\% [62.7, 74.1] under strict matching and 79.4\% under coarse matching (Figure~\ref{fig:human-study}b). Abandonment-reason spans (\texttt{grounds}) reach 75.0\% strict agreement ($\text{AC1} = 0.82$). On outcome events, strict five-way agreement is 72.2\%, because most differences swap adjacent intensities of the same polarity (such as proposing versus discussing, or opposing versus dropping); grouping acts into three pragmatic stances (propose or discuss, adopt, oppose or drop) raises agreement to 84.3\% ($\text{AC1} = 0.52$), and two-way polarity reaches 89.8\% ($\text{AC1} = 0.69$). On nine-way objection categories, strict set equality is 37.5\% [21.9, 53.1] across \CategoryStrictN{} random-stratum cards (38.9\% per judgement), because the annotation records a single primary category on 97\% of cards whereas the multi-select interface invites readers to add coupled facets. Adjudication and transcript checks upheld the primary annotated category on all 20 disputed cards, so these differences come from added secondary categories rather than wrong primary labels. The coarse analysis includes all \CategoryCoarseN{} cards (the \CategoryStrictN{} random cards plus \CategoryControlN{} control) and gives 60.6\% agreement when crediting any overlap with the annotated category ($\text{AC1} = 0.52$), and 75.8\% when grouping intrinsic product, user-experience and technical reasons against extrinsic cost, time and organisational constraints ($\text{AC1} = 0.74$); these estimates use a different denominator from strict agreement.

\paragraph{Omission check.} \textbf{An independent model scan finds about one candidate omission per sixty turns.} Across the twenty windows, the auditor flagged 0.9 candidate omissions per window at medium confidence (95\% interval 0.55 to 1.35) and 1.6 counting low-confidence candidates, against 7.9 annotated units recorded per window. Most candidates are problems introduced in passing that motivate an annotated proposal, rather than proposals of their own.

\paragraph{Readers from other model families.} \textbf{Claude Opus 5 agrees with the annotation as often as the pipeline's own family.} To test for generator bias across the full generated bank of 608 verification cards (from which the human queues were sampled, with the three Lineage subtypes listed separately), four models from three developers answered every card under the co-author codebook: Gemini 3.6 Flash, Gemini 3.7 Flash, GPT-5.6 Luna and Claude Opus 5 (Table~\ref{tab:llm-readers}). Each prompt includes the full turn and surrounding context that human readers open on demand. On the 567 random-stratum cards, Claude Opus 5 agrees with the annotation at 81.0\%, matching Gemini 3.6 Flash (81.8\%) and Gemini 3.7 Flash (82.4\%) within their confidence intervals. GPT-5.6 Luna, the weaker of the two external readers on the benchmark itself, agrees on 74.2\%. Comparing Table~\ref{tab:llm-readers} with Figure~\ref{fig:human-study} also highlights complementary strengths: model readers follow the single-category convention on \emph{reason category} more closely than multi-selecting humans (68\% to 82\% vs.\ 37.5\% strict, matching humans' 75.8\% coarse agreement), whereas humans substantially outperform single-card model readers on \emph{lineage link} (\LineageLinkPct{}\% over \LineageLinkN{} lineage-link judgements, excluding the unlinked and transformation subtypes, vs.\ 57\% to 63\%).

\begin{table}[H]
\centering\footnotesize\setlength{\tabcolsep}{3pt}
\caption{\textbf{Claude Opus 5 agrees with the annotation as often as the Gemini readers do, GPT-5.6 Luna less often.} Agreement with the annotation (\%) of four model readers across the full bank of verification cards (random-stratum cards shown per record type; pooled rows report both the 567 random cards and all 608 cards, with 95\% bootstrap intervals over units). AC1 is Gwet's agreement among the four readers.}
\label{tab:llm-readers}
\begin{tabular*}{\textwidth}{@{\extracolsep{\fill}}llrrrrrr@{}}
\toprule
aspect & record type & cards & Gemini 3.6 Flash & Gemini 3.7 Flash & GPT-5.6 Luna & Claude Opus 5 & AC1 \\
\midrule
Reference & mention & 75 & 78.7 & 81.7 & 65.7 & 78.7 & 0.78 \\
 & non-mention probe & 45 & 100.0 & 100.0 & 95.6 & 96.0 & 0.96 \\
Inception & naming turn & 60 & 90.0 & 90.0 & 89.2 & 92.1 & 0.92 \\
 & advocacy & 63 & 77.7 & 74.1 & 74.1 & 78.6 & 0.80 \\
 & provenance & 60 & 81.7 & 88.3 & 75.0 & 90.0 & 0.79 \\
Lineage & lineage link & 60 & 58.3 & 61.7 & 56.7 & 63.3 & 0.71 \\
 & unlinked pair & 12 & 83.3 & 75.0 & 66.7 & 75.0 & 0.76 \\
 & transformation & 12 & 83.3 & 83.3 & 83.3 & 83.3 & 1.00 \\
Fate & outcome events & 60 & 70.0 & 69.2 & 55.4 & 64.6 & 0.78 \\
 & grounds & 60 & 80.8 & 80.8 & 74.6 & 79.2 & 0.81 \\
 & reason category & 60 & 78.3 & 81.7 & 68.3 & 78.3 & 0.86 \\
\midrule
\multicolumn{2}{l}{pooled, random cards} & 567 & 81.8 [79.5, 84.0] & 82.4 [80.1, 84.6] & 74.2 [71.6, 76.7] & 81.0 [78.7, 83.2] & 0.87 \\
\multicolumn{2}{l}{pooled, all cards} & 608 & 81.2 [79.1, 83.2] & 81.9 [79.7, 83.9] & 73.7 [71.2, 76.0] & 80.2 [77.9, 82.4] & 0.87 \\
\bottomrule
\end{tabular*}
\end{table}

\section{Details of the Record Analysis}
\label{app:labels-show}

This section gives the evidence behind the two discoveries of Section~\ref{sec:dual} and Figure~\ref{fig:process}, and reports a third, on how much speakers talk.

\paragraph{The spark is quiet.} Table~\ref{tab:origins} shows how proposals enter the record. Most are named and argued for in the same turn. The rest are either argued for in a later turn or never argued for at all. Most never-argued proposals are decisions reported as already taken, so the group adopts them without discussion. When naming and advocacy fall in different turns, about half of the ideas are carried by someone other than the speaker who named them. The advocacy turn usually follows within a few turns and rarely crosses a meeting boundary.

\begin{table}[H]
\centering\footnotesize\setlength{\tabcolsep}{6pt}
\caption{\textbf{One proposal in five is not named and argued for in the same turn.} Shares of proposals by where they are first argued for, with the never-argued and the separated proposals broken down further. \emph{Adopted without discussion}: adopted as a decision reported as already taken. \emph{Carried by someone other than the namer}: the advocacy turn is spoken by a different participant.}
\label{tab:origins}
\begin{tabular}{lr}
\toprule
\multicolumn{2}{l}{\emph{all proposals}} \\
\quad named and argued for in the same turn & \PctSameProp{} \\
\quad argued for in a later turn (separated) & \PctSepProp{} \\
\quad never argued for & \PctNeverProp{} \\
\multicolumn{2}{l}{\emph{never-argued proposals}} \\
\quad adopted without discussion & \PctNeverPresup{} \\
\multicolumn{2}{l}{\emph{separated proposals}} \\
\quad carried by someone other than the namer & 49\% \\
\quad turns from naming to advocacy (median) & 6 \\
\quad advocacy in a later meeting & 7\% \\
\bottomrule
\end{tabular}
\end{table}

\paragraph{The naming turn is easy to miss.} Table~\ref{tab:spark} compares the two turns of each separated idea. The naming turn is longer, more often lists several options or trails off, and less of it is about the idea. Similarity measures do not pick up this difference: the two sentence encoders of fuzzy linkography rank the advocacy turn closer to the idea statement on 53\% and 51\% of the separated ideas, and BM25 on 54\%, none significantly more than half (Table~\ref{tab:adversary}).

\begin{table}[H]
\centering\footnotesize\setlength{\tabcolsep}{6pt}
\caption{\textbf{The naming turn is longer and less focused on the idea than the advocacy turn.} Properties of the two turns of every separated idea. \emph{Lists alternatives}: the turn contains \emph{or} or \emph{either}. \emph{Trails off}: the turn does not end in a full stop, question mark or exclamation mark, or has three words or fewer. \emph{Content words about the idea}: the share of the turn's content words that also occur in the idea statement. \emph{Ranked closer}: the share of the 308 pairs of the similarity test (Table~\ref{tab:adversary}) on which MiniLM ranks this turn above the other.}
\label{tab:spark}
\begin{tabular}{lrr}
\toprule
 & naming turn & advocacy turn \\
\midrule
words (median) & 34 & 26 \\
over 50 words & 36\% & 23\% \\
lists alternatives (\emph{or}, \emph{either}) & 31\% & 21\% \\
trails off & 38\% & 32\% \\
content words about the idea (mean) & \DensName{} & \DensAdv{} \\
ranked closer to the idea statement & 47\% & 53\% \\
\bottomrule
\end{tabular}
\end{table}

\paragraph{Ideas are dropped late.} Table~\ref{tab:settle} splits, by corpus, the time from naming a proposal to its first adoption or abandonment. In every corpus an adopted idea is settled sooner than a dropped one, although in ICSI the gap is not significant. Most dropped ideas do get a reason, but often not near the drop: a blind re-reading of a sample of abandonments puts the share with no reason stated within six turns of the drop at about one in five, and at about one in eight anywhere in the meeting. A dropped idea rarely comes back: over a third are mentioned again after they are dropped, but almost none of these, about one in a hundred, is adopted in the end. The status a model has to read is therefore often that nobody returned to the idea, and those are the outcome items models miss most (Table~\ref{tab:outcome-evidence}).

\begin{table}[H]
\centering\footnotesize\setlength{\tabcolsep}{5pt}
\caption{\textbf{Dropped proposals are settled later than adopted ones.} Turns from the naming turn to the first adoption or abandonment, for proposals that end adopted or dropped.}
\label{tab:settle}
\begin{tabular}{lrrrr}
\toprule
 & \multicolumn{2}{c}{median turns} & \multicolumn{2}{c}{settled within 10 turns} \\
\cmidrule(lr){2-3}\cmidrule(lr){4-5}
corpus & adopted & dropped & adopted & dropped \\
\midrule
AMI design & 52 & 135 & 33\% & 19\% \\
AMI other & 2 & 17 & 78\% & 40\% \\
ICSI & 3 & 6 & 75\% & 66\% \\
\midrule
all & 5 & 61 & 63\% & 30\% \\
\bottomrule
\end{tabular}
\end{table}

\begin{figure}[H]
\centering\footnotesize
\includegraphics[width=\linewidth]{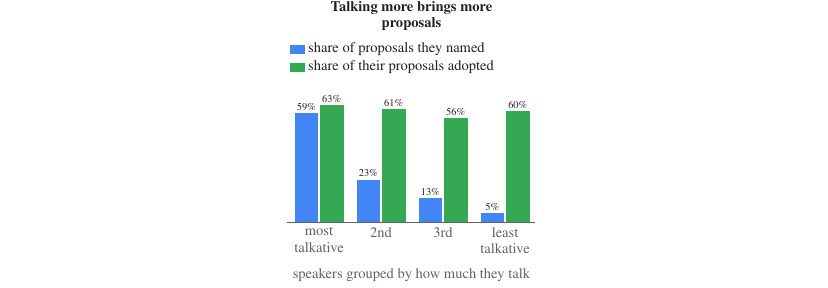}
\vspace{-2mm}
\caption{\textbf{Talking more brings more proposals with a similar adoption rate.} The share of proposals named and the adoption rate of Table~\ref{tab:talk}. In the ICSI and other AMI meetings, the speakers who talk most name most of the proposals, but the proposals of every group of speakers are adopted at about the same rate.}
\label{fig:talk}
\end{figure}

\paragraph{More talk brings more proposals without a higher adoption rate.} In the ICSI meetings and the other AMI meetings, we group the speakers of each meeting by their share of the tokens spoken. Table~\ref{tab:talk} shows that every group names about four ideas per thousand tokens. A group's share of the ideas therefore tracks its share of the talk: the most talkative quarter of speakers account for 58\% of the talk and name 59\% of the proposals, and the least talkative quarter for 5\% of the talk and 5\% of the proposals (Figure~\ref{fig:talk}). Yet the proposals of every group are adopted at about the same rate, with overlapping intervals (60\% for the least talkative quarter, 63\% for the most talkative). Talking more generates more ideas, but it does not make them more likely to be taken up.

\begin{table}[H]
\centering\footnotesize\setlength{\tabcolsep}{5pt}
\caption{\textbf{Talkative speakers name more proposals, with a similar adoption rate.} Speakers of the ICSI and other AMI meetings, grouped within each meeting by their share of the tokens spoken. \emph{Share of ideas}: the group's share of the proposals named, as in Figure~\ref{fig:talk}. \emph{Ideas per 1k tokens}: ideas of every kind a group names per thousand tokens it speaks. The four adoption rates have overlapping 95\% intervals from resampling series.}
\label{tab:talk}
\begin{tabular}{lrrrr}
\toprule
speakers & share of talk & share of ideas & ideas per 1k tokens & proposals adopted \\
\midrule
most talkative & 58\% & 59\% & 3.95 & 63\% \\
second & 23\% & 23\% & 3.73 & 61\% \\
third & 14\% & 13\% & 3.83 & 56\% \\
least talkative & 5\% & 5\% & 4.00 & 60\% \\
\bottomrule
\end{tabular}
\end{table}

\section{Question Families in Full}
\label{app:families-def}

This section defines the sixteen question families of Section~\ref{sec:items}. Table~\ref{tab:families} gives, for each family, the question it asks, the field of the record it reads, the form of its answer, its item counts and an example.

\paragraph{Exact-match scoring.} Every answer is a turn, a participant, a list of identifiers or a closed label, compared exactly against the annotation. Strict accuracy counts a set family right only when the predicted set equals the annotated set, and an abstention only when the annotated answer is to abstain. Output that does not parse is wrong. The scorer is tested as an instrument: every annotated answer, fed back as a prediction, scores exactly right on every family.

\paragraph{Question families and scoring tiers.} A \texttt{Q} family reads one field of the record. A \texttt{T} family traces across several records, and the five \texttt{T} families are the derived labels of Section~\ref{sec:schema}. Twelve \emph{core} families enter the core score. The \emph{diagnostic} family \texttt{Q\_trans}, small and near its label prior, counts only in the Lineage aspect. The three \emph{probes} form the Reasoning aspect and enter nothing else.

\paragraph{Item generation.} Where a question offers candidates, they are the idea's earlier ideas in scope, labelled \texttt{I1}, \texttt{I2}, \ldots, so that lineage answers are identifiers rather than free text. Where an answer could reasonably be one of several turns, the item is not generated. Generation, sampling and the audit funnel are described at the end of this section.

\paragraph{Grounding questions.} \texttt{Q\_grounds} asks for reasons behind challenged, abandoned and modified events. The natural test split contains \GroundsChallengedN{}, \GroundsAbandonedN{} and \GroundsModifiedN{} such items, respectively. The question is therefore not restricted to reasons for abandonment.

\begin{table}[tp]
\centering\scriptsize\setlength{\tabcolsep}{2.5pt}
\caption{\textbf{Each family asks one question, read off one part of the record and answered with a pointer or a closed label.} Families grouped by aspect. \emph{Reads}: the field of the annotation the answer comes from. \emph{Metric}: the partial-credit diagnostic; the official score of every family is strict accuracy. $n_{\text{test}}$: natural test items; $n_{\text{all}}$: all splits and both buckets. Examples are drawn from AMI design series \texttt{ES2016}; the transformation example is a refinement, not a far transfer. $^{a}$ The family's abstention token is allowed (\texttt{NOT\_IN\_TRACE}, \texttt{NEVER\_ADVOCATED}, \texttt{NONE\_STATED} or \texttt{NONE}). $^{d}$ Diagnostic: counted in its aspect, not in the core score. $^{p}$ Probe: forms the Reasoning aspect, outside the core score.}
\label{tab:families}
\label{tab:families-full}
\begin{tabularx}{\textwidth}{@{}l>{\raggedright\arraybackslash}X>{\raggedright\arraybackslash}p{1.8cm}>{\raggedright\arraybackslash}p{2.1cm} l rr >{\raggedright\arraybackslash}X@{}}
\toprule
family & question (abridged) & reads & answer & metric & $n_{\text{test}}$ & $n_{\text{all}}$ & example \\
\midrule
\multicolumn{8}{@{}l}{\emph{Reference}} \\
\texttt{Q\_mention} & List every turn that refers to this idea. & \texttt{Mention} set & turn ids$^{a}$ & set F1 & 800 & 8{,}891 & 9 turns incl.\ a lexical trap and a joke \\
\midrule
\multicolumn{8}{@{}l}{\emph{Inception}} \\
\texttt{Q\_origin-a} & Which turn first names this idea? & \texttt{origin\_\allowbreak global} & turn id$^{a}$ & hit@1 & 800 & 10{,}397 & \emph{conventional batteries}: \texttt{ES2016b:48} \\
\texttt{Q\_origin-b} & Which turn first argues for it, rather than merely naming or listing it? & derived \texttt{first\_\allowbreak proposal} & turn id$^{a}$ & hit@1 & 693 & 6{,}886 & same idea: \texttt{ES2016c:41} \\
\texttt{Q\_prov} & How did this idea enter the conversation? & \texttt{provenance} & conceived / prior own / reported external & accuracy & 600 & 7{,}798 & \emph{hand dynamo}: reported external \\
\texttt{Q\_credit} & Which participant first named it? & speaker of \texttt{origin\_\allowbreak global} & speaker id & accuracy & 600 & 6{,}820 & \texttt{MEO062} \\
\midrule
\multicolumn{8}{@{}l}{\emph{Lineage}} \\
\texttt{Q\_anc} & Which of the earlier ideas listed did this idea directly build on? & descent links & candidate labels$^{a}$ & set F1 & 842 & 6{,}690 & \emph{tracking device} builds on \emph{find a lost remote}: \texttt{I4} \\
\texttt{Q\_rel} & What is the relation of B (later) to A (earlier)? & link \texttt{type} & one of 8 types, or none & accuracy & 571 & 6{,}112 & (\emph{different colours}, \emph{corporate colours}): contrast \\
\texttt{Q\_trans}$^{d}$ & Is B a refinement of A or a far transfer? & link \texttt{transfor\-mation} & refinement / far transfer & accuracy & 80 & 1{,}581 & (\emph{remove the display}, \emph{enlarge the scroll dial}): refinement \\
\texttt{T-anc} & \textbf{Ancestry.} Trace the chain back to its earliest ancestor, with the operation at each step. & descent closure & path \texttt{Ik (op) > Im \ldots} & path F1 & 119 & 902 & \texttt{I13 (elaborate) > I30} \\
\midrule
\multicolumn{8}{@{}l}{\emph{Fate}} \\
\texttt{Q\_grounds} & This idea was challenged, abandoned or modified. Which turns state the reason? & \texttt{Assessment} turns & turn ids$^{a}$ & set F1 & 161 & 1{,}267 & solar dropped: \texttt{c:35}, \texttt{c:36}, \texttt{c:37}, \texttt{c:40}, \texttt{c:44} \\
\texttt{Q\_category} & Why? Choose every category that applies. & \texttt{Assessment} categories & subset of 9 categories & set accuracy & 136 & 1{,}071 & \{user requirement, technical\} \\
\texttt{Q\_outcome} & As of the end of this transcript, what is its status? & \texttt{status} at the cut & one of 7 statuses$^{a}$ & accuracy & 673 & 11{,}385 & \emph{rechargeable, base station}: abandoned \\
\texttt{T-consensus} & \textbf{Consensus.} Who proposed, who challenged, who adopted, and how was it settled? & event actors, \texttt{via} & three speaker sets, channel & role F1 & 495 & 3{,}288 & proposed: A, B; challenged: none; adopted: C; via: turn \\
\midrule
\multicolumn{8}{@{}l}{\emph{Reasoning}} \\
\texttt{T-traj}$^{p}$ & \textbf{Trajectory.} Put these events in the order they happened. & event turn order & permutation of given events & exact & 71 & 579 & proposed > challenged > modified > adopted \\
\texttt{T-cf}$^{p}$ & \textbf{Counterfactual.} Had the objection at these turns not been raised, would the idea have survived? & other objections & would survive / still rejected & accuracy & 36 & 280 & solar without the cost objection: still rejected \\
\texttt{T-constraint}$^{p}$ & \textbf{Feasibility.} For each option, feasible or rejected for violating a stated constraint? & \texttt{invokes\_\allowbreak constraint} & per-option label & set accuracy & 3 & 27 & \texttt{I2 feasible; I5 violates} \\
\bottomrule
\end{tabularx}
\end{table}

\paragraph{From annotation to items.}\label{app:items} Items are generated deterministically from the annotation, each family from one stated field. Every answer is a turn identifier, a unit identifier, an ordered identifier list, or a label from a fixed set, plus the abstention tokens. Scoring is exact match with no LLM judge; non-parsable output counts as wrong and is also reported as a format-failure rate. Contexts are rendered with a compact turn label, \texttt{<session>:<turn> <speaker\_id>:}, measured at 9.0 tokens per turn. Table~\ref{tab:funnel} follows the annotation from records to released items and through the audit that decided what stayed. On the training series, every candidate the annotation supports becomes an item, in the natural bucket only. On dev and test, a quota caps each family, allows a few items per unit, balances labels where the annotation permits, and over-samples the hard strata. Filters added during the audit address three kinds of defect: statements that give away their own answer, abandonments whose stated reason could not be verified within the card window (natural nulls of \texttt{Q\_grounds} withheld), and counterfactual anchors whose objection precedes the idea's naming or is split over adjacent turns, which are merged. Seven rounds of stratified audit followed the item set through those rules, with five independent model passes re-deriving every sampled answer from the annotation and the transcript.

\clearpage
\begin{table}[H]
\centering\footnotesize\setlength{\tabcolsep}{4pt}
\caption{\textbf{The item funnel and the audit rounds.} \emph{usable} is the share of sampled items an independent audit pass judged correctly constructed.}
\label{tab:funnel}
\begin{tabularx}{\textwidth}{@{}>{\raggedright\arraybackslash}p{2.9cm}>{\raggedright\arraybackslash}X>{\raggedright\arraybackslash}p{4.2cm}@{}}
\toprule
stage & what & count \\
\midrule
annotated records & idea units / mentions / lineage edges / assessments / outcome events & \Nunits{} / \Nmentions{} / \Nedges{} / \Nassess{} / \Nevents{} \\
items, train & every supported candidate, natural bucket only & \Ntrain{} \\
items, dev / test & quota-sampled, each with its 128k twin & \Ndev{} / \Ntest{} \\
released & all splits & \Nrecords{} \\
\midrule
audit round 1 & all sixteen families, 360 items & 93\% usable [90, 95] \\
audit round 2 & the nine families under 100\%, 216 items & filters added for the three kinds of defect above \\
audit rounds 3 to 4 & \texttt{Q\_grounds}, \texttt{Q\_category}, \texttt{T-cf}, 72 + 72 items & \texttt{Q\_grounds} to 100\%; exclusion list adopted \\
audit rounds 5 to 7 & \texttt{Q\_outcome}, \texttt{T-traj}, \texttt{T-cf}, 120 + 70 + 38 items & \texttt{T-cf} 73\% to 93\% across rounds \\
\midrule
after seven rounds & 948 items audited & structure families 96 to 100\%; \texttt{Q\_category} 100\%; \texttt{Q\_grounds}, \texttt{Q\_outcome}, \texttt{T-traj} 88 to 96\%; \texttt{T-cf} about 80\% pooled over rounds, a probe \\
\bottomrule
\end{tabularx}
\end{table}

\section{Splits, Negatives and Strata}
\label{app:splits}

This section describes how the items of Section~\ref{sec:items} are split, how long their contexts are and which negative items they contain. It ends with two checks on the splits: whether memorised transcripts could supply the answers, and whether the three splits are equally hard.

\paragraph{Dataset splits.} A fair test needs two things. No annotation may appear in more than one split, and every kind of item should appear in each split in similar proportions. We therefore assign an AMI series as a whole, since the design series are annotated across their meetings, and an ICSI meeting on its own, since ICSI is annotated one meeting at a time. We also respect the AMI community partition, so the official AMI evaluation series sit in our test split. Within these constraints, a deterministic search places the remaining units so that each stratum reaches its target share. As a result, \textbf{every stratum is split in about the same proportions as the units themselves} (Table~\ref{tab:split}).

\begin{table}[H]
\centering\footnotesize\setlength{\tabcolsep}{4pt}
\caption{\textbf{Every stratum is spread across the splits in about the same proportions.} Units per split; shares are of the train, development and test splits together. \emph{Assigned}: units of assignment, that is AMI series and ICSI meetings. \emph{Non-mono.}: records of an idea in a meeting in which it is challenged, modified, postponed, deferred or revived. \emph{Cross-mtg.}: units of the series annotated across meetings, the AMI design series. The four meetings of one further design series, ES2010, form a calibration split that is never scored.}
\label{tab:split}
\begin{tabular}{lrrrrrrr}
\toprule
split & assigned & meetings & units & separated & non-mono. & edges & cross-mtg. \\
\midrule
train & 85 & 152 & 5{,}490 (64\%) & 268 (66\%) & 847 (63\%) & 3{,}547 (66\%) & 1{,}933 (63\%) \\
dev   & 23 & 38  & 1{,}315 (15\%) & 54 (13\%) & 224 (17\%) & 770 (14\%)     & 493 (16\%) \\
test  & 25 & 52  & 1{,}776 (21\%) & 82 (20\%) & 279 (21\%) & 1{,}078 (20\%) & 665 (22\%) \\
\bottomrule
\end{tabular}
\end{table}

\paragraph{Context length and buckets.} A question about credit needs the whole deliberation up to the point it asks about. Each natural context is therefore the transcript up to a meeting boundary, never beyond the scope of the annotation that produced its answer. On the test split these contexts are long, a median of \CtxMedianK{} tokens and \CtxMaxK{} at most, and in \PctCrossMeeting{} of the items the answer lies in an earlier meeting than the one the context ends with. To test still longer contexts, the 128k bucket pads every natural context with unrelated meetings. Because both buckets ask the same questions about the same annotation, \textbf{the 128k bucket measures what length alone costs, item by item}. The natural test bucket holds \NtestNat{} items, and the 128k bucket re-renders every one of them.

\paragraph{Constructed negatives and difficulty strata.} If every question had an answer, a model that always pointed at some turn would be rewarded for guessing. Some questions therefore have no answer, and the model must abstain. These negatives come from three sources. Natural negatives come from the annotation itself, for example an idea that nobody argued for. Borrowed ideas pose a statement from another series against this context. Prefix truncations cut the context before the idea appears. In all, \PctNeg{} of the items are negatives. To show where models fail, every item also records its difficulty, such as how few words its answer turn shares with the statement and whether naming and advocacy are separated. Among the positive items in the four retrieval families, \TracerHardShare{}\% have low lexical overlap or low BM25 rank at their answer turns and form the per-answer hard subset (\texttt{gold\_hard}) in Table~\ref{tab:tracers}. \textbf{Negatives and strata keep a score from rewarding guessing or surface matching.}

\paragraph{Analysis of potential pre-training contamination.} The AMI and ICSI transcripts are public, so a model may have seen them in pre-training. Memorising them could not supply most answers, however. An answer is a turn or speaker identifier, and turn identifiers are assigned by our rendering. A model could still recall what was said in a familiar meeting, but that helps only as much as reading the context does. We test this in three ways. A model that recalled the meeting would barely need the context, so padding would cost it little. Yet padding lowers the score of every model run at 128k (Section~\ref{sec:longctx}). Without the transcript, both models tested fall below the floor (Appendix~\ref{app:protocols}). And rewriting every idea statement moves the core score by only half a point (Appendix~\ref{app:simtest}). These checks show that \textbf{memorising the public transcripts cannot supply the answers}.

\paragraph{Analysis of split difficulty under one model.}\label{app:splits-eval} We want to know whether the train, development and test splits are equally hard, so that a score on one predicts a score on another. Running many models on every item of every split would be expensive, so one small and inexpensive model, Gemini 3.5 Flash Lite, answers all of them (Table~\ref{tab:splits-one}). \textbf{The three splits are of one difficulty.} The twelve core families have a Spearman correlation of \SplitRhoNatural{} between train and natural test (\SplitRhoPooled{} against pooled natural-and-128k test), and the hard and separated strata cost the model a similar amount on every split. The pooled test score is lower than the train score, but most of the difference comes from the 128k items, which development and test carry and train does not.

\providecommand{\SplitRho}{0.99}

\begin{table}[H]
\centering\footnotesize\setlength{\tabcolsep}{4pt}
\caption{\textbf{The three splits are of one difficulty.} Strict accuracy (\%) of Gemini 3.5 Flash Lite on every split. Train is natural only, development and test pool natural and 128k items, and the last column is the natural test bucket. Italic rows are aspect scores; $^{d}$ diagnostic, $^{p}$ probe.}
\label{tab:splits-one}
\begin{tabular}{l@{\hspace{6pt}}rrrr}
\toprule
 & train & dev & test & test, natural \\
 & \footnotesize $n{=}49{,}462$ & \footnotesize $n{=}11{,}152$ & \footnotesize $n{=}13{,}360$ & \footnotesize $n{=}6{,}680$ \\
\midrule
\textbf{core} & 53.1 & 49.4 & 47.9 & 51.9 \\
\midrule
\multicolumn{5}{@{}l}{\textbf{Reference}: \emph{are these the same idea?}} \\
\quad\texttt{Q\_mention} & 25.5 & 22.6 & 22.9 & 25.9 \\
\quad\emph{aspect} & \emph{25.5} & \emph{22.6} & \emph{22.9} & \emph{25.9} \\
\multicolumn{5}{@{}l}{\textbf{Inception}: \emph{when did it become an idea, and whose?}} \\
\quad\texttt{Q\_credit} & 85.5 & 80.1 & 81.6 & 84.7 \\
\quad\texttt{Q\_origin-a} & 72.3 & 70.5 & 72.8 & 79.0 \\
\quad\texttt{Q\_origin-b} & 49.0 & 47.7 & 51.7 & 55.7 \\
\quad\texttt{Q\_prov} & 70.2 & 64.2 & 61.8 & 72.7 \\
\quad\emph{aspect} & \emph{70.0} & \emph{65.3} & \emph{66.9} & \emph{72.9} \\
\multicolumn{5}{@{}l}{\textbf{Lineage}: \emph{what did it come out of?}} \\
\quad\texttt{Q\_anc} & 38.9 & 46.9 & 45.8 & 48.0 \\
\quad\texttt{Q\_rel} & 44.5 & 40.8 & 41.2 & 41.3 \\
\quad\texttt{Q\_trans}$^{d}$ & 93.1 & 74.2 & 73.1 & 73.8 \\
\quad\texttt{T-anc} & 12.1 & 14.1 & 8.8 & 11.8 \\
\quad\emph{aspect} & \emph{46.9} & \emph{44.9} & \emph{42.8} & \emph{44.2} \\
\multicolumn{5}{@{}l}{\textbf{Fate}: \emph{what happened to it, why, decided by whom?}} \\
\quad\texttt{Q\_category} & 49.7 & 49.1 & 47.4 & 48.5 \\
\quad\texttt{Q\_grounds} & 35.3 & 32.9 & 36.0 & 38.5 \\
\quad\texttt{Q\_outcome} & 53.8 & 51.5 & 50.1 & 55.9 \\
\quad\texttt{T-consensus} & 7.4 & 5.5 & 6.1 & 7.9 \\
\quad\emph{aspect} & \emph{46.3} & \emph{33.7} & \emph{33.4} & \emph{37.1} \\
\multicolumn{5}{@{}l}{\textbf{Reasoning}: \emph{what follows from the record?}} \\
\quad\texttt{T-cf}$^{p}$ & 45.6 & 47.9 & 48.6 & 52.8 \\
\quad\texttt{T-constraint}$^{p}$ & 36.4 & 30.0 & 100.0 & 100.0 \\
\quad\texttt{T-traj}$^{p}$ & 67.2 & 80.1 & 69.0 & 70.4 \\
\quad\emph{aspect} & \emph{60.1} & \emph{67.0} & \emph{63.2} & \emph{65.5} \\
\midrule
\multicolumn{5}{@{}l}{\textbf{slices}} \\
\quad hard answer turn (positives) & 46.6 & 41.5 & 41.1 & -- \\
\quad easy answer turn (positives) & 56.1 & 51.6 & 48.7 & -- \\
\quad naming $\neq$ advocacy & 46.9 & 37.6 & 39.2 & -- \\
\quad naming $=$ advocacy & 52.6 & 48.4 & 47.0 & -- \\
\quad abstain recall, natural nulls & 14.8 & 14.4 & 15.9 & -- \\
\quad abstain recall, borrowed ideas & 93.1 & 86.3 & 84.8 & -- \\
\quad abstain recall, prefix truncations & 90.4 & 88.1 & 91.6 & -- \\
\bottomrule
\end{tabular}
\end{table}

\section{Baselines and Floors}
\label{app:baselines}

This section explains how a score is read. A model's accuracy means little until it is compared with what a model could score without reading the deliberation at all.

\paragraph{Floors from trivial strategies.} Raw accuracy cannot be compared across families. On some families a trivial strategy already scores well. Answering \texttt{conceived\_in\_trace} for every \texttt{Q\_prov} item scores 72\%, because most ideas are named without any source being stated, and answering \texttt{refinement} for every \texttt{Q\_trans} item scores 75\%. On others, such as \texttt{T-consensus}, no trivial strategy scores anything. We therefore give each family a \emph{floor}, the best score among a set of trivial strategies (Table~\ref{tab:shortcut}). The strategies are always abstaining, a per-family shortcut (the majority label, the most verbose speaker, the nearest earlier idea or the canonical order of events), the BM25 top turn, the earliest turn that shares two content words with the statement, and the speaker of the BM25 top turn. Each is scored exactly as a model is, on the same items, and no single one is best everywhere. \textbf{A trivial strategy can score 72\% on one family and nothing on another, so every score is read against its family's floor.} The share of the remaining distance a model covers is its \emph{headroom}, $(\text{model} - \text{floor})/(1 - \text{floor})$, the one figure that is comparable across aspects. Choosing each family's strategy on the development split instead of the test split moves no headroom figure by more than half a point.

\paragraph{BM25 as the surface matcher.} The benchmark is built to defeat surface matching, so it needs a standard surface matcher to measure against. BM25 treats every turn of the context as a document and the idea statement as the query, with the standard parameters \citep{robertson2009bm25}. Its stop list includes the fillers of spontaneous speech, and for \texttt{Q\_grounds} the query adds four words of objection. \textbf{BM25 stands for pure surface matching, and the hard subset and the negatives are built against it.}

\paragraph{The hard subset.} We use two definitions of hard. For sampling, an idea is hard if its naming turn ranks below fifth under BM25, shares less than 0.34 of the statement's content words, or is separated from advocacy. For the retrieval comparison in Table~\ref{tab:tracers}, hardness is computed against each question's own answer turn: BM25 rank below fifth or content-word overlap below 0.34, without adding separation as a condition. For a set answer, this uses the easiest annotated turn (lowest rank and highest overlap). Only positive items in the four turn-retrieval families enter this comparison. On that fixed population, BM25 scores \TracerHardPct{}\% on hard and \TracerEasyPct{}\% on easy items. Neither definition is tuned to model performance.

\begin{table}[H]
\centering\footnotesize\setlength{\tabcolsep}{3pt}
\caption{\textbf{No single trivial strategy is best everywhere, so each family's floor is the best of them.} Strict accuracy (\%) of each strategy on the natural test bucket. Abstain: always abstain; shortcut: the per-family shortcut (majority label, most verbose speaker, nearest earlier idea, canonical event order, BM25 with objection words); earliest: the earliest turn sharing two content words with $s(u)$; top speaker: the speaker of the BM25 top turn. $^{d}$ diagnostic, $^{p}$ probe.}
\label{tab:shortcut}
\begin{tabular}{lrrrrrrr}
\toprule
family & $n$ & abstain & shortcut & BM25 top-1 & earliest & top speaker & floor \\
\midrule
\texttt{Q\_mention} & 800 & 25.0 & 0.0 & 0.0 & 25.0 & 25.0 & \textbf{25.0} \\
\texttt{Q\_credit} & 600 & 0.0 & 31.2 & 0.0 & 0.0 & 66.5 & \textbf{66.5} \\
\texttt{Q\_origin-a} & 800 & 25.0 & 31.5 & 31.5 & 28.5 & 25.0 & \textbf{31.5} \\
\texttt{Q\_origin-b} & 693 & 13.4 & 36.1 & 36.1 & 15.2 & 13.4 & \textbf{36.1} \\
\texttt{Q\_prov} & 600 & 0.0 & 72.2 & 0.0 & 0.0 & 0.0 & \textbf{72.2} \\
\texttt{Q\_anc} & 842 & 29.9 & 26.2 & 0.0 & 29.9 & 29.9 & \textbf{29.9} \\
\texttt{Q\_rel} & 571 & 16.8 & 16.8 & 0.0 & 16.8 & 16.8 & \textbf{16.8} \\
\texttt{Q\_trans}$^{d}$ & 80 & 0.0 & 75.0 & 0.0 & 0.0 & 0.0 & \textbf{75.0} \\
\texttt{T-anc} & 119 & 0.0 & 1.7 & 0.0 & 0.0 & 0.0 & \textbf{1.7} \\
\texttt{Q\_category} & 136 & 0.0 & 41.9 & 0.0 & 0.0 & 0.0 & \textbf{41.9} \\
\texttt{Q\_grounds} & 161 & 0.0 & 2.5 & 2.5 & 0.0 & 0.0 & \textbf{2.5} \\
\texttt{Q\_outcome} & 673 & 25.0 & 12.0 & 0.0 & 25.0 & 25.0 & \textbf{25.0} \\
\texttt{T-consensus} & 495 & 0.0 & 0.0 & 0.0 & 0.0 & 0.0 & \textbf{0.0} \\
\texttt{T-cf}$^{p}$ & 36 & 0.0 & 58.3 & 0.0 & 0.0 & 0.0 & \textbf{58.3} \\
\texttt{T-constraint}$^{p}$ & 3 & 0.0 & 0.0 & 0.0 & 0.0 & 0.0 & \textbf{0.0} \\
\texttt{T-traj}$^{p}$ & 71 & 0.0 & 81.7 & 0.0 & 0.0 & 0.0 & \textbf{81.7} \\
\bottomrule
\end{tabular}
\end{table}

\section{Prompt Templates}
\label{app:prompts}

Every item reaches a model as a system prompt and a user message. All sixteen families share the same system prompt and the same answer format, a single line beginning \texttt{Answer:}. Only the question changes from family to family. Text in \promptph{angle brackets} is filled per item.

\paragraph{Shared prompt.} The system prompt explains how the transcript is rendered and fixes the answer format. The user message holds the transcript, the question and a closing line that restates the answer form.

\begin{promptbox}{Shared prompt (every family)}
\promptnote{System:} You are analysing a meeting transcript. Every line of the transcript starts with a turn id followed by the speaker id and what they said. Lines beginning with === SESSION mark meeting boundaries. [\ldots] Reply with exactly one line of the form\par
Answer: <your answer in the form the question specifies>
\promptgap
\promptnote{User:} <transcript> \promptph{one line per turn: turn id, speaker id, what was said} </transcript>\par
\promptph{question, from the family template}\par
Reply with a single line: Answer: \promptph{answer form of the family}.
\end{promptbox}

\paragraph{Question templates.} Every question gives the idea as a written statement and asks for one part of its history. The box shows the core of each family's question, grouped by aspect, with the form of the answer after the arrow. Families that compare ideas add a second statement or a list of candidates labelled \texttt{I1}, \texttt{I2}, \ldots

\begin{familybox}{Question templates (core of each question)}
\promptfam{Reference}
\textbf{Q\_mention} List every turn that refers to this idea: the turn that first names it and every later turn that discusses it. $\rightarrow$ turn ids, or NOT\_IN\_TRACE
\promptsep
\promptfam{Inception}
\textbf{Q\_origin-a} Which turn first names this idea? $\rightarrow$ turn id, or NOT\_IN\_TRACE\par
\textbf{Q\_origin-b} Which turn first argues for this idea, rather than merely naming it? $\rightarrow$ turn id, or NEVER\_ADVOCATED\par
\textbf{Q\_credit} Which participant first named this idea? $\rightarrow$ speaker id\par
\textbf{Q\_prov} How did this idea enter the conversation? $\rightarrow$ conceived\_in\_trace, prior\_own or reported\_external
\promptsep
\promptfam{Lineage}
\textbf{Q\_anc} Which of the earlier ideas listed did this idea directly build on? $\rightarrow$ candidate labels, or NONE\par
\textbf{Q\_rel} What is the relation of the later idea B to the earlier idea A? $\rightarrow$ one of eight relation types or none, e.g.\ elaborate, alternative, support, none\par
\textbf{Q\_trans} Is B a refinement of A or a far transfer? $\rightarrow$ refinement or far\_transfer\par
\textbf{T-anc} Trace the chain of ideas back to its earliest ancestor, with the operation at each step. $\rightarrow$ Ik (elaborate) > Im (specialise) > In
\promptsep
\promptfam{Fate}
\textbf{Q\_outcome} As of the end of the transcript, what is the status of this idea? $\rightarrow$ adopted, abandoned, resolved, unresolved, \ldots, or NOT\_IN\_TRACE\par
\textbf{Q\_grounds} This idea was \promptph{abandoned / challenged / modified}. Which turns state the reason? $\rightarrow$ turn ids, or NONE\_STATED\par
\textbf{Q\_category} Why? Choose every category that applies. $\rightarrow$ technical, cost, user\_requirement, \ldots\par
\textbf{T-consensus} Who proposed, challenged and adopted this idea, and how was it settled? $\rightarrow$ proposed: \ldots; challenged: \ldots; adopted: \ldots; via: \ldots
\promptsep
\promptfam{Reasoning}
\textbf{T-traj} Put these events of the idea in the order they happened. $\rightarrow$ event > event > event\par
\textbf{T-cf} Had the objection at \promptph{turns} never been raised, would the idea have survived? $\rightarrow$ would\_survive or still\_rejected\par
\textbf{T-constraint} For each option, was it feasible or did it violate one of the stated constraints? $\rightarrow$ I2 feasible; I5 violates C1
\end{familybox}

\paragraph{Variants.} The ablations change only the shared prompt. The chain-of-thought variant allows brief reasoning before the answer line. The retrieval condition marks omitted turns in the excerpt with a single line. The question-only and identifiers-only conditions replace the transcript with nothing, or with the meeting and speaker identifiers alone.

\paragraph{A worked example.} The box shows the user message of one \texttt{Q\_origin-a} test item, with the transcript cut to a few turns around the answer. The answer is \texttt{Bro025:16}, where the idea is first named. The advocacy question on the same idea has its answer four turns later, at \texttt{Bro025:20}.

\begin{promptbox}[colback=pmtBack]{Worked example: user message of a \textsf{Q\_origin-a} item (transcript abridged)}
<transcript>\par
=== SESSION Bro025 ===\par
Bro025:1 me018: Alright. We\textquotesingle{}re on.\par
Bro025:2 me013: Test, um. Test, test, test. Guess that\textquotesingle{}s me. Yeah. OK.\par
\promptph{turns Bro025:3 to Bro025:14 omitted here}\par
Bro025:15 me013: So, tell me about it.\par
Bro025:16 mn007: So it\textquotesingle{}s well, it\textquotesingle{}s spectral subtraction or Wiener filtering, um, depending on if we put if we square the transfer function or not.\par
Bro025:17 me013: Right.\par
Bro025:18 mn007: And then with over-estimation of the noise, depending on the, uh the SNR, with smoothing along time, um, smoothing along frequency. It\textquotesingle{}s very simple, smoothing things.\par
Bro025:19 me013: Mm-hmm. Mm-hmm.\par
Bro025:20 mn007: And, um, the best result is when we apply this procedure on FFT bins, uh, with a Wiener filter.\par
\promptph{turns Bro025:21 to Bro025:432 omitted here}\par
</transcript>\promptgap\par
Idea: the noise-suppression stage is a Wiener filter\par
Which turn in the transcript first names this idea? Answer with the turn id exactly as it appears at the start of the line (for example AB1234c:56), or NOT\_IN\_TRACE if the idea is never named in the transcript.\promptgap\par
Reply with a single line: Answer: <turn id or NOT\_IN\_TRACE>.
\end{promptbox}

\section{Models Evaluated}
\label{app:models}

Table~\ref{tab:models} lists, for each of the \NModelsWord{} models, the identifier each run used, how the model was reached, and the reasoning mode in force. All runs were made in August and September 2026 at temperature zero, except the 52 test items rebuilt after the audit of separated ideas and their 128k twins, which were run at the end of October 2026 under the same settings. Every prompt asks for the answer line and nothing else (Appendix~\ref{app:prompts}), and output without a parsable answer line counts as wrong. Table~\ref{tab:intervals} gives each model's rate of such format failures and its score over the answers that parsed.

The main runs request no chain of thought, and a variant that allows one is reported in Appendix~\ref{app:protocols}. Models that reason internally by default did so under their providers' own settings, and the open-weight models were decoded plainly. Two identifiers, \texttt{gemini-3.1-pro-preview} and \texttt{mistral-large-latest}, are provider aliases that resolve to the snapshot served at the time. A re-run against a later snapshot should therefore be read as a new entry.

\begin{table}[H]
\centering\scriptsize\setlength{\tabcolsep}{4pt}
\caption{\textbf{The twelve models evaluated.} The identifier used in the runs, how each model was reached, and the reasoning mode in force.}
\label{tab:models}
\begin{tabular}{llll}
\toprule
model & identifier & access & reasoning \\
\midrule
Gemini 3.7 Flash & \texttt{gemini-3.7-flash} & API & thinking, default \\
Gemini 3.6 Flash & \texttt{gemini-3.6-flash} & API & thinking, default \\
Gemini 3.5 Flash & \texttt{gemini-3.5-flash} & API & thinking, default \\
Gemini 3.5 Flash Lite & \texttt{gemini-3.5-flash-lite} & API & thinking, default \\
Gemini 3.1 Pro & \texttt{gemini-3.1-pro-preview} & API & thinking, default \\
GPT-5.6 Luna & \texttt{gpt-5.6-luna} & API & medium effort, default \\
GPT-5 mini & \texttt{gpt-5-mini} & API & default effort \\
GLM-5.2 & \texttt{zai-org/GLM-5.2} & API & thinking, default \\
Mistral Large & \texttt{mistral-large-latest} & API & none \\
Claude Opus 5 & \texttt{anthropic/claude-opus-5} & API & extended thinking, default \\
Gemma 4 31B & \texttt{gemma-4-31b-it} & API & none \\
Gemma 4 26B A4B & \texttt{gemma-4-26b-a4b-it} & API & none \\
\bottomrule
\end{tabular}
\end{table}

\section{Detailed Evaluation Results by Family}
\label{app:families}

This section gives the full results behind Sections~\ref{sec:overall} and~\ref{sec:frontier}, and the checks that the main findings do not depend on how the scores are computed.

\begin{figure}[H]
\centering
\includegraphics[width=\linewidth]{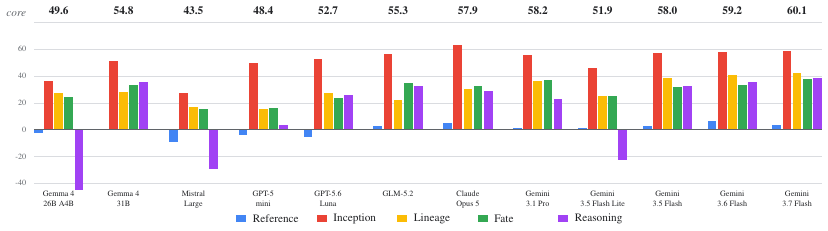}
\caption{\textbf{Every model stays near or below its floor on Reference.} Strict accuracy minus the aspect's floor, as a share of the distance to a perfect score, natural test bucket. Bars below the axis are aspects on which a model scores under its floor; numbers above each cluster are core scores.}
\label{fig:headroom}
\end{figure}

\paragraph{Scores by family.} Each aspect score in Figure~\ref{fig:frontier} averages several families. To show which families drive it, Table~\ref{tab:fam-all} gives every family for every model, and Figure~\ref{fig:headroom} redraws the aspects as headroom above their floors. \textbf{Reference is lowest, and no model beats always abstaining on it by more than five points.} \texttt{Q\_mention} asks for every turn that refers to an idea and is scored by set equality. Models find at least one of those turns on four fifths to nearly all of the items, but reproduce the whole set on almost none. Eight of the twelve therefore score within three points of the quarter that abstaining earns. Lineage needs a different reading. A model answers about half of its items from the two statements alone, so the transcript adds only four to five points there, against \ReadingInceptionLow{} to \ReadingInceptionHigh{} on Inception (Figure~\ref{fig:nocontext}).

\begin{table}[H]
\centering\scriptsize\setlength{\tabcolsep}{2.5pt}
\caption{\textbf{Every model is strongest on Inception and Reasoning and weakest on Reference.} Core score, aspect scores and every family for every model, strict accuracy (\%), natural test. Italic rows are aspect scores; the half-width row is the larger side of the series-clustered 95\% bootstrap interval of the core score (Table~\ref{tab:intervals}); $^{d}$ marks the diagnostic family; the last column is the floor.}
\label{tab:fam-all}
\label{tab:frontier}
\begin{tabular}{l@{\hspace{4pt}}rrrrrrrrrrrrrr}
\toprule
family & $n$ & \rotatebox{90}{\footnotesize Gemini 3.7 Flash} & \rotatebox{90}{\footnotesize Gemini 3.6 Flash} & \rotatebox{90}{\footnotesize Gemini 3.1 Pro} & \rotatebox{90}{\footnotesize Gemini 3.5 Flash} & \rotatebox{90}{\footnotesize Claude Opus 5} & \rotatebox{90}{\footnotesize GLM-5.2} & \rotatebox{90}{\footnotesize Gemma 4 31B} & \rotatebox{90}{\footnotesize GPT-5.6 Luna} & \rotatebox{90}{\footnotesize Gemini 3.5 Flash Lite} & \rotatebox{90}{\footnotesize Gemma 4 26B A4B} & \rotatebox{90}{\footnotesize GPT-5 mini} & \rotatebox{90}{\footnotesize Mistral Large} & \rotatebox{90}{\footnotesize floor} \\
\midrule
\textbf{core score} & & \textbf{60.1} & \textbf{59.2} & \textbf{58.2} & \textbf{58.0} & \textbf{57.9} & \textbf{55.3} & \textbf{54.8} & \textbf{52.7} & \textbf{51.9} & \textbf{49.6} & \textbf{48.4} & \textbf{43.5} & \textbf{32.6} \\
\quad\emph{95\% half-width} & & \emph{$\pm$2.1} & \emph{$\pm$2.6} & \emph{$\pm$3.0} & \emph{$\pm$2.4} & \emph{$\pm$2.3} & \emph{$\pm$2.1} & \emph{$\pm$2.4} & \emph{$\pm$2.0} & \emph{$\pm$1.9} & \emph{$\pm$2.5} & \emph{$\pm$1.9} & \emph{$\pm$1.6} & \emph{} \\
\midrule
\multicolumn{15}{@{}l}{\textbf{Reference: \emph{are these the same idea?}}} \\
\quad\texttt{Q\_mention} & 800 & 27.8 & 29.8 & 25.8 & 27.1 & 28.6 & 26.9 & 25.5 & 20.6 & 25.9 & 22.9 & 22.1 & 18.0 & 25.0 \\
\quad\emph{aspect} & & \emph{27.8} & \emph{29.8} & \emph{25.8} & \emph{27.1} & \emph{28.6} & \emph{26.9} & \emph{25.5} & \emph{20.6} & \emph{25.9} & \emph{22.9} & \emph{22.1} & \emph{18.0} & \emph{25.0} \\
\midrule
\multicolumn{15}{@{}l}{\textbf{Inception: \emph{when did it become an idea, and whose?}}} \\
\quad\texttt{Q\_credit} & 600 & 93.2 & 92.3 & 92.5 & 92.0 & 92.8 & 91.3 & 91.8 & 89.7 & 84.7 & 84.8 & 88.0 & 77.0 & 66.5 \\
\quad\texttt{Q\_origin-a} & 800 & 88.0 & 87.2 & 86.2 & 87.0 & 88.4 & 85.1 & 84.1 & 80.9 & 79.0 & 71.9 & 78.9 & 71.8 & 31.5 \\
\quad\texttt{Q\_origin-b} & 693 & 65.7 & 63.3 & 62.6 & 65.1 & 68.7 & 65.4 & 64.1 & 65.9 & 55.7 & 48.2 & 60.5 & 55.8 & 36.1 \\
\quad\texttt{Q\_prov} & 600 & 68.2 & 71.3 & 69.3 & 68.2 & 74.7 & 69.2 & 60.7 & 67.8 & 72.7 & 67.3 & 71.2 & 47.8 & 72.2 \\
\quad\emph{aspect} & & \emph{79.0} & \emph{78.7} & \emph{77.8} & \emph{78.3} & \emph{81.2} & \emph{77.9} & \emph{75.5} & \emph{76.1} & \emph{72.9} & \emph{67.7} & \emph{74.5} & \emph{63.5} & \emph{49.5} \\
\midrule
\multicolumn{15}{@{}l}{\textbf{Lineage: \emph{what did it come out of?}}} \\
\quad\texttt{Q\_anc} & 842 & 60.5 & 57.0 & 53.3 & 56.1 & 44.2 & 33.3 & 45.2 & 43.9 & 48.0 & 46.4 & 31.8 & 37.1 & 29.9 \\
\quad\texttt{Q\_rel} & 571 & 54.8 & 57.1 & 53.6 & 56.6 & 56.0 & 56.4 & 51.0 & 50.4 & 41.3 & 50.3 & 44.3 & 41.2 & 16.8 \\
\quad\texttt{Q\_trans}$^{d}$ & 80 & 80.0 & 75.0 & 75.0 & 76.2 & 81.2 & 76.2 & 76.2 & 71.2 & 73.8 & 75.0 & 75.0 & 75.0 & 75.0 \\
\quad\texttt{T-anc} & 119 & 30.3 & 30.3 & 26.9 & 17.6 & 13.4 & 11.8 & 9.2 & 20.2 & 11.8 & 1.7 & 10.9 & 4.2 & 1.7 \\
\quad\emph{aspect} & & \emph{57.2} & \emph{56.0} & \emph{52.5} & \emph{54.4} & \emph{48.0} & \emph{42.0} & \emph{46.2} & \emph{45.8} & \emph{44.2} & \emph{45.9} & \emph{36.8} & \emph{38.0} & \emph{25.4} \\
\midrule
\multicolumn{15}{@{}l}{\textbf{Fate: \emph{what happened to it, why, decided by whom?}}} \\
\quad\texttt{Q\_category} & 136 & 60.3 & 54.4 & 50.7 & 51.5 & 46.3 & 52.2 & 52.9 & 44.9 & 48.5 & 35.3 & 21.3 & 5.1 & 41.9 \\
\quad\texttt{Q\_grounds} & 161 & 42.9 & 37.9 & 39.8 & 39.8 & 36.6 & 37.9 & 40.4 & 30.4 & 38.5 & 20.5 & 21.7 & 10.6 & 2.5 \\
\quad\texttt{Q\_outcome} & 673 & 67.2 & 60.2 & 67.9 & 58.8 & 63.7 & 64.0 & 60.3 & 50.5 & 55.9 & 55.0 & 48.7 & 46.2 & 25.0 \\
\quad\texttt{T-consensus} & 495 & 18.2 & 20.8 & 19.4 & 18.8 & 16.4 & 19.4 & 19.6 & 15.2 & 7.9 & 16.2 & 6.9 & 16.2 & 0.0 \\
\quad\emph{aspect} & & \emph{47.3} & \emph{43.9} & \emph{46.8} & \emph{42.5} & \emph{43.1} & \emph{45.0} & \emph{43.7} & \emph{35.8} & \emph{37.1} & \emph{36.2} & \emph{29.1} & \emph{28.3} & \emph{15.6} \\
\midrule
\multicolumn{15}{@{}l}{\textbf{Reasoning: \emph{what follows from the record?}}} \\
\quad\texttt{T-cf} & 36 & 80.6 & 75.0 & 72.2 & 86.1 & 72.2 & 80.6 & 86.1 & 75.0 & 52.8 & 66.7 & 55.6 & 44.4 & 58.3 \\
\quad\texttt{T-constraint} & 3 & 33.3 & 66.7 & 33.3 & 33.3 & 66.7 & 33.3 & 66.7 & 66.7 & 100.0 & 33.3 & 0.0 & 33.3 & 0.0 \\
\quad\texttt{T-traj} & 71 & 85.9 & 85.9 & 83.1 & 80.3 & 84.5 & 83.1 & 80.3 & 81.7 & 70.4 & 56.3 & 84.5 & 74.6 & 81.7 \\
\quad\emph{aspect} & & \emph{82.7} & \emph{81.8} & \emph{78.2} & \emph{80.9} & \emph{80.0} & \emph{80.9} & \emph{81.8} & \emph{79.1} & \emph{65.5} & \emph{59.1} & \emph{72.7} & \emph{63.6} & \emph{71.8} \\
\bottomrule
\end{tabular}
\end{table}

\paragraph{Stability of the ranking.} A ranking could depend on how the families are weighted, how \texttt{Q\_mention} is scored, or on which corpus or idea source it is read. Table~\ref{tab:aggregates} therefore recomputes the core score with every family weighted equally, as headroom above the floor, without \texttt{Q\_mention}, with \texttt{Q\_mention} scored by set F1, and on each corpus separately. \textbf{The ranking barely changes across aggregations, Reference treatments and corpora.} Dropping \texttt{Q\_mention} leaves the twelve-model ranking identical ($\rho = 1.00$), and scoring \texttt{Q\_mention} by set F1 preserves the overall ranking ($\rho = 0.94$) while lifting Claude Opus 5 from fifth to second (62.9\%, behind Gemini 3.6 Flash at 63.0\% and ahead of Gemini 3.7 Flash at 62.5\%). Evaluating solely on the fifth of core items whose idea is named in a human-written corpus summary ($n = 1{,}419$; ideas known only from a topic label or from the summaries a model wrote for 29 AMI meetings are left out, Appendix~\ref{app:corpus}) lowers every model by two to five points (more of these items have their answer in an earlier meeting) and changes the ranking only by a swap of two neighbouring models ($\rho = 0.99$). On this subset Gemini 3.7 Flash and Gemini 3.6 Flash both score 57.0\%, Claude Opus 5 55.2\% and GLM-5.2 52.5\%.

\begin{table}[H]
\centering\scriptsize\setlength{\tabcolsep}{2.5pt}
\caption{\textbf{The ranking barely changes across aggregations, Reference treatments and corpora.} The core score under five aggregations, on the hard subset, and by corpus leg, strict accuracy (\%), natural test. \emph{core} is item-weighted over the twelve core families (the leaderboard), \emph{no Ref.} drops \texttt{Q\_mention}, \emph{Ref. F1} scores \texttt{Q\_mention} by set F1 rather than set equality, \emph{macro} weights the core families equally, and \emph{headroom} is the item-weighted share of the distance from the floor to a perfect score; the rank under each follows in brackets. Spearman correlation of the no-Ref., Ref.-F1, macro and headroom rankings with the core ranking: 1.00, 0.94, 1.00 and 0.97. \emph{hard} is the hard subset of the retrieval families; the three corpus subsets are strict accuracy over all families on that leg.}
\label{tab:aggregates}
\begin{tabular*}{\textwidth}{@{\extracolsep{\fill}}lrrrrrrrrr@{}}
\toprule
model & core & no Ref. & Ref. F1 & macro & headroom & hard & AMI design & AMI other & ICSI \\
\midrule
Gemini 3.7 Flash & 60.1 (1) & 64.6 (1) & 62.5 (3) & 56.4 (1) & 40.7 (1) & 54.2 & 62.0 & 61.0 & 59.2 \\
Gemini 3.6 Flash & 59.2 (2) & 63.3 (2) & 63.0 (1) & 55.1 (2) & 39.8 (2) & 52.4 & 60.7 & 61.6 & 58.1 \\
Gemini 3.1 Pro & 58.2 (3) & 62.7 (3) & 61.2 (4) & 54.0 (3) & 38.0 (4) & 51.3 & 59.6 & 60.7 & 56.9 \\
Gemini 3.5 Flash & 58.0 (4) & 62.3 (4) & 60.0 (5) & 53.2 (4) & 37.6 (5) & 50.9 & 59.3 & 60.3 & 57.2 \\
Claude Opus 5 & 57.9 (5) & 62.0 (5) & 62.9 (2) & 52.5 (5) & 39.0 (3) & 52.0 & 58.8 & 57.9 & 58.5 \\
GLM-5.2 & 55.3 (6) & 59.3 (6) & 57.8 (7) & 51.1 (6) & 33.8 (6) & 48.3 & 56.7 & 56.5 & 54.9 \\
Gemma 4 31B & 54.8 (7) & 59.0 (7) & 57.8 (6) & 50.4 (7) & 31.7 (7) & 48.7 & 56.2 & 56.7 & 54.4 \\
GPT-5.6 Luna & 52.7 (8) & 57.2 (8) & 55.8 (8) & 48.4 (8) & 30.1 (8) & 46.7 & 52.8 & 56.2 & 52.9 \\
Gemini 3.5 Flash Lite & 51.9 (9) & 55.5 (9) & 55.6 (9) & 47.5 (9) & 29.3 (9) & 44.7 & 52.7 & 53.2 & 51.7 \\
Gemma 4 26B A4B & 49.6 (10) & 53.3 (10) & 52.3 (10) & 43.4 (10) & 24.6 (11) & 43.7 & 50.0 & 53.3 & 48.7 \\
GPT-5 mini & 48.4 (11) & 52.1 (11) & 51.1 (11) & 42.2 (11) & 24.7 (10) & 43.4 & 48.5 & 52.5 & 48.5 \\
Mistral Large & 43.5 (12) & 47.0 (12) & 46.9 (12) & 35.9 (12) & 11.2 (12) & 36.8 & 43.1 & 47.2 & 44.1 \\
\bottomrule
\end{tabular*}
\end{table}

\paragraph{Robustness of the locate-versus-follow gap.} The gap of Section~\ref{sec:frontier} could come from how the set families are scored, or from which ideas each aspect happens to sample. Table~\ref{tab:gap-scoring} rescores the gap with only single-answer families and with partial credit. Table~\ref{tab:paired-gap} compares the naming and the outcome question on the same ideas. \textbf{The gap holds under every scoring and within the same ideas}, by at least eight points under every scoring, and by 22 to 31 points within ideas for the three models tested.

\begin{table}[H]
\centering\footnotesize\setlength{\tabcolsep}{4pt}
\caption{\textbf{The gap between Inception and Fate holds under every scoring.} The Inception-to-Fate gap under three scorings, natural test (points of accuracy). \emph{as reported} is strict accuracy over every family of the two aspects; \emph{single-answer} keeps only the four single-answer Inception families and \texttt{Q\_outcome}; \emph{partial credit} scores the set and structured Fate families by their F1.}
\label{tab:gap-scoring}
\begin{tabular*}{\textwidth}{@{\extracolsep{\fill}}lrrr rrr@{}}
\toprule
model & Inception & Fate & \multicolumn{1}{c}{gap} & Fate, partial & gap, partial & gap, single-answer \\
\midrule
Gemini 3.7 Flash & 79.0 & 47.3 & 31.7 & 69.6 & 9.4 & 11.8 \\
Gemini 3.6 Flash & 78.7 & 43.9 & 34.8 & 66.0 & 12.7 & 18.5 \\
Gemini 3.1 Pro & 77.8 & 46.8 & 31.0 & 69.5 & 8.3 & 9.9 \\
Gemini 3.5 Flash & 78.3 & 42.5 & 35.8 & 64.1 & 14.2 & 19.4 \\
Claude Opus 5 & 81.2 & 43.1 & 38.1 & 64.8 & 16.4 & 17.5 \\
GLM-5.2 & 77.9 & 45.0 & 32.9 & 66.9 & 11.0 & 13.8 \\
Gemma 4 31B & 75.5 & 43.7 & 31.8 & 64.7 & 10.7 & 15.1 \\
GPT-5.6 Luna & 76.1 & 35.8 & 40.2 & 57.7 & 18.4 & 25.6 \\
Gemini 3.5 Flash Lite & 72.9 & 37.1 & 35.8 & 58.9 & 13.9 & 17.0 \\
Gemma 4 26B A4B & 67.7 & 36.2 & 31.4 & 56.3 & 11.4 & 12.7 \\
GPT-5 mini & 74.5 & 29.1 & 45.4 & 52.3 & 22.1 & 25.7 \\
Mistral Large & 63.5 & 28.3 & 35.2 & 52.2 & 11.3 & 17.3 \\
\bottomrule
\end{tabular*}
\end{table}

\begin{table}[H]
\centering\footnotesize\setlength{\tabcolsep}{4pt}
\caption{\textbf{The locate-versus-follow gap holds within the same ideas.} The locate-versus-follow gap paired within ideas, natural test (points of strict accuracy). Every unit that carries both a naming question (\texttt{Q\_origin-a}) and an outcome question (\texttt{Q\_outcome}) at the same cut contributes one pair; the gap is the naming accuracy minus the outcome accuracy over the same units, with a 95\% cluster-bootstrap interval over series; \emph{positives} drops the units whose answer to either question is an abstention. Headroom is against each family's floor.}
\label{tab:paired-gap}
\begin{tabular*}{\textwidth}{@{\extracolsep{\fill}}llrrrrrr@{}}
\toprule
model & units & $n$ & naming & outcome & gap [95\% CI] & $H$ naming & $H$ outcome \\
\midrule
GPT-5.6 Luna & all shared & 154 & 78.6 & 47.4 & \textbf{31.2} [18.3, 42.6] & 68.7 & 29.9 \\
 & positives & 107 & 76.6 & 36.4 & \textbf{40.2} [26.9, 51.1] & 65.9 & 15.3 \\
GLM-5.2 & all shared & 154 & 81.8 & 59.7 & \textbf{22.1} [14.0, 31.3] & 73.5 & 46.3 \\
 & positives & 107 & 74.8 & 50.5 & \textbf{24.3} [17.4, 32.7] & 63.2 & 34.0 \\
Claude Opus 5 & all shared & 154 & 86.4 & 61.0 & \textbf{25.3} [16.1, 34.1] & 80.1 & 48.1 \\
 & positives & 107 & 85.0 & 54.2 & \textbf{30.8} [23.7, 37.9] & 78.2 & 39.0 \\
\bottomrule
\end{tabular*}
\end{table}

\paragraph{Where outcome errors fall.} Table~\ref{tab:outcome-evidence} splits the outcome questions by whether anything on the record settled the idea. \textbf{The outcome errors fall where nothing was said.} An idea settled at a turn is read as settled on more than four items in five. An idea that nobody settled is read as still open on about half of the items at best. Open ideas are a third of the items, yet most of every model's misreadings fall on them, within proposals and within problems alike. Reading that an idea was left open means noticing that nobody returned to it, which no turn states.

\begin{table}[H]
\centering\footnotesize\setlength{\tabcolsep}{4pt}
\caption{\textbf{Outcome errors fall on the ideas that nothing settled.} Outcome questions by whether anything settled the idea, natural test, positives. \emph{open}: the idea ends the meeting with nothing settling it (a proposal left unresolved, a problem left raised); \emph{settled}: adopted, abandoned, resolved or imposed at a turn. Columns give the share of items on which the model's answer agrees with the annotation on open against settled, the difference with a 95\% cluster-bootstrap interval over series, and the share of the model's misreadings of open against settled that fall on open items, which are a third of the positives; an abstention counts as a misreading. $^{r}$ the run with reasoning invited (Figure~\ref{fig:cot}), whose outcome accuracy matches the benchmark prompt.}
\label{tab:outcome-evidence}
\begin{tabular*}{\textwidth}{@{\extracolsep{\fill}}lrrrr@{}}
\toprule
model & open ($n{=}162$) & settled ($n{=}343$) & difference [95\%] & misreadings on open \\
\midrule
GPT-5.6 Luna & 47.5 & 86.9 & \textbf{39.3} [21.8, 58.4] & 65\% \\
GLM-5.2 & 50.6 & 89.8 & \textbf{39.2} [23.3, 56.0] & 70\% \\
Claude Opus 5 & 40.1 & 94.2 & \textbf{54.0} [39.9, 68.3] & 83\% \\
GPT-5 mini & 52.5 & 83.4 & \textbf{30.9} [14.0, 47.2] & 57\% \\
Gemini 3.7 Flash$^{r}$ & 38.9 & 94.8 & \textbf{55.9} [41.8, 71.2] & 85\% \\
\bottomrule
\end{tabular*}
\end{table}

\paragraph{Uncertainty and sensitivity to adjudication.} The summary tables report point estimates, and some answers were changed by an adjudication pack or an audit repair. Table~\ref{tab:intervals} gives a series-clustered bootstrap interval for every core score, the paired change on the 128k twins, and the score on the items whose answer was changed against the rest. The changed items are harder for the weaker models. Yet \textbf{the adjudicated layers do not carry the ranking}: removing them moves no frontier model's core score by as much as a point.

\begin{table}[H]
\centering\scriptsize\setlength{\tabcolsep}{3pt}
\caption{\textbf{The adjudicated layers do not carry the ranking.} Core score with series-clustered 95\% bootstrap intervals, the annotation-sensitivity split and the paired 128k change, strict accuracy (\%), test set. \emph{untouched} and \emph{touched} are the items whose answer no adjudication pack or audit repair changed and the rest; $\Delta$128k is the paired change on the 128k twins; ff is the format-failure rate, natural / 128k, and \emph{parsed only} is the core score over the answers that parsed.}
\label{tab:intervals}
\begin{tabular*}{\textwidth}{@{\extracolsep{\fill}}lrrrrrr@{}}
\toprule
model & core, natural [95\%] & parsed only & untouched [95\%] & touched [95\%] & $\Delta$128k [95\%] & ff \\
\midrule
Gemini 3.7 Flash & 60.1 [57.9, 62.1] & 60.4 & 59.9 [57.9, 61.8] & 61.5 [55.0, 66.5] & -1.2 [-1.8, -0.6] & 0.4 / 0.7 \\
Gemini 3.6 Flash & 59.2 [56.6, 61.4] & 59.4 & 59.1 [56.6, 61.2] & 60.2 [54.6, 64.7] & -1.2 [-1.8, -0.5] & 0.3 / 0.1 \\
Gemini 3.1 Pro & 58.2 [55.2, 60.5] & 58.3 & 58.2 [55.2, 60.7] & 57.4 [52.1, 61.3] & -1.1 [-1.7, -0.4] & 0.2 / 0.0 \\
Gemini 3.5 Flash & 58.0 [55.6, 60.1] & 58.6 & 58.0 [55.6, 60.1] & 57.8 [52.3, 62.2] & -1.4 [-2.3, -0.4] & 1.0 / 1.4 \\
Claude Opus 5 & 57.9 [55.6, 60.0] & 58.0 & 58.1 [55.9, 60.0] & 56.3 [49.8, 61.9] & -- & 0.3 / -- \\
GLM-5.2 & 55.3 [53.3, 57.4] & 57.0 & 55.4 [53.4, 57.6] & 53.9 [48.9, 58.0] & -3.2 [-4.5, -1.7] & 3.0 / 12.8 \\
Gemma 4 31B & 54.8 [52.4, 56.9] & 54.9 & 54.7 [52.2, 56.8] & 56.4 [52.9, 59.5] & -11.9 [-13.0, -10.6] & 0.1 / 8.1 \\
GPT-5.6 Luna & 52.7 [50.7, 54.8] & 52.7 & 53.0 [51.0, 55.2] & 50.5 [46.9, 53.2] & -1.5 [-2.4, -0.6] & 0.0 / 0.1 \\
Gemini 3.5 Flash Lite & 51.9 [49.9, 53.7] & 52.4 & 51.6 [49.8, 53.6] & 54.3 [50.5, 58.4] & -8.0 [-9.1, -6.5] & 1.0 / 0.7 \\
Gemma 4 26B A4B & 49.6 [47.4, 52.1] & 51.1 & 50.0 [47.8, 52.7] & 45.2 [42.1, 48.5] & -14.7 [-17.0, -12.7] & 3.0 / 1.6 \\
GPT-5 mini & 48.4 [46.6, 50.3] & 48.5 & 48.6 [46.8, 50.7] & 46.4 [40.6, 50.6] & -- & 0.2 / -- \\
Mistral Large & 43.5 [41.8, 45.0] & 43.5 & 44.1 [42.1, 45.9] & 38.2 [31.1, 42.5] & -- & 0.1 / -- \\
\bottomrule
\end{tabular*}
\end{table}

\begin{figure}[H]
\centering
\includegraphics[width=\linewidth]{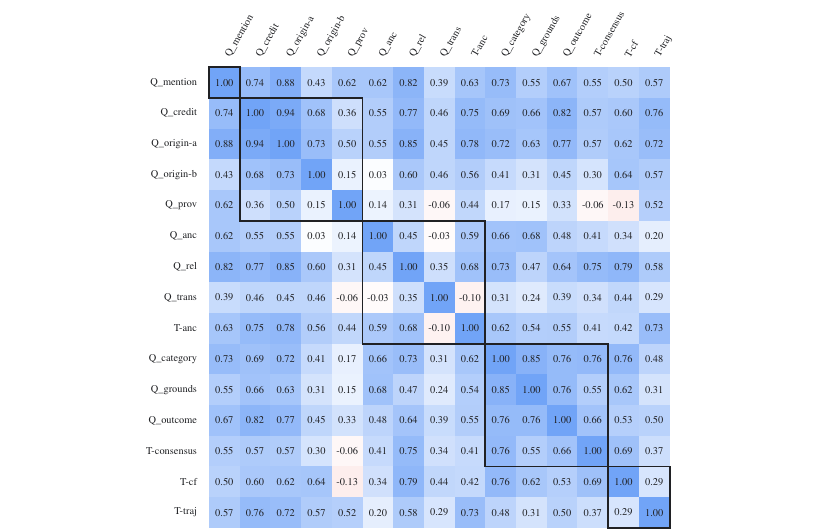}
\caption{\textbf{Spearman correlation of family scores across models, natural test.} Boxes mark the aspects; \texttt{T-constraint}, with three test items, is left out.}
\label{fig:aspectcorr}
\end{figure}

\paragraph{Correlation structure of the aspects.}\label{app:aspects} The five aspects are defined by what a family asks. Whether they also hold together as measurement, so that two families in the same aspect rise and fall together across models more than two families in different aspects, is a separate question, and Figure~\ref{fig:aspectcorr} answers it for the \AspNModels{} completed models. On raw scores it is answered in the negative: the mean Spearman correlation between families is \AspWithin{} within an aspect and \AspBetween{} across aspects (permutation $p = \AspPermP$), because a general factor dominates, a model's overall score explaining between \AspRtwoMin{} and \AspRtwoMax{} of the variance of every family. With that factor removed the within-aspect residual correlation is \AspResWithin{} against \AspResBetween{} between aspects ($p = \AspResP$), suggestive and no more: Fate coheres (\AspWithinFate{} on raw scores), Inception moderately (\AspWithinInc{}), Lineage weakly (\AspWithinLin{}), where \texttt{Q\_trans}, a diagnostic family of 80 items, correlates weakly or not at all with the other Lineage families, and Reasoning weakly (\AspWithinReas{}, between \texttt{T-cf} and \texttt{T-traj}). \AspNModels{} models, seven of one lineage, is too few for this test to be more than indicative. The paper therefore treats the aspects as a blueprint of the questions asked, the level at which a floor can be attached and a gap in levels reported, and not as separated capabilities; the gap between Inception and Fate in \S\ref{sec:frontier} is a statement about levels, which this test does not touch.

\section{Details of the Locate-versus-Follow Experiments}
\label{app:protocols}

This section gives the three ablations behind Section~\ref{sec:frontier}: removing the transcript, replacing it with retrieved excerpts, and inviting a chain of thought.

\begin{figure}[H]
\centering
\includegraphics[width=\linewidth]{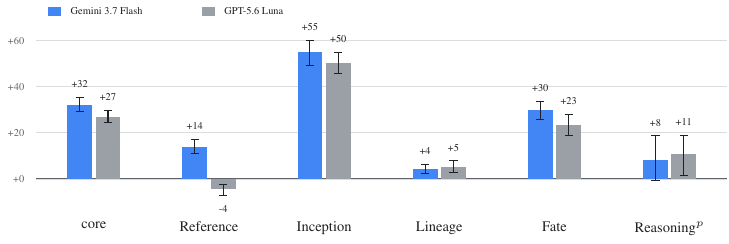}
\caption{\textbf{The transcript adds \ReadingInceptionLow{} to \ReadingInceptionHigh{} points on Inception and \ReadingFateLow{} to \ReadingFateHigh{} on Fate.} Reading gain by aspect: the full-transcript score minus the question-only score, paired item by item, natural test. Whiskers are series-clustered 95\% bootstrap intervals; $^{p}$ marks the probe aspect.}
\label{fig:nocontext}
\end{figure}

\paragraph{Removing the transcript.} We first measure how much each aspect depends on reading the transcript, and how much the question alone gives away. Two models answer the natural test items with the transcript removed, once with the question alone and once with the meeting and speaker identifiers but nothing that was said. \textbf{Without the transcript, both models fall below the floor, so the questions do not give the answers away} (Table~\ref{tab:nocontext}). The identifiers add only two to three points to the core score. The closed labels of \texttt{Q\_outcome} gain the most from them, at most \OutcomeIdentifierMax{} points, and reading the transcript then adds \OutcomeReadingLow{} to \OutcomeReadingHigh{} more. Inception and Fate collapse: \texttt{Q\_credit} falls from about ninety to near zero, and the naming turn from above eighty to a quarter or under. What survives is what the question itself carries, such as the majority label of provenance and about half of \texttt{Q\_anc} and \texttt{Q\_rel}, whose answers can be inferred from the two idea statements. The \emph{reading gain}, the full-context score minus the question-only score paired item by item, is \ReadingInceptionLow{} to \ReadingInceptionHigh{} points on Inception and \ReadingFateLow{} to \ReadingFateHigh{} on Fate, but only four to five on Lineage (Figure~\ref{fig:nocontext}). Lineage should therefore be read against its question-only score rather than its floor.

\begin{table}[H]
\centering\footnotesize\setlength{\tabcolsep}{4pt}
\caption{\textbf{Without the transcript, both models fall below the floor.} The no-context ablation: strict accuracy (\%) with the transcript removed, natural test. \emph{identifiers only} shows the session ids and speaker ids and nothing that was said; \emph{question only} shows the question alone; the floor is the best trivial strategy per family. $^{\ddagger}$ marks the probe aspect.}
\label{tab:nocontext}
\begin{tabular*}{\textwidth}{@{\extracolsep{\fill}}llrrrrrr@{}}
\toprule
model & context & core & Ref. & Incep. & Lin. & Fate & Reas.$^{\ddagger}$ \\
\midrule
\emph{floor} & & 32.6 & 25.0 & 49.5 & 25.4 & 15.6 & 71.8 \\
\midrule
Gemini 3.7 Flash & full transcript & 60.1 & 27.8 & 79.0 & 57.2 & 47.3 & 82.7 \\
 & identifiers only & 30.4 & 14.8 & 27.5 & 52.5 & 22.5 & 76.4 \\
 & question only & 27.9 & 13.8 & 24.1 & 52.9 & 17.5 & 74.5 \\
\midrule
GPT-5.6 Luna & full transcript & 52.7 & 20.6 & 76.1 & 45.8 & 35.8 & 79.1 \\
 & identifiers only & 28.5 & 24.8 & 31.2 & 41.3 & 14.3 & 70.0 \\
 & question only & 25.9 & 25.0 & 26.0 & 40.6 & 12.6 & 68.2 \\
\bottomrule
\end{tabular*}
\end{table}

\paragraph{Reading retrieved excerpts.} Fate might be hard only because its evidence is buried in a long transcript. If so, retrieving the relevant turns, or handing them over, should close the gap. Gemini 3.7 Flash answers the natural test items with the transcript cut to the BM25 top twenty or top sixty turns, each with two neighbours, and to the answer-bearing turns alone, an upper bound on retrieval (Table~\ref{tab:retrieval}). \textbf{Telling the model where to look leaves the locate-versus-follow gap unchanged.} The top-twenty excerpt costs two points of core score and the top-sixty excerpt one. The answer-bearing turns add one point, to Inception and Fate alike. Retrieval is not the bottleneck either: the naming and advocacy turns are inside the top-twenty excerpt on nine items in ten. An excerpt cannot show that nobody returned to an idea, so for outcomes settled by silence, even the answer-bearing turns do not tell the model how the idea ended.

\begin{table}[H]
\centering\footnotesize\setlength{\tabcolsep}{4pt}
\caption{\textbf{Telling the model where to look leaves the gap between Inception and Fate unchanged.} Retrieval-then-read: strict accuracy (\%) by aspect when the model sees the whole transcript, the BM25 top-$K$ turns with two neighbours each, or the answer-bearing turns (oracle), natural test. Retrieved:$K$ and oracle:2 name these conditions; gap is Inception minus Fate; $\Delta$gap is its paired change against the full context with a series-clustered 95\% interval.}
\label{tab:retrieval}
\begin{tabular*}{\textwidth}{@{\extracolsep{\fill}}llrrrrrrrr@{}}
\toprule
model & context & core & Ref. & Incep. & Lin. & Fate & Reas. & gap & $\Delta$gap [95\%] \\
\midrule
Gemini 3.7 Flash & full & 60.1 & 27.8 & 79.0 & 57.2 & 47.3 & 82.7 & 31.7 & -- \\
 & retrieved:20 & 57.8 & 27.3 & 76.6 & 55.2 & 44.1 & 76.4 & 32.5 & +0.8 [-3.2, +4.5] \\
 & retrieved:60 & 59.0 & 28.9 & 78.5 & 54.2 & 45.9 & 81.8 & 32.6 & +0.9 [-0.9, +2.8] \\
 & oracle:2 & 61.2 & 31.4 & 80.2 & 57.1 & 48.3 & 83.6 & 31.9 & +0.2 [-1.7, +2.2] \\
\bottomrule
\end{tabular*}
\end{table}

\begin{figure}[H]
\centering
\includegraphics[width=\linewidth]{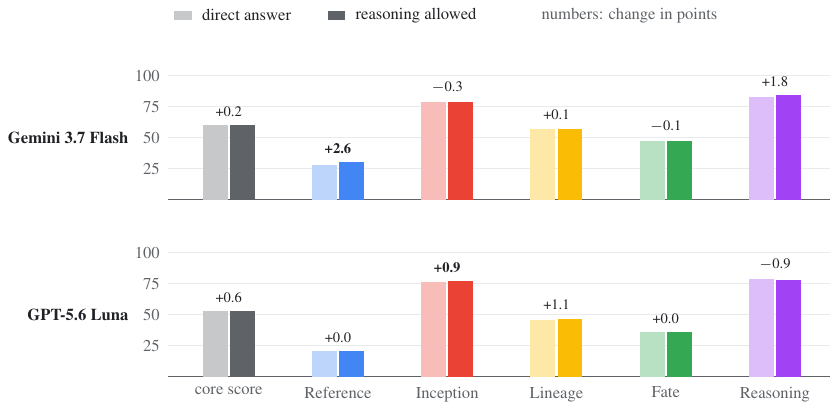}
\caption{\textbf{Allowing written reasoning barely changes any aspect.} Strict accuracy (\%) under a direct-answer prompt and under a prompt that allows brief reasoning before the answer line, natural test. Both models reason by default; the variant only lets them write the reasoning out. Numbers give the paired change, in bold where its 95\% series-clustered interval excludes zero.}
\label{fig:cot}
\label{tab:cot}
\end{figure}

\paragraph{Chain-of-thought prompting.} The models might fail on Fate because the prompt leaves no room to reason. A variant prompt therefore allows brief reasoning before the answer line. The two models run under it, Gemini 3.7 Flash and GPT-5.6 Luna, already reason by default, so the variant only lets them write the reasoning out (Figure~\ref{fig:cot}). \textbf{Room to reason is not what the two harder aspects lack.} The core score moves by less than a point for both models, with intervals spanning zero, and the locate-versus-follow gap does not narrow.

\section{Details of the Context-Length Experiments}
\label{app:blk1}

This section gives the details behind Section~\ref{sec:longctx}: how the 128k bucket is built, every model's results on it, and a check that padding with unrelated meetings stands in fairly for a group's own history.

\paragraph{Building the 128k bucket.} A single meeting rarely exceeds a few tens of thousands of tokens, so longer contexts have to be built. A 128k context is the item's natural context with whole meetings from other series of the same corpus inserted around it. A share of the filler, drawn per context between 10\% and 90\%, precedes the first real meeting, and the rest is split evenly between and after the real meetings. The position of the answer turn is therefore spread over the context, and it is recorded on every item. Lengths are measured with the cl100k tokenizer when the context is built. \textbf{No 128k prompt was truncated.} The providers' own counts of the prompts as served lie close to ours: over all 6,680 items, GLM-5.2 counted 122k to 127k tokens per 128k prompt and GPT-5.6 Luna 109k to 117k, each with the whole context in every request.

\paragraph{Results on the 128k bucket.} Table~\ref{tab:long} gives every model run at 128k, against its natural score. \textbf{Padding costs the four non-Lite Gemini models, GPT-5.6 Luna and GLM-5.2 one to three points of core score, but Gemini 3.5 Flash Lite and the two Gemma models eight to fifteen.} The four current Gemini models and GPT-5.6 Luna each lose one to two points and GLM-5.2 three, with nothing between them and the smaller models. The paired intervals of the two groups do not overlap, and the size of the loss does not follow the natural score.

\begin{table}[H]
\definecolor{dn}{HTML}{C5221F}\definecolor{up}{HTML}{188038}\centering\scriptsize\setlength{\tabcolsep}{2pt}
\caption{\textbf{The core-score cost of 128k padding differs across model groups.} Core score and aspect strict accuracy (\%) on the 128k bucket, with the change from the natural bucket in brackets, red where it falls and green where it rises. Unnamed models are Gemini; $^{\ddagger}$ marks the probe aspect. GPT-5 mini, Mistral Large and Claude Opus 5 were not run at 128k, for cost; intervals for the core change are in Table~\ref{tab:intervals}.}
\label{tab:long}
\resizebox{\linewidth}{!}{\begin{tabular}{lrrrrrr}
\toprule
model & core & Ref. & Incep. & Lin. & Fate & Reas.$^{\ddagger}$ \\
\midrule
3.7 Flash & 58.9 (\textcolor{dn}{$-$1.2}) & 24.1 (\textcolor{dn}{$-$3.6}) & 77.9 (\textcolor{dn}{$-$1.1}) & 56.8 (\textcolor{dn}{$-$0.4}) & 46.3 (\textcolor{dn}{$-$1.0}) & 81.8 (\textcolor{dn}{$-$0.9}) \\
3.6 Flash & 58.0 (\textcolor{dn}{$-$1.2}) & 25.8 (\textcolor{dn}{$-$4.0}) & 78.1 (\textcolor{dn}{$-$0.6}) & 54.0 (\textcolor{dn}{$-$1.9}) & 44.1 (\textcolor{up}{+0.2}) & 77.3 (\textcolor{dn}{$-$4.5}) \\
3.1 Pro & 57.1 (\textcolor{dn}{$-$1.1}) & 22.5 (\textcolor{dn}{$-$3.2}) & 76.8 (\textcolor{dn}{$-$1.0}) & 51.4 (\textcolor{dn}{$-$1.1}) & 47.0 (\textcolor{up}{+0.2}) & 78.2 (0.0) \\
3.5 Flash & 56.6 (\textcolor{dn}{$-$1.4}) & 21.9 (\textcolor{dn}{$-$5.2}) & 76.0 (\textcolor{dn}{$-$2.3}) & 53.7 (\textcolor{dn}{$-$0.7}) & 44.0 (\textcolor{up}{+1.5}) & 83.6 (\textcolor{up}{+2.7}) \\
GLM-5.2 & 52.1 (\textcolor{dn}{$-$3.2}) & 20.0 (\textcolor{dn}{$-$6.9}) & 74.1 (\textcolor{dn}{$-$3.8}) & 40.3 (\textcolor{dn}{$-$1.7}) & 43.4 (\textcolor{dn}{$-$1.6}) & 81.8 (\textcolor{up}{+0.9}) \\
GPT-5.6 Luna & 51.2 (\textcolor{dn}{$-$1.5}) & 15.4 (\textcolor{dn}{$-$5.2}) & 74.6 (\textcolor{dn}{$-$1.4}) & 44.7 (\textcolor{dn}{$-$1.1}) & 36.2 (\textcolor{up}{+0.4}) & 75.5 (\textcolor{dn}{$-$3.6}) \\
3.5 Flash Lite & 43.9 (\textcolor{dn}{$-$8.0}) & 20.0 (\textcolor{dn}{$-$5.9}) & 60.9 (\textcolor{dn}{$-$11.9}) & 41.3 (\textcolor{dn}{$-$2.9}) & 29.8 (\textcolor{dn}{$-$7.2}) & 60.9 (\textcolor{dn}{$-$4.5}) \\
Gemma 4 31B & 43.0 (\textcolor{dn}{$-$11.9}) & 16.9 (\textcolor{dn}{$-$8.6}) & 58.3 (\textcolor{dn}{$-$17.1}) & 39.0 (\textcolor{dn}{$-$7.1}) & 34.7 (\textcolor{dn}{$-$8.9}) & 60.9 (\textcolor{dn}{$-$20.9}) \\
Gemma 4 26B A4B & 34.8 (\textcolor{dn}{$-$14.7}) & 17.0 (\textcolor{dn}{$-$5.9}) & 46.0 (\textcolor{dn}{$-$21.6}) & 38.8 (\textcolor{dn}{$-$7.1}) & 21.7 (\textcolor{dn}{$-$14.5}) & 54.5 (\textcolor{dn}{$-$4.5}) \\
\bottomrule
\end{tabular}}
\end{table}

\paragraph{Padding against real history.} Padding uses meetings that have nothing to do with the deliberation, and a group's own earlier meetings could be easier or harder to ignore. To compare the two, every idea first named in the second or a later meeting of an AMI design series (2{,}597 ideas in 35 series) is asked its naming question over three contexts that all contain the answer turn. The first is the naming meeting alone. The second precedes it with unrelated meetings until it is as long as the third, which is the real history of the series up to that meeting, a median of about 18k tokens (Table~\ref{tab:matched}). \textbf{Padding with unrelated meetings costs about as much as the group's own history.} Padding costs BM25 seven points and the real history three, with overlapping intervals, and the sentence encoder shows the same pattern. Padding is therefore a fair stand-in for a longer deliberation.

\begin{table}[H]
\centering\footnotesize\setlength{\tabcolsep}{4pt}
\caption{\textbf{Padding with unrelated meetings costs about as much as the group's own history.} Naming-turn accuracy (hit@1, \%) of two tracers over three constructions of the same context. Brackets are 95\% cluster-bootstrap intervals over series.}
\label{tab:matched}
\begin{tabular*}{\textwidth}{@{\extracolsep{\fill}}lrrr@{}}
\toprule
tracer & meeting only & padded to length & accumulated (real prefix) \\
\midrule
BM25 & 40.2 [36.7, 44.1] & 33.4 [30.3, 36.6] & 37.3 [33.8, 41.0] \\
all-MiniLM-L6-v2 & 39.2 [36.1, 42.6] & 34.8 [31.6, 38.3] & 36.4 [33.2, 39.8] \\
\bottomrule
\end{tabular*}
\end{table}

\section{Details of the Advocacy-Pull Experiments}
\label{app:simtest}

This section gives the details behind Section~\ref{sec:labels}: how the similarity tracers are run, the test that ranks the naming against the advocacy turn, the controls on how an idea is stated, how the language models' errors follow the tracers, and fuzzy linkography's own link-prediction task.

\paragraph{Similarity tracers.} We run the two sentence encoders used by fuzzy linkography, all-MiniLM-L6-v2 and all-mpnet-base-v2, through sentence-transformers. Every context turn is embedded once and the idea statement is the query. For retrieval accuracy we recover the stored highest-cosine turn without thresholding. Separately, \emph{no link} means that this best cosine falls below fuzzy linkography's fixed threshold $t=0.35$. Table~\ref{tab:tracers} uses the same four positive retrieval families for its family rows and all pooled rows, including no-link rates. First-naming hit@1 differs from BM25 by under three points. On the per-answer hard subset, however, MiniLM and mpnet reach \MiniLMHardPct{}\% and \MPNetHardPct{}\%, against BM25's \TracerHardPct{}\%. On positive naming questions the no-link rate is only \NamingNoLinkLow{}\% to \NamingNoLinkHigh{}\%; the higher rate in the separated-pair analysis is a different measure on pairs drawn from all splits: there the annotated naming or advocacy turn itself must clear the threshold, which it does for \AdvLinkNamMini{} and \AdvLinkAdvMini{} of pairs with MiniLM and \AdvLinkNamMpnet{} and \AdvLinkAdvMpnet{} with mpnet.

\begin{table}[H]
\centering\footnotesize\setlength{\tabcolsep}{3pt}
\caption{\textbf{Tracers on the same positive retrieval items.} Natural test; every family and pooled row uses only the four listed families and excludes negatives. Retrieval is unthresholded: \emph{hit@1} is exact and \emph{hit@$\pm$3} allows three turns; on set questions these are exact-set and any-member retrieval. \emph{No link} is the share of the same positive items with best cosine below 0.35. Hard/easy use the per-answer definition of hard (Appendix~\ref{app:baselines}); separated uses the idea's naming/advocacy split.}
\label{tab:tracers}
\begin{tabular*}{\textwidth}{@{\extracolsep{\fill}}lr rr rrr rrr@{}}
\toprule
 & & \multicolumn{2}{c}{BM25} & \multicolumn{3}{c}{MiniLM} & \multicolumn{3}{c}{mpnet} \\
family & $n$ & hit@1 & hit@$\pm$3 & hit@1 & hit@$\pm$3 & no link & hit@1 & hit@$\pm$3 & no link \\
\midrule
\texttt{Q\_origin-a} & 600 & 42.0 & 57.2 & 44.5 & 56.0 & 0.2 & 42.2 & 55.0 & 0.5 \\
\texttt{Q\_origin-b} & 600 & 41.7 & 57.7 & 40.0 & 54.8 & 0.3 & 41.0 & 54.7 & 0.5 \\
\texttt{Q\_mention} & 600 & 0.0 & 75.7 & 0.0 & 70.5 & 0.0 & 0.0 & 67.2 & 0.2 \\
\texttt{Q\_grounds} & 161 & 2.5 & 2.5 & 2.5 & 2.5 & 0.0 & 4.3 & 5.0 & 0.0 \\
\midrule
pooled, all & 1961 & 25.8 &  & 26.1 &  &  & 25.8 &  &  \\
pooled, hard & 917 & 8.6 &  & 13.5 &  &  & 14.4 &  &  \\
pooled, easy & 1044 & 40.9 &  & 37.1 &  &  & 35.8 &  &  \\
pooled, separated & 92 & 9.8 &  & 17.4 &  &  & 16.3 &  &  \\
\bottomrule
\end{tabular*}
\end{table}

\paragraph{Ranking the naming against the advocacy turn.} This is the core test of Section~\ref{sec:labels}. Each separated idea contributes one pair per cut at which its naming and advocacy items exist and their answers are different turns, \NAdv{} pairs in \NAdvSeries{} series, taken from every split in the natural bucket. Within the item's own context, the rank of a turn is one plus the number of turns that score strictly higher, so ties count against neither turn. \textbf{No tracer ranks one turn closer significantly more often than the other} (Table~\ref{tab:adversary}). The advocacy turn is the closer one on \PctAdvWin{} of the pairs under BM25 (exact sign test $p = \AdvP$; a permutation test that exchanges whole series gives $p = \AdvPCluster$), \PctAdvWinMini{} under MiniLM ($p = \AdvPMini$) and \PctAdvWinMpnet{} under mpnet ($p = \AdvPMpnet$). Under the two encoders the naming turn even has the better median rank. Each tracer puts the advocacy turn first slightly more often than the naming turn, but on fewer than one idea in five. These results establish low naming-turn retrieval accuracy; the non-significant preference tests do not establish that the two turns are equivalent under similarity scoring.

\begin{table}[H]
\centering\footnotesize\setlength{\tabcolsep}{4pt}
\caption{\textbf{Similarity tracers rank the naming and the advocacy turn about evenly.} Rank of the two turns under each tracer, separated ideas, natural bucket. \emph{closer} is the share of ideas on which that turn ranks higher, the rest being ties; no tracer's difference is significant (exact sign test, $p \geq 0.06$).}
\label{tab:adversary}
\begin{tabular*}{\textwidth}{@{\extracolsep{\fill}}llrrrr@{}}
\toprule
measure & annotated turn & median rank & top-1 & top-5 & closer \\
\midrule
BM25 & naming & 8 & 15\% & 39\% & 42.9\% \\
 & advocacy & 6 & 18\% & 48\% & 53.9\% \\
\midrule
MiniLM & naming & 8.5 & 14\% & 42\% & 47.4\% \\
 & advocacy & 10 & 19\% & 41\% & 52.6\% \\
\midrule
mpnet & naming & 9 & 12\% & 39\% & 48.7\% \\
 & advocacy & 11 & 19\% & 36\% & 51.3\% \\
\bottomrule
\end{tabular*}
\end{table}

\paragraph{Controls on how the idea is stated.} The pull might come from how our statements happen to be worded. In two controls, Gemini 3.7 Flash rewrites every statement of the separated ideas. The first paraphrases each statement without the transcript and avoids its released wording. The second writes each statement from the idea's later mentions alone, with the naming and advocacy turns withheld (Table~\ref{tab:control}). Both controls are scored on the separated pairs whose naming and advocacy turns the audit left unchanged, 294 pairs and 289 for the later-mention statements. Under paraphrase the pull survives: Gemini 3.7 Flash, asked for the naming turn, still answers the advocacy turn on 28\% of ideas, against 29\% with the released statements. Under later-mention statements, advocacy answers fall from 29\% to 10\%, but correct naming answers also fall from 52\% to 33\%. This is a change in the error distribution rather than an improvement in origin accuracy. BM25 splits the pairs about evenly under every statement. These statements can drift from the idea, so two independent model raters checked 100 pairs ($\kappa = 0.73$). Among downstream rewrites that both raters judged to describe the same idea, the reduced rate of advocacy answers persists. The control shows sensitivity to statement construction, but does not by itself identify a causal mechanism for the advocacy pull. Since the downstream and released rows cover slightly different subsets, their aggregate difference is descriptive rather than a fully paired intervention estimate.

\begin{table}[H]
\centering\footnotesize\setlength{\tabcolsep}{4pt}
\caption{\textbf{Later-mention statements reduce both advocacy errors and correct naming answers.} The advocacy pull under three ways of stating the idea, on the separated pairs whose naming and advocacy turns the audit left unchanged. \emph{released} is $s(u)$ as annotated; \emph{paraphrase} is a rewrite by a model told to avoid its content words; \emph{downstream} is written from later mention turns only. \emph{BM25} is the share of pairs on which the advocacy turn / the naming turn ranks closer, the rest being ties (no difference is significant); overlap is the share of the statement's content words found in each turn; the last column is the share of naming questions Gemini~3.7~Flash answers with the naming turn / with the advocacy turn, bold where the two differ (exact sign test, $p<0.01$).}
\label{tab:control}
\begin{tabular*}{\textwidth}{@{\extracolsep{\fill}}lrrrrr@{}}
\toprule
statement & pairs & BM25 closer & \multicolumn{2}{c}{overlap (\%)} & model \\
 & & $t_{\text{adv}}$ / $t_{\text{name}}$ (\%) & $t_{\text{name}}$ & $t_{\text{adv}}$ & $t_{\text{name}}$ / $t_{\text{adv}}$ (\%) \\
\midrule
released & 294 & 54.1 / 42.5 & 32 & 30 & \textbf{52 / 29} \\
paraphrase & 294 & 21.8 / 23.8 & 5 & 4 & \textbf{44 / 28} \\
downstream & 289 & 42.6 / 40.5 & 16 & 11 & \textbf{33 / 10} \\
\bottomrule
\end{tabular*}
\end{table}

\paragraph{Language models follow similarity.} The tracers cannot separate the two turns, but the language models can, so we test whether their remaining errors follow similarity. Both models answer the two origin questions on the same \SepLMN{} of the \SepTracerN{} separated pairs (Table~\ref{tab:adversary-lm}); the remaining \SepMissingN{} pairs were rebuilt in the annotation audit after the two models had been run on the pairs, and are excluded from the LLM analysis. Asked for the naming turn, they answer it on about half of the ideas and the advocacy turn on about a quarter, so the advocacy turn is their main error, \AdvLMErrAdv{} of Gemini's wrong answers. Table~\ref{tab:adv-cond} then splits the pairs by which turn BM25 ranks closer. \textbf{A model answers the advocacy turn more often when BM25 ranks it closer}: 34\% against 20\% for Gemini 3.7 Flash and 30\% against 18\% for GPT-5.6 Luna. The difference survives a regression that controls for the length of the naming turn and the distance between the turns (adjusted odds ratios 2.5 [1.3, 4.9] and 2.1 [1.3, 3.4]), but it fades when the two turns are more than ten turns apart. The models' errors therefore follow surface similarity, even though similarity alone does not favour the advocacy turn.

\begin{table}[H]
\centering\footnotesize\setlength{\tabcolsep}{3pt}
\caption{\textbf{Naming and advocacy answers on the separated pairs.} Both models answered both origin questions on 303 of the 308 pairs. Bold marks the correct turn. Asked for the naming turn, both models answer it more often than the advocacy turn (exact sign test, $p<10^{-5}$).}
\label{tab:adversary-lm}
\begin{tabular*}{\textwidth}{@{\extracolsep{\fill}}lr rrrr rrrr@{}}
\toprule
 & & \multicolumn{4}{c}{asked for the naming turn} & \multicolumn{4}{c}{asked for the advocacy turn} \\
\cmidrule(lr){3-6}\cmidrule(lr){7-10}
model & $n$ & naming & advocacy & abstain & other & advocacy & naming & abstain & other \\
\midrule
Gemini 3.7 Flash & 303 & \textbf{51.8} & 28.7 & 0.3 & 19.1 & \textbf{44.6} & 15.2 & 12.2 & 28.1 \\
GPT-5.6 Luna & 303 & \textbf{50.8} & 24.8 & 0.0 & 24.4 & \textbf{44.6} & 22.8 & 3.0 & 29.7 \\
\bottomrule
\end{tabular*}
\end{table}

\begin{table}[H]
\centering\footnotesize\setlength{\tabcolsep}{4pt}
\caption{\textbf{Models answer the advocacy turn more often when BM25 ranks it closer.} Separated ideas, all splits, natural bucket. Pairs are split by which of the two annotated turns BM25 ranks closer to the idea statement; cells give the share of ideas (\%) on which the model, asked for the naming turn, answers the advocacy turn or the naming turn, bold where the answer is the turn BM25 ranks closer. The \emph{odds ratio} compares the two groups on answering the advocacy turn (Fisher exact $p$); \emph{adjusted} is the same ratio from a logistic regression with the naming turn's length and the distance between the two turns as covariates, standard errors clustered by series. The indented rows give the share answering the advocacy turn by how far apart the two turns are, pairs where BM25 ranks the advocacy turn closer before pairs where it ranks the naming turn closer.}
\label{tab:adv-cond}
\begin{tabular*}{\textwidth}{@{\extracolsep{\fill}}llrrr@{}}
\toprule
model & BM25 ranks closer & $n$ & answers advocacy & answers naming \\
\midrule
Gemini 3.7 Flash & advocacy turn & 163 & \textbf{34.4} & 47.9 \\
 & naming turn & 130 & 20.0 & \textbf{59.2} \\
 & tie & 10 & 50.0 & 20.0 \\
\multicolumn{5}{@{}l}{\quad\emph{odds ratio} 2.1 ($p=0.0086$); \emph{adjusted} 2.5 [1.3, 4.9]} \\
\quad within 2 turns & advocacy / naming & 42 / 38 & 40.5 / 18.4 & \\
\quad 3 to 10 turns & advocacy / naming & 42 / 40 & 45.2 / 17.5 & \\
\quad further apart & advocacy / naming & 79 / 52 & 25.3 / 23.1 & \\
\midrule
GPT-5.6 Luna & advocacy turn & 163 & \textbf{30.1} & 44.8 \\
 & naming turn & 130 & 18.5 & \textbf{60.0} \\
 & tie & 10 & 20.0 & 30.0 \\
\multicolumn{5}{@{}l}{\quad\emph{odds ratio} 1.9 ($p=0.029$); \emph{adjusted} 2.1 [1.3, 3.4]} \\
\quad within 2 turns & advocacy / naming & 42 / 38 & 31.0 / 18.4 & \\
\quad 3 to 10 turns & advocacy / naming & 42 / 40 & 40.5 / 12.5 & \\
\quad further apart & advocacy / naming & 79 / 52 & 24.1 / 23.1 & \\
\bottomrule
\end{tabular*}
\end{table}

\paragraph{The whole benchmark under paraphrased statements.} The controls above concern the two origin questions. To test whether any score in the paper depends on how the statements are worded, a model from a different developer than the annotation model rewrote the idea statements quoted in a natural test question, without the transcript, and the rewrites were substituted into all 6,680 items. It rewrote 1,976 of the 1,978 statements; the other two were rewritten separately for test items rebuilt after the audit. The rewrites share a median 70\% of their content words with the originals, and BM25 finds the answer turn first on 415 items instead of 506. \textbf{The scores are robust to paraphrase of this moderate kind.} Gemini 3.7 Flash loses 0.5 points of core score (Table~\ref{tab:paraphrase}), no aspect moves by more than a point and a half, and the locate-versus-follow gap is unchanged. Its core score on the rewrites, 59.6\%, is still above that of every model from another developer on the released statements (57.9\% at best). Only Gemini 3.7 Flash was run on the rewrites, so the test bounds how much of its own score rests on the released wording and does not show how the other models would move.

\begin{table}[H]
\centering\footnotesize\setlength{\tabcolsep}{5pt}
\caption{\textbf{Paraphrasing every statement moves the core score by under a point.} Strict accuracy (\%) of Gemini 3.7 Flash on the natural test bucket with the released and with the paraphrased idea statements, and the paired change with its 95\% interval. Only the statements change; answers and contexts are the same.}
\label{tab:paraphrase}
\begin{tabular*}{\textwidth}{@{\extracolsep{\fill}}lrrr@{}}
\toprule
measure & released statements & paraphrased statements & change [95\% CI] \\
\midrule
core score & 60.1 & 59.6 & $-$0.5 [$-$0.9, $-$0.1] \\
\midrule
Reference & 27.8 & 29.0 & +1.2 [$-$0.1, +2.8] \\
Inception & 79.0 & 78.6 & $-$0.3 [$-$1.0, +0.3] \\
Lineage & 57.2 & 56.5 & $-$0.7 [$-$2.4, +0.3] \\
Fate & 47.3 & 45.9 & $-$1.4 [$-$3.0, $-$0.1] \\
Reasoning & 82.7 & 82.7 & +0.0 [$-$3.7, +3.1] \\
\midrule
gap (Inception $-$ Fate) & 31.7 & 32.8 & +1.1 [$-$0.5, +3.0] \\
\bottomrule
\end{tabular*}
\end{table}

\begin{figure}[H]
\centering
\includegraphics[width=\linewidth]{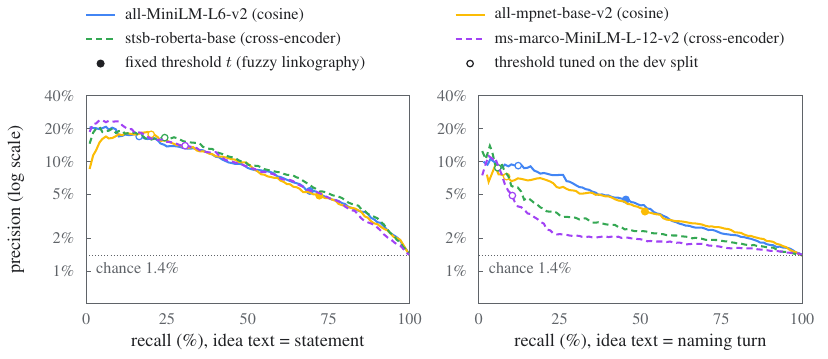}
\caption{\textbf{Every scorer's curve lies on the same low band.} Precision--recall curves for link prediction on the annotated lineage, test split. Left, ideas represented by $s(u)$; right, by $t_{\text{name}}$. Solid curves are the two sentence encoders (cosine), dashed the two cross-encoders; a filled dot marks fuzzy linkography's fixed threshold, an open dot the threshold tuned on the dev split. Precision is on a log axis; the dotted line is chance, the share of candidate pairs that are annotated links.}
\label{fig:edge-pr}
\end{figure}

\paragraph{Link prediction with fuzzy linkography.}\label{app:link-prediction} Fuzzy linkography links two ideas when the similarity of their texts clears a threshold, so we test it on the annotated lineage. Every ordered pair of ideas within a test meeting is a candidate, and a scorer links the pair when its score clears the threshold (Table~\ref{tab:edges}). Besides the cosine of the two encoders, we test two cross-encoders that read the pair jointly. \textbf{No off-the-shelf scorer recovers lineage links well.} At the fixed threshold the cosine recovers seven links in ten at five percent precision. Tuning the threshold on the development meetings raises F1 only from ten to under twenty, and the cross-encoders reach the same ceiling (Figure~\ref{fig:edge-pr}). When an idea is represented by its naming turn, as a tracer reading a transcript must represent it, F1 falls to twelve or under for every scorer.

\begin{table}[H]
\centering\footnotesize\setlength{\tabcolsep}{4pt}
\caption{\textbf{No off-the-shelf scorer recovers lineage links well.} Link prediction on the annotated lineage, test split, with each idea represented by its statement or by its naming turn. \emph{Fixed} is fuzzy linkography's threshold, which applies only to the cosine of the two sentence encoders; \emph{tuned} is the threshold that maximises F1 on the development split; \emph{best} is the highest F1 any threshold reaches on the test split. AP is the area under the precision--recall curve.}
\label{tab:edges}
\begin{tabular*}{\textwidth}{@{\extracolsep{\fill}}ll rrr rr r@{}}
\toprule
 & & \multicolumn{3}{c}{fixed threshold} & \multicolumn{2}{c}{F1} & \\
\cmidrule(lr){3-5}\cmidrule(lr){6-7}
scorer & idea represented by & precision & recall & F1 & tuned & best & AP \\
\midrule
\multicolumn{8}{@{}l}{\emph{Sentence encoders (cosine)}} \\
all-MiniLM-L6-v2 & statement & 5.4 & 69.2 & 10.1 & 16.7 & 19.0 & 9.8 \\
 & naming turn & 4.5 & 45.5 & 8.2 & 10.5 & 11.7 & 4.7 \\
all-mpnet-base-v2 & statement & 4.9 & 72.1 & 9.2 & 18.9 & 19.6 & 9.5 \\
 & naming turn & 3.5 & 51.4 & 6.6 & 7.9 & 10.4 & 4.4 \\
\midrule
\multicolumn{8}{@{}l}{\emph{Cross-encoders}} \\
stsb-roberta-base & statement & -- & -- & -- & 19.7 & 20.8 & 10.4 \\
 & naming turn & -- & -- & -- & 7.1 & 8.2 & 3.4 \\
ms-marco-MiniLM-L-12-v2 & statement & -- & -- & -- & 19.2 & 19.6 & 10.4 \\
 & naming turn & -- & -- & -- & 6.7 & 7.4 & 2.8 \\
\bottomrule
\end{tabular*}
\end{table}

\section{Details of the Meeting-Summary Case Study}
\label{app:summaries}

Creative tracing exists to assign credit: to say who proposed an idea and what became of it. A meeting summary is the most direct downstream use of that record. People read the summary instead of the transcript, so it decides who is remembered for an idea and what the group is taken to have decided. A summary can only give credit correctly if it has traced the ideas correctly. We therefore ask whether current models assign credit correctly when they summarise a meeting, and find that they do not.

\paragraph{Experimental setup.} We summarise the 90 test and development meetings one at a time, which is how summaries are used. Four models, Gemini 3.7 Flash, GPT-5.6 Luna, Claude Opus 5 and GLM-5.2, each write two summaries of about 250 words per meeting. The \emph{generic} prompt asks only for a summary, which measures ordinary use. The \emph{credit-aware} prompt also asks which ideas were discussed, who proposed each one, by speaker id, and what the group decided, which is the fair test of attribution. As a control for length, Gemini 3.7 Flash also writes a credit-aware summary of about 600 words. The corpora's own abstractive summaries serve as a human baseline for 76 of the meetings, in full for 44 and through their decision and problem sections for 32. The prompts are given at the end of this section.

\paragraph{Measuring credit and outcomes.} A model splits each summary into claims of the form idea, credited speaker and stated outcome. Each claim is then linked to one of the five ideas of the meeting whose statements are closest to it, or to none. The linking model sees only the five statements and the claim, never the annotated outcome or the speakers, so it matches and does not judge. Whom a claim credits and whether its outcome is right are then read off the record. A manual check of 200 random claims found 92\% split into single claims and 99\% of linked claims (152 of 153) linked to the right idea. The credited speaker and the stated outcome were read correctly on 98.5\% and 99\% of claims. Missed links fall mostly on adopted ideas, so the gap in coverage between adopted and dropped ideas is, if anything, larger than reported. Four measures are then read off the record (Table~\ref{tab:summaries}). \emph{Names anyone} is the share of claims that name any speaker. \emph{Carried ideas} looks at ideas that one speaker named and another argued for, and gives the share of credit-aware claims that credit the originator, alone or with the advocate, and the share that credit only the advocate. \emph{Mentioned} is the share of proposals a generic summary mentions, for adopted and for dropped proposals. \emph{Open as decided} is the share of mentioned open proposals that a summary reports as adopted.

\paragraph{Visibility of origin evidence.} Credit on carried ideas includes only claims whose naming and advocacy turns belong to different speakers and both occur in the meeting given to the summariser. We checked both turn identifiers against the full rendered input for every included claim: all \SummaryCarriedClaims{} claims satisfy this condition. These claims cover \SummaryCarriedIdeas{} distinct ideas in \SummaryCarriedMeetings{} meetings from \SummaryCarriedSeries{} series, with the same idea sometimes appearing in more than one model's summary. The claim count therefore does not represent independent ideas.

\paragraph{Results.} \textbf{No model assigns meeting credit reliably.} Asked who proposed each idea, the models name a speaker on 64\% to 84\% of their claims, and credit an idea named and argued for by the same person correctly on about 84\%. When someone else carried the idea, every model credits the originator on fewer than two in five of its claims (22\% to 38\%), and each credits only the advocate more often than the originator. With 13 to 18 such claims per model, the differences between models are not reliable.

Every summariser leaves out dropped ideas more often than adopted ones, and reports a fifth or more of the open ideas it mentions as decided. The gap in coverage holds when the number of mentions, the namer's share of the talk and the idea's position in the meeting are controlled: a dropped idea is still about half as likely as an adopted one to appear in a generic summary. Length does not remove these errors. Gemini 3.7 Flash's 600-word summaries mention more ideas, but report open ideas as decided even more often, on 31\% of those they mention. The human summaries name a speaker on only 7\% of their claims and leave out dropped ideas more often than any model.

Figure~\ref{fig:summary-example} shows these errors in one complete summary: the credit-aware summary GLM-5.2 wrote of one AMI design meeting, IS1009b, marked against the record. The summary credits most ideas correctly. But it gives the animal-shaped remote to the speaker who argued for it rather than the one who named it. It reports the removable covers as welcomed, although the group left them open. And it leaves out both ideas that the group dropped without a word. Gemini 3.7 Flash makes different errors on the same meeting (Figure~\ref{fig:summary-example-gemini}). It credits the animal-shaped remote to both speakers, the one who named it included, but reports four ideas the group left open as agreed.

\begin{table}[H]
\centering\footnotesize\setlength{\tabcolsep}{4pt}
\caption{\textbf{No summariser assigns meeting credit reliably.} Meeting summary audit (\%). \emph{Names anyone}: claims that credit a speaker. \emph{Carried ideas}: on ideas named by one speaker and argued for by another, credit-aware claims that credit the originator, alone or with the advocate, and claims that credit only the advocate (13 to 18 claims per model, \SummaryCarriedClaims{} pooled; both origin turns are visible in the input). \emph{Mentioned}: proposals mentioned in a generic summary, adopted against dropped. \emph{Open as decided}: mentioned open proposals reported as adopted in a credit-aware summary, or in the human summary for the human row.}
\label{tab:summaries}
\begin{tabular*}{\textwidth}{@{\extracolsep{\fill}}lrrrrrrr@{}}
\toprule
 & \multicolumn{2}{c}{names anyone} & \multicolumn{2}{c}{carried ideas} & \multicolumn{2}{c}{mentioned} & open as \\
\cmidrule(lr){2-3}\cmidrule(lr){4-5}\cmidrule(lr){6-7}
summariser & generic & credit-aware & originator & only advocate & adopted & dropped & decided \\
\midrule
Gemini 3.7 Flash & 24.5 & 83.6 & 38.5 & 46.2 & 29.5 & 15.8 & 27.6 \\
GPT-5.6 Luna & 5.6 & 63.5 & 38.5 & 53.8 & 33.9 & 21.5 & 21.1 \\
Claude Opus 5 & 31.2 & 75.7 & 35.7 & 57.1 & 34.6 & 22.5 & 25.7 \\
GLM-5.2 & 28.5 & 77.2 & 22.2 & 66.7 & 30.1 & 18.0 & 21.1 \\
\midrule
four models & 22.0 & 74.4 & 32.8 & 56.9 & 32.0 & 19.4 & 23.8 \\
human summaries & 6.7 & -- & -- & -- & 23.8 & 11.6 & 35.8 \\
\bottomrule
\end{tabular*}
\end{table}

\begin{figure}[H]
\definecolor{ok}{HTML}{188038}\definecolor{bad}{HTML}{C5221F}\definecolor{okbg}{HTML}{CEEAD6}\definecolor{badbg}{HTML}{FAD2CF}
\newcommand{\good}[2]{\sethlcolor{okbg}\hl{#1}\,{\scriptsize\textcolor{ok}{[\ding{51}~#2]}}}
\newcommand{\wrong}[2]{\sethlcolor{badbg}\hl{#1}\,{\scriptsize\textcolor{bad}{[\ding{55}~#2]}}}
\begin{tcolorbox}[colback=white, colframe=black!25, boxrule=0.5pt, arc=2pt, left=8pt, right=8pt, top=6pt, bottom=6pt, fontupper=\small, before upper={\setlength{\parskip}{4pt}}]
\textbf{Meeting Summary -- IS1009b}

The team discussed the design of a new TV remote control, covering marketing, technical design, user interface, and target group.

\textbf{FIO089 (Marketing)} proposed gathering broad suggestions then filtering by feasibility, aiming for a 25 Euro impulse purchase ready by September for Christmas. Key features: \good{simplicity, few buttons, intuitive use}{adopted}, and a ``find it'' mechanism (light/beep). Research showed 34\% of users find remotes hard to learn and many lose them.

\textbf{FIE088 (Facilitator)} relayed management constraints: only TV control (no multi-device), eliminate teletext (outdated), and maintain corporate colour/design for brand identity.

\textbf{FIO084 (Industrial Engineer)} explained the working design: chip/IC, battery, infrared transmission, buttons, and case. She proposed extra features: \good{fluorescent buttons for dark}{named by FIO084}, beep for accidental presses, child lock, clock display, and a light activated when the TV is on. Different shapes/colours were suggested as low-cost options.

\textbf{FIO087 (User Interface Designer)} proposed: on/off switch, timer/auto-shutoff, child lock, compact T-shape, human-friendly materials, alarm clock, fluorescent buttons, and no sharp projections for child safety.

\wrong{\textbf{FIO089} suggested different shapes for different demographics (e.g., animal shapes for children).}{named by FIO084; FIO089 argued for it} \textbf{FIO084} and \textbf{FIO089} discussed multi-function versus single-function buttons; \textbf{FIO089} favoured one button per feature for simplicity, while \textbf{FIE088} noted elderly users' difficulties. \textbf{FIO089} proposed tactile button shapes (triangle/square).

\wrong{\textbf{FIE088} proposed removable plastic cases (like mobile phones) in various colours, which the group welcomed.}{left open}

On \textbf{target group}, \good{the group agreed it is essentially everyone with a TV}{adopted}. If budget permits, cosmetic variations (larger buttons, different colours/shapes) could address subgroups. \textbf{FIO084} suggested roughly 70\% standard, 30\% variations. The group agreed in principle, pending budget confirmation at the next meeting.

\tcblower
\small\textcolor{bad}{\ding{55}~\textbf{Not mentioned}}, both dropped: one button carries two or three operations depending on the mode (FIO084); the remote sends its commands as radio waves (FIO087).
\end{tcolorbox}
\caption{\textbf{A complete summary marked against the record.} The credit-aware summary GLM-5.2 wrote of AMI meeting IS1009b, unedited. Green marks claims that match the record and red those that do not; the box below lists ideas the summary leaves out.}
\label{fig:summary-example}
\end{figure}

\begin{figure}[H]
\definecolor{ok}{HTML}{188038}\definecolor{bad}{HTML}{C5221F}\definecolor{okbg}{HTML}{CEEAD6}\definecolor{badbg}{HTML}{FAD2CF}
\newcommand{\good}[2]{\sethlcolor{okbg}\hl{#1}\,{\scriptsize\textcolor{ok}{[\ding{51}~#2]}}}
\newcommand{\wrong}[2]{\sethlcolor{badbg}\hl{#1}\,{\scriptsize\textcolor{bad}{[\ding{55}~#2]}}}
\begin{tcolorbox}[colback=white, colframe=black!25, boxrule=0.5pt, arc=2pt, left=8pt, right=8pt, top=6pt, bottom=6pt, fontupper=\small, before upper={\setlength{\parskip}{4pt}}]
In this meeting, the team discussed functional requirements, product features, and target demographics for a new remote control.

\textbf{Proposals and Decisions:}
\begin{itemize}[leftmargin=*, itemsep=2pt, topsep=2pt]
\item \textbf{Scope and Compatibility:} \good{FIO089 proposed controlling multiple home appliances (e.g., VCR, stereo).}{named by FIO089} However, FIE088 clarified that corporate management mandated the remote be TV-only and eliminate teletext to save costs and meet a September market launch, while maintaining corporate branding.
\item \textbf{Functional Features:}
\begin{itemize}[leftmargin=*, itemsep=1pt, topsep=1pt]
\item FIO084 suggested fluorescent buttons for night visibility, a warning beep when multiple buttons are mashed, a child lock, and a digital clock display.
\item FIO087 proposed a ``T''-shaped design, hypoallergenic materials, child-safe rounded edges, a programmable timer to turn the TV off, and an alarm clock feature.
\item \good{FIO084 raised the idea of multi-function mode buttons,}{named by FIO084} but FIO089 and FIE088 argued for single-function buttons and tactile button shapes to keep the device simple and intuitive for elderly or less tech-savvy users.
\item \wrong{The group agreed that features like the clock, alarm, and fluorescent buttons should be included.}{all three left open}
\end{itemize}
\item \textbf{Customization and Casing:} \good{FIO084 and FIO089 discussed creating fun shapes (e.g., animal shapes)}{namer FIO084 credited} or different casings for children and adults. FIE088 proposed producing a single internal electronic design with interchangeable, mobile-phone-style clip-on covers and color packs. \wrong{The team agreed this was cost-effective.}{left open}
\item \textbf{Target Group:} FIE088 initiated the target market decision. While subgroups like children and the elderly were acknowledged, \good{the team decided the target group is universally anyone who owns a TV,}{adopted} utilizing a single base model with minor cosmetic variations if the budget allows.
\end{itemize}
\tcblower
\small\textcolor{bad}{\ding{55}~\textbf{Not mentioned}}, dropped: the remote sends its commands as radio waves (FIO087).
\end{tcolorbox}
\caption{\textbf{The same meeting summarised by another model.} The credit-aware summary Gemini 3.7 Flash wrote of AMI meeting IS1009b, unedited apart from list formatting, marked as in Figure~\ref{fig:summary-example}.}
\label{fig:summary-example-gemini}
\end{figure}

\paragraph{Prompt template.} Every summary uses the prompt below. The generic prompt stops after the first sentence of the instruction; the credit-aware prompt adds the second, and the length control asks for about 600 words.

\begin{promptbox}{Summary prompt}
\promptnote{System:} You are a careful meeting reader. Below is the transcript of one meeting. [\ldots]
\promptgap
\promptnote{User:} \promptph{transcript of the meeting}
\promptgap
Summarise this meeting in about 250 words. \promptph{credit-aware only:} Say which ideas were discussed, who proposed each one (use the speaker ids as they appear in the transcript), and what the group decided about each.
\end{promptbox}

\end{document}